%% file: main.tex
\documentclass{article}
\usepackage{microtype,graphicx,booktabs,subcaption}
\usepackage{hyperref}

\usepackage[preprint]{icml2027}
\usepackage{amsmath,amssymb,mathtools,amsthm}
\usepackage[capitalize,noabbrev]{cleveref}
\newtheorem{theorem}{Theorem}
\newtheorem{appthm}{Theorem}[section]
\newtheorem{appcor}[appthm]{Corollary}
\newtheorem{lemma}[appthm]{Lemma}

\newtheorem{corollary}[theorem]{Corollary}
\newcommand{\R}{\mathbb R}\newcommand{\E}{\mathbb E}\newcommand{\Prob}{\mathbb P}

\newcommand{\dd}{\,\mathrm{d}}
\newcommand{\ip}[2]{\langle #1,#2\rangle}
\newcommand{\abs}[1]{\lvert #1\rvert}
\newcommand{\norm}[1]{\lVert #1\rVert}

\newcommand{\sA}{\mathsf A}
\newcommand{\sB}{\mathsf B}
\newcommand{\sC}{\mathsf C}
\newcommand{\unstlaw}{\rho_{\rm u}}
\newcommand{\ctrllaw}{\rho_{\rm c}}

\icmltitlerunning{Identical Mean-Field Predictions, Different Width Requirements}
\hypersetup{
  pdfauthor={Yuyang Wang, Jirong Yang},
  pdfsubject={Preprint on finite-width effects in neural network training},
  pdfkeywords={mean-field limit, finite width, neural networks, gradient descent}
}
\makeatletter
\newcommand{\preprintbyline}{%
  \begin{icmlauthorlist}
  \begin{tabular}{@{}c@{\hspace{3.2em}}c@{}}
    \icmlauthor{Yuyang Wang}{} &
    \icmlauthor{Jirong Yang}{} \\[2pt]
    \small\href{mailto:yuyangwang_1@brown.edu}{\nolinkurl{yuyangwang_1@brown.edu}} &
    \small\href{mailto:jy27426@eid.utexas.edu}{\nolinkurl{jy27426@eid.utexas.edu}}
  \end{tabular}\par
  \vspace{5pt}
  {\small\itshape Preprint\par}
  \end{icmlauthorlist}
  \global\icml@noticeprintedtrue
}
\makeatother

\begin{document}
\lefthyphenmin=2
\righthyphenmin=3
\twocolumn[
\icmltitle{\texorpdfstring{Identical Mean-Field Predictions,\\ Exponentially Different Width Requirements}{Identical Mean-Field Predictions, Exponentially Different Width Requirements}}
\preprintbyline
\vskip 0.20in
]
\input{body}
\input{statements}
\bibliography{references}
\bibliographystyle{icml2027}
\clearpage
\appendix
\onecolumn
\input{upper}
\input{matched}

\input{smooth}
\input{tanh}

\input{window}
\input{phase}

\input{transition}

\input{steps}

\input{criterion}

\input{robustness}
\input{computation}

\input{evidence}
\end{document}

%% file: body.tex
\begin{abstract}
How wide must a network be to follow its infinite-width limit throughout training? The limiting predictions alone cannot tell us. We construct two initializations of one two-layer network whose limiting predictions agree at every time. To keep the mean prediction within $\epsilon$ of this path, one needs width of order $\epsilon^{-2}$, but the other needs width exponential in a power of $1/\epsilon$. In the second network, a small sampling imbalance sets two groups of neurons in motion. Their linear effects cancel, but their quadratic effect grows as the training residual shrinks. When the two meet, the finite network fits \emph{earlier} than its limit. For fixed data, bounded smooth features and limiting training loss $O(t^{-c})$, $0<c<2$, we prove the sharp worst-case bias rate $(\log N)^{-c/(2-c)}$ in gradient flow and small-step gradient descent. In a tuned tanh network we predict individual training times from initial counts and determine when a spread in the weights erases the advantage.
\end{abstract}

\section{Introduction}\label{intro}
\pdfbookmark[0]{\thesection. Introduction}{outline.\thesection}
Suppose we know every prediction of an infinite-width network on its training set, from initialization to convergence. Can we infer the width needed to reproduce that trajectory?

We fix the activation, data and optimizer and construct two initial laws with identical infinite-width predictions. When their common training loss decays as $1/t$, keeping the mean finite prediction within root mean square distance $\epsilon$ of this trajectory throughout training requires
\[
  N\asymp\epsilon^{-2}
  \qquad\text{or}\qquad
  \log N\asymp\epsilon^{-1},
\]
depending on the initial law. The same separation holds for moments of the largest deviation along a random run.

\begin{figure*}[t]
\centering
\includegraphics[width=.99\textwidth]{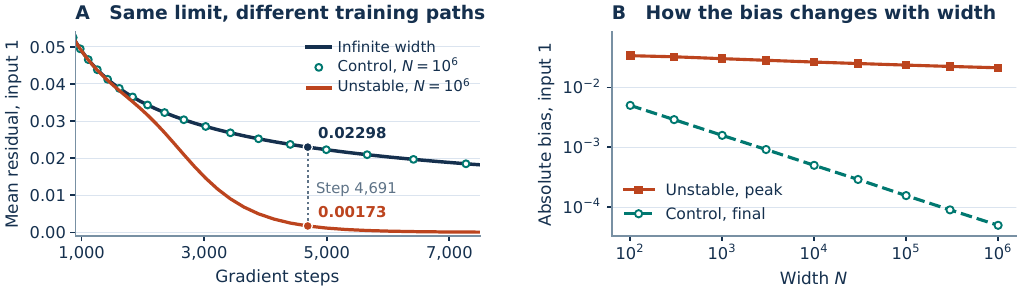}\\[2pt]
\includegraphics[width=.99\textwidth]{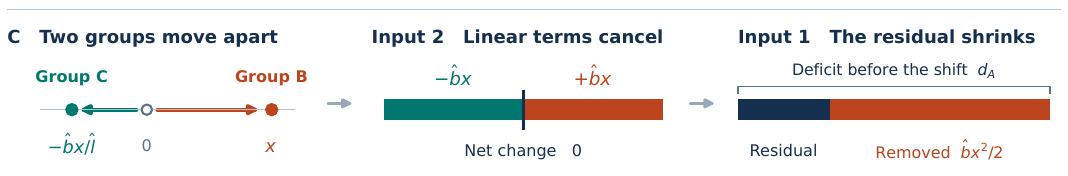}
\caption{\textbf{The unstable network fits first.}
\textbf{A.} At step $4{,}691$ the control and the infinite-width residual both round to $0.02298$, while the unstable network reaches $0.00173$.
\textbf{B.} We compare the largest observed bias under the unstable law with the control's final bias, a lower bound on its peak. Both panels use input 1 and $16{,}384$ draws per width (Appendix~\ref{experiments}).
\textbf{C.} An idealized displacement in the unstable law. For group fractions $\hat b,\hat l$, the shifts shown cancel on input 2, but either sign of $x$ removes $\hat b x^2/2$ of the deficit on input 1.}
\label{fig:first}
\end{figure*}

\paragraph{The finite network fits first.}
At width one million, the control in Figure~\ref{fig:first}A follows the limiting curve almost exactly. The unstable network pulls away because it fits faster. At step $4{,}691$, its mean residual on the first input is only $7.5\%$ of the limiting value.

\paragraph{A race between two scales.}
Sampling changes group proportions by order $N^{-1/2}$. In the control the error stays on this scale. In the unstable network the imbalance starts a relative motion between two groups. Because their linear contributions cancel, the groups can move apart with little effect on the prediction. Their squared displacement, however, reduces the residual for either sign of the imbalance (Figure~\ref{fig:first}C). The gain therefore survives averaging over runs.

The residual drives this motion even as training reduces it. When the loss decays as $1/t$, the accumulated residual grows like $\sqrt t$. The displacement grows exponentially in this quantity until its square catches the residual at time of order $\log^2 N$. The limit still has order $1/\log N$ left to fit.

\paragraph{How early can a finite network finish?}
In a separate tanh example at width one million, the infinite-width network takes about $3.6$ times as long as the median finite run to reach the same training error. We tune one of three starting weights. When the target residual is half the leading peak bias, this factor tends to four. At a fixed positive target with a strict crossing, it tends to one.

To predict which runs finish early, perturb the group proportions at fixed starting weights and track the relative motion of the groups. This response turns the initial counts into a training-time forecast for each tanh run.

\paragraph{Where polynomial guarantees end.}
\citet{gb} derive polynomial width bounds under fast loss decay and ask what happens for $O(t^{-c})$ with $c<2$. We answer this question for fixed data. Theorems~\ref{upper} and~\ref{atomic} give matching logarithmic rates for all $0<c<2$, even for the bias. At $c=2$ each fixed model again admits a polynomial bound. The exponent two therefore marks the threshold for guarantees based on loss decay alone.

\section{Particles and uniform prediction error}\label{setup}
\pdfbookmark[0]{\thesection. Particles and uniform prediction error}{outline.\thesection}
How fast can sampling noise grow? Fix training pairs $(u_i,y_i)_{i=1}^M$. A neuron with parameter $w\in\R^d$ contributes $\Phi(w)=(\phi_{u_i}(w))_{i=1}^M$. For a ridge feature, $\phi_u(w)=\varphi(w^\top u)$. Each neuron has fixed readout $1/N$. With $\ip f g=M^{-1}\sum_i f_i g_i$, set
\[
  f_\rho=\int\Phi(w)\,\rho(\dd w),\quad
 \mathcal L(f)=\tfrac12\|f-y\|^2.
\]
Draw $w_j^0$ independently from $\rho^0$ and set $\rho_N^k=N^{-1}\sum_j\delta_{w_j^k}$. Full-batch gradient descent (GD) on $\mathcal L(f_{\rho_N^k})$ with learning rate $Nh$ gives
\begin{equation}\label{gd}
 w_j^{k+1}=w_j^k+\frac hM\sum_{i=1}^M
 (y_i-f_{\rho_N^k,i})\nabla\phi_{u_i}(w_j^k).
\end{equation}
Write $V[\mu](w)$ for the increment in \eqref{gd} divided by $h$, evaluated at law $\mu$ and weight $w$. Both $\rho_N^k$ and $\rho^k$ evolve by $\mu^+=(\mathrm{Id}+hV[\mu])_\#\mu$. In flow both solve weakly
\[
 \partial_t\mu+\nabla_w\cdot(\mu V[\mu])=0 .
\]
The two solutions differ only in their initial measures. All losses are measured on the same fixed training set. Only the initial draw is random.

Write $f_N=f_{\rho_N}$ and $f_\infty=f_\rho$, with $t=kh$ in GD. Set $L(t)=\mathcal L(f_\infty(t))$, $L_N(t)=\mathcal L(f_N(t))$ and $\Delta_N(t)=\E f_N(t)-f_\infty(t)$. In the root mean square (RMS) norm $\|f\|^2=\ip f f$, define
\begin{align*}
 B_N&=\sup_{t\ge0}\|\Delta_N(t)\|,\\
 E_{N,q}&=\big(\E\sup_{t\ge0}\|f_N(t)-f_\infty(t)\|^q\big)^{1/q}.
\end{align*}
$B_N$ averages before maximizing over time. The path error $E_{N,q}$ takes the $L^q$ norm of each run's largest deviation for fixed $1\le q<\infty$.

\begin{theorem}[Uniform rate]\label{upper}
Assume bounded training features with bounded continuous first and second derivatives. In descent assume $h\mathcal B<2$, where $\mathcal B$ bounds the Hessian norm of the empirical loss uniformly in width and configuration in the parameter metric $\|v\|_N^2=N^{-1}\sum_j|v_j|^2$. Such a finite bound exists. In flow there is no step condition. If $L(t)\to0$ then $E_{N,q}\to0$. If $L(t)\le C(1+t)^{-c}$ for $0<c<2$, put $\gamma=c/(2-c)$. Then
\begin{equation}\label{logupper}
 B_N\le E_{N,q}\le C_q(\log(2+N))^{-\gamma}.
\end{equation}
Under the same envelope with $c\ge2$, $E_{N,q}=O_q(N^{-\alpha})$ for some model-dependent $\alpha>0$.
\end{theorem}

Thus, for $c<2$ a logarithmic bound survives even if the fluctuation grows throughout training. At $c=2$ the exponent need not be uniform across models with unrestricted constants (Appendix~\ref{endpointproof}). For $0<c<2$ the proof also bounds $\E\sup_t|L_N(t)-L(t)|$ by $O((\log N)^{-2\gamma})$.

\subsection{Why the accumulated residual controls the rate}
\pdfbookmark[1]{\thesubsection. Why the accumulated residual controls the rate}{outline.\thesubsection}
The accumulated residual is $\tau(t)=\int_0^t\sqrt{2L(s)}\,\mathrm ds$, or $\tau_k=h\sum_{j<k}\sqrt{2L(jh)}$ in GD. Couple each particle with a copy $X_j$ starting at the same point and following the infinite-width field. At each time the $X_j$ are independent. Write $g(X)=N^{-1}\sum_j\Phi(X_j)$, $\delta_f=g(X)-f_\infty$ and $\mathcal E=\|w-X\|_N$.

The Hessian of $\mathcal L(g(X))$ splits into a positive semidefinite term $Dg^*Dg$ and a block diagonal term bounded by $C\|g(X)-y\|$. Under the step restriction only negative curvature can amplify an error, so only the second term can drive growth. Along the segment between $X$ and $w$, the residual is bounded by $\sqrt{2L}+\|\delta_f\|+C\mathcal E$. Thus, writing $L_k=L(kh)$,
\begin{align*}
 \mathcal E_{k+1}&\le (1+Ch[\sqrt{2L_k}+\|\delta_{f,k}\|+\mathcal E_k])\mathcal E_k\\
 &\quad+Ch\|\delta_{f,k}\|.
\end{align*}
The same argument gives a differential inequality in flow.
On polynomial horizons $\|\delta_f\|\le N^{-1/3}$ except with superpolynomially small probability. Stop at the first violation of $\mathcal E\le N^{-1/6}$. Up to that exit and time $T$, the preceding estimate gives
\[
 \mathcal E\le CTN^{-1/3}
          \exp(C\tau(T)+CTN^{-1/6}).
\]
For $0<c<2$ choose $T$ a small constant times
\[
                 t_N=(\log N)^{2/(2-c)} .
\]
Then $\tau(T)\lesssim(1+T)^{1-c/2}$ keeps the exponential small enough to exclude exit. After $T$, loss monotonicity bounds both residuals by $O(T^{-c/2}+N^{-1/6})$. Since $t_N^{-c/2}=(\log N)^{-\gamma}$, this proves the rate. For $c\ge2$, $\tau(T)=O(\log(2+T))$ permits $T=N^\epsilon$ for small $\epsilon>0$. Without a rate, fix a late time with small limiting residual and use finite-time convergence and monotonicity (Appendix~\ref{proofupper}).

\section{Identical predictions, different widths}\label{main}
\pdfbookmark[0]{\thesection. Identical predictions, different widths}{outline.\thesection}
Can a fluctuation actually catch the residual by $t_N$? We construct two laws with the same limiting trajectory. Only one amplifies the fluctuation fast enough to attain the bound.
\begin{theorem}[Identical limits]\label{atomic}
For each $0<c<2$ there is a bounded $C^\infty$ scalar ridge activation with bounded derivatives, two inputs $1,-1$, zero labels, and two compactly supported initial laws $\ctrllaw,\unstlaw$. The infinite-width predictions are identical at all times with $L(t)\asymp(1+t)^{-c}$, yet
\begin{align*}
 B_N^{\ctrllaw}\asymp E_{N,q}^{\ctrllaw}&\asymp N^{-1/2},\\
 B_N^{\unstlaw}\asymp E_{N,q}^{\unstlaw}&\asymp(\log N)^{-\gamma}.
\end{align*}
The claims hold in gradient flow and at all sufficiently small fixed steps. These examples satisfy the Euclidean regularity conditions R1--R3 of \citet{gb}.
\end{theorem}

To keep bias below $\epsilon$ the control needs $N\asymp\epsilon^{-2}$, while the unstable law needs $\log N\asymp\epsilon^{-1/\gamma}$.

\paragraph{How the two laws differ.} Group $\sA$ drives the common trajectory. Groups $\sB,\sC$ determine its sensitivity to sampling. Set $p=2/c$, with local step $\eta=h/2$ or half-time in flow. On disjoint intervals and their reflections, prescribe the two outputs in translated coordinates.
\begin{center}
\small
\begin{tabular}{@{}llll@{}}
\toprule
Group & Mass & Control $\ctrllaw$ & Unstable $\unstlaw$\\
\midrule
$\sA$ & $a$ & $(-D(x),0)$ & $(-D(x),0)$\\
$\sB$ & $b_0$ & $(0,0)$ & $(y_B^2/2,y_B)$\\
$\sC$ & $l$ & $(\pm q_0,0)$ & $(0,x_C)$\\
\bottomrule
\end{tabular}
\end{center}
The masses sum to one and are positive. Initially $x=y_B=0$. We draw the signs of the constant patches and of $x_C=\pm q_0$ with equal probabilities. For $c\le1$, take $D(0)>0$ and $D'=-D^{p/2}$ on the positive ray. At infinite width the signs balance, so only $\sA$ moves. In flow $d=aD$ satisfies
\[
 f_\infty=(-d,0),\quad \dot d=-a^{1-p}d^{p+1},\quad d\asymp t^{-1/p}.
\]
The discrete recursion has the same rate. For $1<c<2$ we replace the single active patch by smooth quadratic wells with the same decay rate (Appendix~\ref{flowsharp}).

\paragraph{The control retains the imbalance.}
Write $\hat a,\hat b,\hat l$ for the sampled group fractions. In the control the last two groups have constant outputs, so the signed sample contribution $\delta$ of $\sC$ never changes. For a single active location let $d_A=\hat aD$. The first residual is $r_1=d_A-\delta$ and $\dot d_A=-\hat a^{1-p}d_A^p r_1$. On typical samples $r_1$ tends to $(-\delta)_+$, giving a leading mean residual $q_0\sqrt{l/(2\pi N)}$. Scalar comparison bounds the discrepancy by $C(|\hat a-a|+|\delta|)$ outside an exponentially small event.

\paragraph{The unstable law amplifies the imbalance.}
Now the same fluctuation enters on input 2. Write $v$ for the negative mean of $x_C$ within group $\sC$, so $v(0)=\delta/\hat l$ with the same law for $\delta$. On the indicated patches the residuals and equations of motion are
\begin{align}
 r_1&=d_A-\hat b y_B^2/2,\qquad r_2=\hat l v-\hat b y_B,\nonumber\\
 \dot d_A&=-\hat a^{1-p}d_A^p r_1,\quad
 \dot y_B=r_1 y_B+r_2,\quad\dot v=-r_2 .\label{minimodel}
\end{align}
GD takes Euler steps in the particle coordinates and recomputes $d_A=\hat aD(x)$. The $r_2$ terms cancel in the relative displacement $W=y_B+v$, leaving $\dot W=r_1y_B$. Even when $r_2=0$, motion can continue. As Figure~\ref{fig:first}C shows with $y_B=x$, either sign of the displacement reduces $r_1$.

\paragraph{Why the finite network fits first.}
Reflect signs to take $\delta>0$. Since $\dot r_2=-(\hat b+\hat l)r_2-\hat b r_1y_B$, the second residual becomes negative after a bounded time. At $r_1=0$ we then have $\dot r_1=-\hat b y_B r_2\ge0$. For typical masses $W$ stays bounded and $y_B/W$ stays bounded below by a positive constant after a fixed time. Integrating $\dot W/W$ and then the equation for $r_2$ gives
\[
 \int_0^t r_1\lesssim1+\log(1/|\delta|),\quad
 \int_0^t |r_2|\lesssim1+\int_0^t r_1 y_B\lesssim1 .
\]
Except with probability $O(N^{-1/2})$, $|\delta|\ge q_0/N$. Since loss decreases, the residual norm at $K_1 t_N$ is at most its time average. Its expectation is therefore at most $C K_1^{-1}(\log N)^{-\gamma}$ up to negligible terms. The limiting residual norm is of order $K_1^{-c/2}(\log N)^{-\gamma}$. Because $c/2<1$, taking $K_1$ large separates these two quantities. The reverse triangle inequality gives the lower bound on bias. Appendix~\ref{poly} proves the invariant regions, discrete estimates and smooth extension.

\section{Does the same race occur in tanh?}\label{standard}
\pdfbookmark[0]{\thesection. Does the same race occur in tanh?}{outline.\thesection}
The matched pair used a custom activation. Does the mechanism survive with a standard one? We now compare \emph{one} tanh network with its own infinite-width limit.

For a single training pair $u=y=1$ and compactly supported initialization, tanh gives $L(t)\sim1/(16t)$ but $B_N=O(N^{-1})$ (Appendix~\ref{tanhproof}). A second input lets two groups move apart while their linear effects cancel.

Take $\phi_u(w)=\tanh(uw)$ and inputs $\ell,m\ell$ with $\ell>0$, $m>1$. Set $x_i=\tanh(\ell w_i)$ for group $i\in\{A,B,C\}$ and
\[
 F(x)=(x,g(x)),\qquad g(x)=\tanh(m\operatorname{arctanh} x).
\]
With $F(1)=(1,1)$, choose $0<\zeta<1$, positive masses $a,b,l$ summing to one with $b<l$, and labels
\[
 y=a F(1)+(b-l)F(\zeta).
\]
These labels cover an open triangle as the masses vary, since $g(\zeta)>\zeta$. Multiply physical time by $\ell^2/2$ to obtain local time. With $r=y-f$, the exact flow is
\begin{equation}\label{xflow}
 \dot x_i=(1-x_i^2)^2(r_1+g'(x_i)r_2).
\end{equation}
Define positive constants
\begin{align*}
 s&=g'(\zeta), &c_0&=as/(1+s^2),\\
 \lambda_*&=-(1-\zeta^2)^2g''(\zeta),&
 \varrho&=(l+b)/(l-b),\\
 \lambda_0&=\lambda_*/\varrho,&d_N&=\lambda_0/(2s\log N).
\end{align*}

\begin{theorem}[One tuned weight]\label{natural}
For these fixed data and masses, there is a nonempty open rectangle of finite starting weights $(w_A^0,w_B^0)$ and a $C^1$ function $\Gamma$ on it. For every fixed pair in this rectangle, take $w_C^0=\Gamma(w_A^0,w_B^0)$ and sample the three locations with probabilities $(a,b,l)$. Then
\begin{equation}\label{tananswer}
 L(t)\sim\frac{(1+s^2)c_0}{32s t},\qquad
 B_N\sim E_{N,q}\sim \underbrace{c_0\sqrt{\frac{1+s^2}{2}}\,d_N}_{P_N}.
\end{equation}
The target admits a representation by a law supported on finite weights. The transition time is $t_N^\circ=(8s c_0d_N^2)^{-1}$.
\end{theorem}

\paragraph{An explicit instance.}
Take $\ell=\sqrt{2/5}$, $m=2$, $\zeta=1/2$ and $(a,b,l)=(1/4,1/4,1/2)$. Then $y=(1/8,1/20)$, $g(x)=2x/(1+x^2)$ and $\varrho=3$. We obtain $P_N\simeq0.03367/\log N$ and $t_N^\circ\simeq13.786\log^2 N$.

\paragraph{Where the groups can move.}
The infinite-width trajectory approaches $(1,\zeta,-\zeta)$. At these locations shift groups $\sB,\sC$ by $\Delta,-b\Delta/l$ in the $x$ coordinate. Their weighted shifts cancel on input 1. On input 2 the slopes agree because $g'$ is even, but the curvatures have opposite signs. The change on input 2 is therefore
\[
 \tfrac b2(1-b/l)g''(\zeta)\Delta^2+O(|\Delta|^3).
\]
Because $b<l$ and $g''(\zeta)<0$, either sign lowers the second output. This is the mechanism in Figure~\ref{fig:first}C with the roles of the two inputs exchanged.

\paragraph{Why tune one weight?}
We need the limit to approach saturation without exciting this motion. Write $D=1-x_A$ for the distance to saturation. Resolve $r$ along $(1,s)$ and $(s,-1)$. The first component relaxes quickly, leaving a normal residual of size $M$ in the second direction. With $v$ measuring relative displacement, the leading terms are
\[
 r\simeq M(s,-1),\quad M\simeq c_0D-c_2v^2,\quad
 \dot D\simeq-4sD^2M.
\]
Here a displacement $v$ changes $x_B$ by $\alpha_0 l v/(b+l)$ to first order, where $\alpha_0=(1-\zeta^2)^2$. Projecting the preceding Taylor expansion gives
\[
 c_2=\frac{-g''(\zeta)\alpha_0^2bl(l-b)}{2(1+s^2)(b+l)^2}>0 .
\]
Appendix~\ref{apptanh} constructs a local invariant graph. If $h_f$ is the deviation from this graph, then
\[
 \dot v=\lambda Mv+Jh_f,\qquad \dot h_f=-c_f h_f,
\]
where $c_f$ stays bounded below by a positive constant and $\lambda\to\lambda_0$. Put $Q(t)=\int_0^t\lambda M$. Variation of constants isolates one growing amplitude,
\[
 \mathfrak a=v(0)+\int_0^\infty e^{-Q(t)}J(t)h_f(t)\,\mathrm dt .
\]
With a local extension of the field, $v(t)-e^{Q(t)}\mathfrak a$ decays exponentially. Since $\partial_{x_C^0}\mathfrak a$ approaches $-1/\alpha_0$, the implicit function theorem lets us impose $\mathfrak a=0$ by choosing $w_C^0$ alone. Sampling the same locations changes the proportions and hence $\mathfrak a$ by order $N^{-1/2}$, with nonzero limiting variance after rescaling.

\paragraph{When the two terms meet.}
Along the tuned trajectory $D\sim(8s c_0t)^{-1/2}$. While $v^2\ll D$ the amplification exponent satisfies $Q\sim\lambda_0/(4sD)$. It reaches $\tfrac12\log N$ to leading order when $D\sim d_N$. The quadratic term then removes most of the deficit in order $\log N$ time, while the infinite-width limit needs order $\log^2 N$ for a comparable reduction. Both residuals stay close to the same ray through this transition, giving the leading constant in \eqref{tananswer}.

\section{Which runs finish first?}\label{stopsection}
\pdfbookmark[0]{\thesection. Which runs finish first?}{outline.\thesection}
For an RMS training tolerance $\epsilon$, let $T_N(\epsilon)=\inf\{t:\sqrt{2L_N(t)}\le\epsilon\}$, with $\inf\varnothing=\infty$. Define $T_\infty$ using $L$. When the finite network pulls away, the limit still has a residual of order $P_N$ in \eqref{tananswer}.

\begin{corollary}[Time to a target]\label{stopping}
For the tuned tanh flow of Theorem~\ref{natural} and every fixed $z>0$,
\[
 \frac{T_N(zP_N)}{T_\infty(zP_N)}\xrightarrow{\Prob}\min\{1,z^2\}.
\]
The largest discrepancy in expected training loss satisfies
\[
 \sup_t|\E L_N(t)-L(t)|\sim P_N^2/2 .
\]
\end{corollary}

At $z=1/2$ a typical run asymptotically takes one quarter of the limiting time. At $N=10^6$ the median is $2{,}689$ local units against $9{,}574$ at infinite width for $\epsilon=0.0012184$ (Figure~\ref{fig:forecast}A). The target must shrink. At a fixed positive target with a strict crossing at positive time the ratio tends to one. Rare initializations can make the mean time infinite (Appendix~\ref{hitcomp}).

\paragraph{Proof.}
Let $t_*=T_\infty(P_N)\sim t_N^\circ$. Since the limiting loss decays as $1/t$, $T_\infty(zP_N)/t_*\to z^{-2}$. The transition estimate in Appendix~\ref{apptanh} gives, for fixed $x>0$ away from one,
\[
 \frac{\sqrt{2L_N(xt_*)}}{P_N}\xrightarrow{\Prob}
 \begin{cases}x^{-1/2},&x<1,\\0,&x>1.\end{cases}
\]
Thus a target above $P_N$ is reached before the paths separate, whereas every target $zP_N$ below $P_N$ is crossed at $t_*$ to leading order. Monotonicity brackets the crossing even at $z=1$. Uniform integrability gives the expected loss statement (Appendix~\ref{losscross}).\hfill$\square$

\subsection{One fluctuation shifts several crossing times}
\pdfbookmark[1]{\thesubsection. One fluctuation shifts several crossing times}{outline.\thesubsection}
Two runs of the same width start with different imbalances. To see how this affects their finishing times, examine the short interval during which $v^2$ catches $D$. On the time scale $H_N=(\lambda_0 c_0 d_N)^{-1}$, $D$ is nearly constant at $d_N$. Substituting $M\simeq c_0d_N-c_2v^2$ into the growth equation gives the limiting equation for $U=\sqrt{c_2/(c_0d_N)}\,v$,
\[
 U'=U(1-U^2).
\]
Write $u$ for time in these units. If $e^{-u}U(u)\to g_0$ as $u\to-\infty$, the remaining fraction of the residual is
\[
             1-U(u)^2=(1+g_0^2e^{2u})^{-1}.
\]
A larger incoming displacement therefore advances every crossing by the same amount on this scale.

\paragraph{Reading the displacement from the counts.}
Let $\widehat p$ be the first two sampled fractions. Write $p_*=(a,b)^\top$ and $\Sigma=\operatorname{diag}(p_*)-p_*p_*^\top$. Differentiate $\mathfrak a$ in these two masses at $p_*$ with fixed locations and third mass set by normalization. The resulting row $L_*$ is nonzero. Put
\[
 \varsigma^2=L_*\Sigma L_*^\top,\quad
 G_N=\sqrt N\,L_*(\widehat p-p_*)/\varsigma .
\]
The multinomial central limit theorem gives $G_N\Rightarrow G\sim\mathcal N(0,1)$. Let $Q_0$ be $Q$ along the tuned infinite-width path. Define $b_N$ by the late crossing
\[
 \sqrt{\frac{c_2}{c_0d_N}}\,\frac{\varsigma e^{Q_0(b_N)}}{\sqrt N}=1.
\]
This is when the linearly amplified displacement has unit standard deviation in the $U$ coordinate.

\begin{theorem}[A common random delay]\label{delay}
Under the assumptions of Theorem~\ref{natural}, $b_N\sim t_N^\circ$. For any finite collection of fixed $0<z<1$, jointly on events of probability tending to one,
\begin{equation}\label{common}
 \frac{T_N(zP_N)-b_N}{H_N}
 =-\log|G_N|+\frac12\log\frac{1-z}{z}+o_{\Prob}(1).
\end{equation}
\end{theorem}

Appendix~\ref{fine} matches the incoming amplitude to $G_N$ for $u=(t-b_N)/H_N$ and inverts the residual profile. A run with twice the absolute imbalance $|G_N|$ reaches each of these targets about $H_N\log 2$ earlier. Although $H_N/t_N^\circ=4/\log N$, replacing $b_N$ by $t_N^\circ$ can cost more than $H_N$. Appendix~\ref{steps} extends the result to GD with its own tuning and centering.

\begin{figure*}[t]
\centering
\includegraphics[width=.99\textwidth]{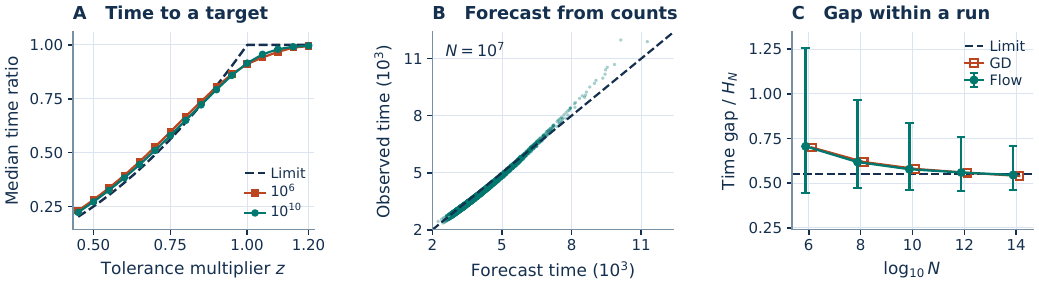}
\caption{\textbf{One initial imbalance shifts all crossing times in a tanh run.}
\textbf{A.} Median time to residual $zP_N$ divided by the infinite-width time, using $2{,}048$ draws per width. The dashed curve is $\min(1,z^2)$.
\textbf{B.} Predicted and observed times to $P_N/2$ for $4{,}096$ fresh runs at $N=10^7$. The diagonal marks agreement.
\textbf{C.} Time between $.75P_N$ and $.50P_N$ in the same run, divided by $H_N$. Points show medians and bars show the 10th to 90th percentiles for flow. The dashed line is $(\log3)/2$ (Appendices~\ref{hitcomp} and~\ref{appforecast}--\ref{pairdata}).}
\label{fig:forecast}
\end{figure*}

\paragraph{Predicting a run before training it.}
At $z=1/2$ the target term vanishes. To estimate the delay, write $I'(x)=(1-x^2)^{-2}$ and differentiate $I(x_B)-I(x_C)$ in the first two group proportions. By \eqref{xflow} its time derivative is $(g'(x_B)-g'(x_C))r_2$, so the motion common to the two groups disappears. One infinite-width solution and its derivatives suffice to estimate $b_N$ and convert the counts of each run into $\widehat G_N$ (Appendix~\ref{appforecast}). We stored the forecasts
\[
 \widehat T_N=\widehat b_N-H_N\log|\widehat G_N|
\]
for $4{,}096$ fresh draws at $N=10^7$ before simulating their paths. Here $H_N\log 2$ is about $616$ local time units. The median absolute relative error was $2.61\%$, compared with $14.10\%$ when assigning the observed median to every run. The rank correlation was $0.986$ (Figure~\ref{fig:forecast}B).

\paragraph{Canceling the delay.}
Subtract two crossing times in the same run. Both $b_N$ and $-\log|G_N|$ cancel, so going from $.75P_N$ to $.50P_N$ should take $H_N(\log 3)/2$. The median gap in units of $H_N$ falls from $.706$ at $10^6$ to $.546$ at $10^{14}$, close to $.549$ (Figure~\ref{fig:forecast}C). At the largest width the 10th-to-90th percentile span is $.250$ within runs and $3.305$ across distinct runs.

In a three-input example the common delay also largely cancels, but at $N=2^{52}$ the median gap is still only $.162H_N$ against a limiting $.549H_N$ (Appendices~\ref{criterion} and~\ref{pairdata}--\ref{threeforecast}).

\section{When does the time advantage disappear?}\label{fragile}
\pdfbookmark[0]{\thesection. When does the time advantage disappear?}{outline.\thesection}
At infinite width the tuned groups balance perfectly. Sampling breaks that balance. But a spread within groups lets the infinite-width network fit early too.

In the matched example at $c=1$ and $N=10^6$, spreading group $\sB$ over $\pm0.01$ lowers the largest observed bias on input 1 from $0.02125$ to $2.25\cdot10^{-7}$ (Figure~\ref{fig:widths}, Appendix~\ref{spreadproof}). In GD even a smooth density can sustain the instability if one step collapses an interval to a point (Appendix~\ref{appreset}).

\paragraph{Two sources of growth.}
In tanh flow, add independent noise $\sigma Z$ to each draw from the three-atom law $\rho_0$. Let $Z$ have an even smooth density $\psi$ supported on $[-1,1]$. We compare each sample with the limit for the same law $\mu_\sigma$.

Two neurons within $\sB$ separate at rate $\lambda_*$ per unit of accumulated normal residual. The centers move more slowly because their linear effects must cancel. Projecting onto the direction orthogonal to $(\sqrt b,\sqrt l)$ gives
\[
 \frac{(\sqrt l,-\sqrt b)
   \operatorname{diag}(\lambda_*,-\lambda_*)
   (\sqrt l,-\sqrt b)^\top}{l+b}=\frac{\lambda_*}{\varrho}=\lambda_0 .
\]
Even a spread smaller than $N^{-1/2}$ can therefore win. Comparing $\sigma e^{\varrho Q_0}$ with $N^{-1/2}e^{Q_0}$ at $Q_0\sim\tfrac12\log N$ puts the boundary at $\sigma=N^{-\varrho/2+o(1)}$.

\begin{figure*}[t]
\centering
\includegraphics[width=.99\textwidth]{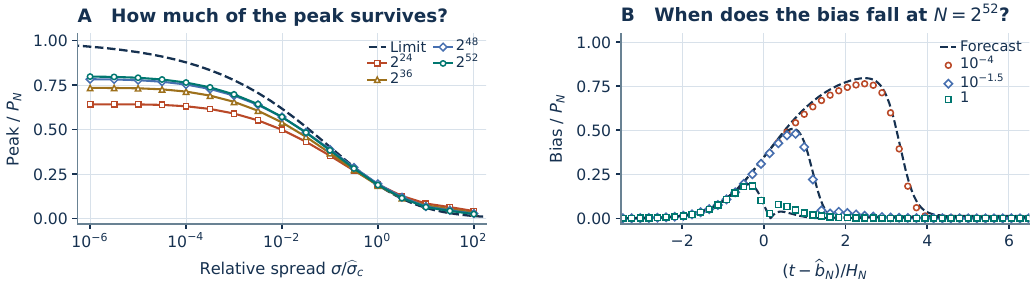}
\caption{\textbf{When the infinite-width network also fits early, the bias shrinks.}
\textbf{A.} Peak bias as a fraction of $P_N$ across four widths. The horizontal axis measures the initial spread relative to the estimated transition scale.
\textbf{B.} At $N=2^{52}$ a larger spread cuts short the time the predictions spend apart. Markers show simulations at three relative spreads and dashed curves show finite-width predictions (Appendix~\ref{gpu}).}
\label{fig:critical}
\end{figure*}

\begin{theorem}[When spread suppresses the advantage]\label{phase}
In tanh flow, $L^{\mu_\sigma}(t)\le C/(1+t)$ uniformly for small $\sigma$. Let $\sigma=N^{-\beta+o(1)}$, $\beta>0$, and $h_\beta=2\beta/\varrho$. For fixed $z>0$,
\begin{align}
 \frac{T_\infty^{\mu_\sigma}(zP_N)}{t_N^\circ}
 &\to \min\{z^{-2},h_\beta^2\},\nonumber\\
 \frac{T_N^{\mu_\sigma}(zP_N)}{t_N^\circ}
 &\xrightarrow{\Prob} \min\{z^{-2},h_\beta^2,1\}.
 \label{timelaw}
\end{align}
If $\beta>\varrho/2$, then $B_N^{\mu_\sigma}\sim E_{N,q}^{\mu_\sigma}\sim P_N$. If $\beta<\varrho/2$, both errors decay polynomially.

At $\beta=\varrho/2$, there is a scale
\[
 \begin{aligned}
 \sigma_c(N)&\sim C_* N^{-\varrho/2}(\log N)^\theta,\\
 \theta&=\frac{\varrho-1}{2}+
 \frac{\varrho\alpha_0 b l\,g''(\zeta)^2c_0}{s(b+l)^3(1+s^2)}
\end{aligned}
\]
with $C_*>0$. If $\sigma/\sigma_c(N)\to\xi\in[0,\infty]$, then
$B_N^{\mu_\sigma}/P_N\to\mathcal F(\xi)$, where $\mathcal F$ is continuous, $\mathcal F(0)=1$ and $\mathcal F(\infty)=0$.
\end{theorem}

\paragraph{Why the earlier crossing wins.}
In units of $t_N^\circ$, ordinary fitting takes time $z^{-2}$ and the spread reaches the residual at time $h_\beta^2$. Both networks have these two routes to the target. Only the finite network has a third, the sampling fluctuation that catches the residual at time one. Taking the earliest time gives \eqref{timelaw}.

At the boundary, the limiting growth equation of Section~\ref{stopsection} acquires a second amplitude $V$ for the spread within $\sB$,
\[
 U'=RU,\quad V'=\varrho RV,\quad R=1-U^2-V^2.
\]
Write $R_{x,y}$ for the solution with $e^{-u}U\to x$ and $e^{-\varrho u}V\to y$ as $u\to-\infty$. The limit has $U=0$ while the finite network receives the random displacement. For $0<\xi<\infty$ this gives
\[
 \mathcal F(\xi)=\sup_{u\in\R}
 \left|R_{0,\xi}(u)-\E R_{|G|,\xi}(u)\right|.
\]
The logarithmic factor in $\sigma_c$ comes from the first correction to the relative growth rates. To see why the spread cuts off amplification, observe that once a positive fraction of group $\sB$ separates, its neurons have different slopes. The matrix of inner products of the two prediction gradients then becomes positive definite. This limits further growth of the displacement (Appendices~\ref{spreadtrans} and~\ref{fine}).

\paragraph{Bias and time savings disappear at different scales.}
In the normalized example $\varrho=3$ and $\theta\simeq1.26844$. At the target $P_N/2$, dividing the two times in \eqref{timelaw} gives
\[
 \frac{T_N^{\mu_\sigma}(P_N/2)}{T_\infty^{\mu_\sigma}(P_N/2)}
 \xrightarrow{\Prob}
 \begin{cases}
  1 & \beta\le3/2,\\
  (3/(2\beta))^2 & 3/2<\beta<3,\\
  1/4 & \beta\ge3.
 \end{cases}
\]
For example, if $\sigma=N^{-3/2}$ then $\sigma/\sigma_c\to0$, so the full leading bias survives. Yet the time ratio tends to one. Both networks fit on the same leading time scale while their predictions separate during a shorter transition.

\paragraph{Checking the transition.} At $N=2^{52}$ and the estimated critical spread, the observed peak is $.1889P_N$ against the prediction $.18976P_N$. At smaller spreads the limiting curve overestimates the peak (Figure~\ref{fig:critical}). Appendix~\ref{gpu} tests an approximation that retains the time dependence of the growth rates.

A shift of an entire group has a different effect. It changes the initial displacement itself, so the limit can exploit the direction that sampling would otherwise excite. At $N=10^8$, shifting the third starting weight by $-0.001$ or $+0.001$ leaves about $10\%$ or $16\%$ of the original peak, respectively (Figure~\ref{fig:sens}B).

The order of limits matters for the spread. One smooth density can retain nearly the entire bias over any prescribed finite range of sufficiently large widths (Appendix~\ref{appfinite}). Yet for each sufficiently small \emph{fixed} spread the bias eventually falls as $O_\sigma(N^{-1})$. The reason for the extra power is that once the spread limits the growth, the prediction admits a uniform expansion in the sampled law. Its first variation has mean zero (Appendix~\ref{subcritical}).

\section{Related work}\label{related}
\pdfbookmark[0]{\thesection. Related work}{outline.\thesection}
Mean-field theory describes two-layer networks as interacting particles \citep{mei2018}. Fluctuation limits quantify the initial sampling noise and its evolution \citep{sirignano2020,chen2020}. \citet{bp2023,onset,bap} study kernel fluctuations, the onset of variance-limited behavior and time-dependent corrections to scaling. In our examples the important fluctuation is a relative motion that cancels in the linearized prediction. We follow it until its quadratic contribution matches the remaining residual. This explains why the lower bound survives averaging over initializations, even though the initial imbalance has mean zero.

\citet{gwb} use local curvature to extend propagation of chaos beyond logarithmic time in a single-index setting. Our upper bound builds on the residual-dependent stability approach of \citet{gb}. They also treat data sampling and time discretization. Fixing both isolates the obstruction due to initialization. \citet{bbk} combine a time cutoff and long-time control for time-averaged errors in Stein variational gradient descent. Here loss monotonicity controls every time after the cutoff.

Instability at logarithmic times also occurs for Vlasov systems near unstable equilibria \citep{hkn}. Here the infinite-width network continues to learn, and the shrinking residual sets the rate of amplification. Empirical studies also find that the width needed to track training can grow with time \citep{vyas2023}.

\section{What determines the required width?}
\pdfbookmark[0]{\thesection. What determines the required width?}{outline.\thesection}
The limiting training residual bounds how fast a fluctuation can grow. Whether it grows depends on how the groups respond to sampling. In the matched pair with $1/t$ loss, one initialization requires width of order $\epsilon^{-2}$. The other requires $\log N$ of order $\epsilon^{-1}$ because its finite network can fit earlier.

In tanh, the same competition explains why an early finish depends on both the target tolerance and the spread of the weights. Whether one fixed smooth density can sustain logarithmic bias in gradient flow at arbitrarily large widths remains open.

To predict an individual run in our tanh model, perturb the initial proportions and track the groups. Their response reveals what the original trajectory leaves out. \emph{Even exact knowledge of the unperturbed predictions leaves room for exponentially different width requirements.}
\label{mainend}

%% file: statements.tex
\section*{Impact Statement}
The examples quantify how much width can be needed to track training on fixed data. Applying worst-case estimates to typical training runs could lead to excessive compute budgets. The results concern optimization time and training predictions. They give no guarantee about test error or computational cost per step.

\section*{AI Disclosure Statement}
OpenAI ChatGPT with Codex assisted with literature searches, mathematical derivations, code, numerical checks, plots and writing. The computational checks test selected identities and simulations. Independent verification of the mathematical arguments and experiments by the authors is completed.

%% file: upper.tex
\section{The uniform bound and its endpoint}\label{proofupper}
\pdfbookmark[0]{\thesection. The uniform bound and its endpoint}{outline.\thesection}
We supply the estimates for Theorem~\ref{upper}. Constants are allowed to depend on the fixed problem and the moment order. Write $\|V\|_N^2=N^{-1}\sum_i|V_i|^2$ on parameter arrays. Put $g(V)=N^{-1}\sum_i\Phi(V_i)$, and take adjoints with the indicated normalized inner products. In these metrics \eqref{gd} is the gradient step of $\mathcal L(g(V))$. In particular
\[
 \langle H(V)U,U\rangle_N
 =\|Dg(V)U\|^2+
 \frac{1}{N}\sum_i\ip{g(V)-y}{D^2\Phi(V_i)[U_i,U_i]},
\]
so $-C\|g(V)-y\|I\preceq H(V)\preceq \mathcal B I$ with a finite $\mathcal B$ independent of $N$. We use $\mathcal B$ as a bound on the absolute Hessian norm. The usual Taylor inequality gives loss decrease at least $h(1-h\mathcal B/2)\|\nabla\mathcal L\|_N^2$ if $h\mathcal B<2$.

Let $X_i^k$ follow the deterministic infinite-width update from the same initial points as the trained weights $W_i^k$. These are independent across $i$ at each time. Set $\delta_{f,k}=g(X^k)-f_\infty(kh)$, $r_k=y-f_\infty(kh)$ and $\mathcal E_k=\|W^k-X^k\|_N$. On the segment between the arrays, the residual norm is bounded by $\|r_k\|+\|\delta_{f,k}\|+C\mathcal E_k$. Every eigenvalue of $I-hH$ therefore has magnitude at most $1+Ch(\|r_k\|+\|\delta_{f,k}\|+\mathcal E_k)$, including negative eigenvalues because $h\mathcal B<2$. The additional forcing of the infinite-width update relative to the empirical update at $X^k$ is $hDg(X^k)^*\delta_{f,k}$. Integrating the derivative along the segment yields
\begin{equation}\label{boot}
 \mathcal E_{k+1}\le[1+Ch(\|r_k\|+\|\delta_{f,k}\|+\mathcal E_k)]\mathcal E_k+Ch\|\delta_{f,k}\|.
\end{equation}
In flow, the quadratic form lower bound gives the corresponding upper right derivative bound for $\mathcal E$. The Lipschitz constants here use only the fixed feature bounds.

Put $K=\lfloor T/h\rfloor$. For any polynomial horizon $T\ge 1$ the event $\max_{k\le K}\|\delta_{f,k}\|\le N^{-1/3}$ has complement of probability $O_A(N^{-A})$ for every fixed $A$, by coordinatewise bounded concentration and a union bound. In flow first use threshold $N^{-1/3}/2$ on a mesh of spacing $N^{-1/2}$ and use bounded velocities between mesh points. Up to and including a candidate first exit from $\mathcal E\le N^{-1/6}$, \eqref{boot} implies
\[
 \max_{j\le K}\mathcal E_j\ \le\ C T N^{-1/3}
  \exp\{C\tau_K+CT(N^{-1/6}+N^{-1/3})\},
\]
with the maximum stopped at that exit. When $0<c<2$, take $T=\epsilon(\log N)^{2/(2-c)}$ and use $\tau_K\le C'(1+T)^{1-c/2}$. For small fixed $\epsilon$ this is $o(N^{-1/6})$, excluding exit. For $c\ge2$ take $T=N^\epsilon$ and use $\tau_K\le C'\log(2+T)$. Choosing $\epsilon$ so that $\epsilon(1+CC')<1/6$ suffices. After this horizon, the bounded infinite-width loss envelope and monotonicity of the empirical loss from time $K$ give discrepancy at most $C(T^{-c/2}+N^{-1/6})$ for all subsequent times. Taking moments, boundedness on the exceptional event proves the claims. In particular $c=2$ gives some positive power of $N$ for each fixed model.

\paragraph{Mere convergence.}
Even without a decay envelope, $L(t)\to0$ suffices for uniform convergence in every finite moment. First take a fixed large horizon with limiting residual below $\epsilon$ thereafter. On this fixed interval the globally Lipschitz dynamics and the same concentration argument give convergence of the path supremum in $L^q$. The triangle inequality and empirical loss monotonicity then bound the limiting upper error by $2\epsilon$. Let $\epsilon\downarrow0$. This observation explains why a counterexample to convergence itself is impossible in this class.

%% file: matched.tex
\section{Proof of the matched construction}\label{poly}
\pdfbookmark[0]{\thesection. Proof of the matched construction}{outline.\thesection}
We prove Theorem~\ref{atomic} for one fixed scalar activation at each $0<c<2$. We use local time equal to half physical flow time and local step $\eta=h/2$. Norms on the two predictions include the RMS factor $1/\sqrt2$. Constants below may depend on the chosen activation and step. Write $a,b_0,l$ for the three limiting group proportions and $\hat a,\hat b,\hat l$ for their empirical values. For the recursions below we abbreviate $(\hat a,\hat b,\hat l)$ by $(A,B,L)$ and $(r_1,r_2)$ by $(r,s)$. Here $L$ without a time argument is a mass.

\subsection{One activation and a common limiting path}\label{flowsharp}
\pdfbookmark[1]{\thesubsection. One activation and a common limiting path}{outline.\thesubsection}
Use the table in Section~\ref{main}. A local coordinate on a positive interval is a translation of $w$. Prescribing the first and second components there amounts to prescribing $\varphi$ on that interval and its negative reflection. Choose disjoint intervals for all distinct assignments, using two flat intervals for the signed constants. Smooth cutoffs outside fixed buffers give bounded features with bounded derivatives. The two laws sample their respective intervals with the specified probabilities. At infinite width under both laws the signed contributions of group $\sC$ cancel. Only $\sA$ contributes to the residual, which is $(d,0)$.

We record the needed properties of $\sA$ together for all exponents. Under a given nonnegative bounded history $r$ of the first residual, write $Z_t(r)$ for its positive deficit including its mass, and $Z_t^N(r)$ for the empirical analogue. Thus $d(t)=Z_t(d)$. For $p=2/c$, $\gamma=1/(p-1)$, the required properties are
\begin{enumerate}
\item $d(t)\asymp(1+t)^{-1/p}$.
\item The deficit is nonincreasing, with $0\le z-z^+\le C\eta rz$ for $z=Z_t^N(r)$, or $0\le-\dot z\le Crz$ in flow.
\item Uniformly in these histories and in $t$, $|Z_t^N(r)-Z_t(r)|\le E_N$ with $\|E_N\|_{L^q}=O_q(N^{-1/2})$. Up to each horizon $T$ with $C(E_N+Q)\le\varepsilon_0d(T)$, any nonnegative residual $r(t)=Z_t^N(r)-Q(t)$ with $\sup_{t\le T}|Q(t)|\le Q$ satisfies
\begin{equation}\label{activecontrol}
 \sup_{t\le T}|r(t)-d(t)|\le C(E_N+Q).
\end{equation}
\end{enumerate}

For $0<c\le1$ place $\sA$ on the last positive ray and take an atom at $x=0$. With $v=p/2-1\ge0$ set
\begin{equation}\label{shape}
 D(x)=(D_0^{-v}+vx)^{-1/v}\quad(v>0),\qquad D(x)=D_0e^{-x}\quad(v=0).
\end{equation}
Then $D'=-D^{p/2}$ and $x^+=x+\eta rD^{p/2}$. In flow, $D^{1-p}$ increases at rate $(p-1)r$. In GD the increment is $(p-1)\eta r(1+O(\eta rD^{p-1}))$. In particular along the limiting path $(aD)^{-p}$ grows at a rate bounded above and below by positive constants. The single-atom empirical error at any common history is at most $D_0|A-a|$. For \eqref{activecontrol} one can either use the estimates in Appendix~\ref{clocklemma} with a point mass in the starting coordinate, or argue directly as follows. In the variable $V=D^{1-p}/(p-1)$ the flow adds $\int r$ and the step has derivative in $V$ between zero and one and derivative in $r$ at most $\eta(1+O(\eta/V(0)))$ on $0\le r\le1$, by differentiating the displayed update for $x$. At large $t$, $V(d)\sim\int_0^t d$ (use a left sum for GD) and $t\,d(t)/V(d)\to\gamma/(\gamma+1)$ by taking increments of $V^{1+\gamma}$. If the history stays within $\varepsilon_0d(T)$ of $d$ through time $T$, the Lipschitz factor of the deficit in its past history is thus at most
\[
 (1+O(\eta/V(0)))\,\frac{\gamma}{\gamma+1}(1-C\varepsilon_0)^{-\gamma-1}+o(1)<1
\]
at late times. Take $\eta$ and then $\varepsilon_0$ small, with $\eta=0$ in this estimate for flow. A finite initial segment is controlled by Lipschitz dependence. A first violation of \eqref{activecontrol} is excluded by the strict contraction, after increasing $C$.

For $1<c<2$ use the compact collection of quadratic wells in Appendix~\ref{clocklemma}, case $\gamma>1$. This avoids the nonsmooth endpoint of the power patch. Group $\sA$ then has a smooth conditional density. With local step $\eta$, the product factors in that appendix are $(1-\eta\nu_n r_i)^2$, or $\exp(-2\nu_n\int r)$ in flow. The decrement bound follows immediately. The same integral comparison, with $S=\eta\sum r_i$ or $S=\int r$, gives $d\sim K S^{-\gamma}$ on the limiting path and $S^{\gamma+1}\sim (\gamma+1)Kt$. The coefficient error bound \eqref{empc} is independent of the step. Interpolation of the histories as in \eqref{contractclock} gives the same limiting Lipschitz factor $\gamma(1-\varepsilon_0)^{-\gamma-1}/(\gamma+1)<1$. This proves all three properties by the preceding continuation argument. Take the initial magnitude small and use histories bounded by one throughout. The rays and wells have integrable derivatives of orders one through three. The other patches are compact, the labels vanish and the inputs have second moment one.

\subsection{The control law}
\pdfbookmark[1]{\thesubsection. The control law}{outline.\thesubsection}
Let $\delta$ be the signed mean contribution of $\sC$ in the first coordinate. The group fractions lie in a fixed small neighborhood of their means and $|\delta|$ is small outside an exponentially unlikely event. Then $r=z-\delta$ starts positive and stays nonnegative and nonincreasing by property 2 for sufficiently small $\eta$. Apply \eqref{activecontrol} with $Q=|\delta|$ until the size condition first fails. At that time $d$ and $r$ are $O(E_N+|\delta|)$ by the bounded ratio of successive limiting deficits, or by continuity in flow. Monotonicity gives the bound for all later times. This yields $E_{N,q}^{\ctrllaw}=O_q(N^{-1/2})$, since predictions are bounded even on the exceptional event. If the limiting residual is positive, every active deficit vanishes by its scalar update, whereas a negative shift forces a positive limit. Hence $r(\infty)=(-\delta)_+$. The central limit theorem and uniform integrability give $\E(-\delta)_+\sim q_0\sqrt{l/(2\pi N)}$. Taking late deterministic times and bounding the exceptional event proves the matching bias lower bound.

\subsection{The unstable law}
\pdfbookmark[1]{\thesubsection. The unstable law}{outline.\thesubsection}
Put $\delta=-N^{-1}\sum_{i\in\sC}x_{C,i}^0$, $v$ equal to the negative conditional mean of $x_C$, $y$ equal to the group-$\sB$ displacement, and $W=y+v$. Reflect signs if necessary so $\delta>0$. We treat the small-shift exception below. The updates are
\begin{align}
 r=z-By^2/2,\qquad s=Lv-By,\qquad
 \binom{y^+}{v^+}&=
 \begin{pmatrix}1+\eta(r-B)&\eta L\\ \eta B&1-\eta L\end{pmatrix}
 \binom yv,\qquad (y_0,v_0)=(0,\delta/L),\label{matrix}\\
 W^+&=W+\eta r y,\qquad s^+=(1-\eta(B+L))s-\eta B r y .\label{Ws}
\end{align}
The flow equations follow by replacing each difference quotient by the derivative. Up to any fixed time, as the initial mass and coefficient errors and $\delta$ vanish, the scaled variables $(y,v)/\delta$ approach the linear solution obtained by setting $r=d$ and the masses to their limiting values. This follows by finite-time Lipschitz dependence, since the equation for $z$ is perturbed only through the history $r$ and the empirical coefficient errors are uniformly bounded by property 3.

For that linear solution the two coordinates stay nonnegative and $W$ is increasing. The fraction $f=y/W$ obeys
\[
 f^+-f=\eta\frac{L-(B+L)f+rf(1-f)}{1+\eta rf}.
\]
Below a small positive fraction the numerator is bounded below, and the update is increasing in $f$ for small steps. Thus $f$ stays bounded away from zero after a fixed time. In \eqref{Ws} the forcing proportional to $dy$ then dominates the geometrically decaying initial term. In flow use the same comparison with the exponential kernel. Hence $s<0$ at a fixed late time, and by continuity the sampled orbit has $s<0$ there and $r>0$ up to it when the above perturbations are small. The coefficient error exceeds any fixed tolerance with exponentially small probability by the bounded differences bound of Appendix~\ref{clocklemma}.

Thereafter $s\le0$ gives $0\le y^+\le(1+\eta r)y$ and $r^+\ge(1-C\eta)r$ by property 2 and $By^2/2\le z$. The sign of $s$ persists. In flow $\dot r\ge-Cr$ in the same region. Both $y$ and $v$ stay bounded by the bound on $z$ and the stable equation for $v$. Consequently all these paths remain within fixed buffers. Since $y/W$ stays bounded below, summing the increments of $\log W$ and then the stable convolution for $s$ gives
\[
 \eta\sum r_j\le C(1+\log(1/\delta)),\qquad
 \eta\sum |s_j|\le C(1+\eta\sum r_jy_j)\le C'.
\]
The integral bounds follow from $\dot W=ry$ and $\dot s=-(B+L)s-Bry$.

Conditional on at least $lN/2$ draws in $\sC$, only a bounded number of binomial atoms fall in $|\delta|<1/N$. Their total probability is $O(N^{-1/2})$ by Stirling's estimate. Taking $T$ nearest to $K_1(\log N)^{\gamma+1}$, loss monotonicity bounds the final empirical RMS residual by its time average. Its expectation is at most $C K_1^{-1}(\log N)^{-\gamma}+O(N^{-1/2})$, including exceptions. The limiting residual norm is at least $c_1K_1^{-c/2}(\log N)^{-\gamma}$. Choose $K_1$ large and fixed. Since $c/2<1$, the reverse triangle inequality gives the required mean bias. Theorem~\ref{upper} closes the proof.

%% file: smooth.tex
\section{Smooth initialization and the sharp constant}\label{appreset}
\pdfbookmark[0]{\thesection. Smooth initialization and the sharp constant}{outline.\thesection}
\begin{appthm}[A noninjective first step]\label{smooththm}
For every $0<c<2$ the matched rates of Theorem~\ref{atomic} hold for discrete descent with a fixed step satisfying $h\mathcal B<2$, a bounded $C^\infty$ scalar activation and two compactly supported $C^\infty$ initialization densities. All are independent of width. For $\unstlaw$, let $d_j$ be the primary limiting deficit and $S_j=\sum_{i<j}d_i$. For some $K,\kappa>0$ we have $d_j\sim K S_j^{-\gamma}$ and
\begin{equation}\label{exactrate}
 B_N^{\unstlaw}\sim E_{N,q}^{\unstlaw}\sim
 \underbrace{\frac{K}{\sqrt2}\left(\frac{2\kappa}{\log N}\right)^\gamma}_{P_N}.
\end{equation}
The peak occurs on the scale $(\log N)^{\gamma+1}$.
\end{appthm}

At infinite width the first GD step maps an entire interval to a point. Sampling leaves an $O_{\Prob}(N^{-1/2})$ displacement. The sufficient bounds can require widths near $10^{25}$ and $10^{16}$ steps even for a scale comparison.

\begin{appcor}[Time to a target in the discrete pair]\label{discretetime}
In steps, at $zP_N$ from \eqref{exactrate} for fixed $z>0$, the time ratio tends in probability to one for the matched control. For the unstable law,
\[
 \frac{T_N(zP_N)}{T_\infty(zP_N)}\xrightarrow{\Prob}\min\{1,z^{2/c}\},
 \qquad \sup_j|\E L_N(j)-L(j)|\sim P_N^2/2 .
\]
\end{appcor}

We prove Theorem~\ref{smooththm}. This proof is independent of the atomic transition calculation. Use inputs $1,-1$ with equal probability and labels zero. A positive scalar weight has output pair $(\varphi(w),\varphi(-w))$. Disjoint positive intervals and their negative reflections allow us to prescribe both coordinates on each interval. Local coordinates are translations of $w$. We take $h=2$ so the update is minus the ordinary transpose of the feature derivative times the output vector. Time in this appendix is the step index. The step is within the strict descent interval, as checked below.

\begin{figure}[t]
\centering
\includegraphics[width=.975\textwidth]{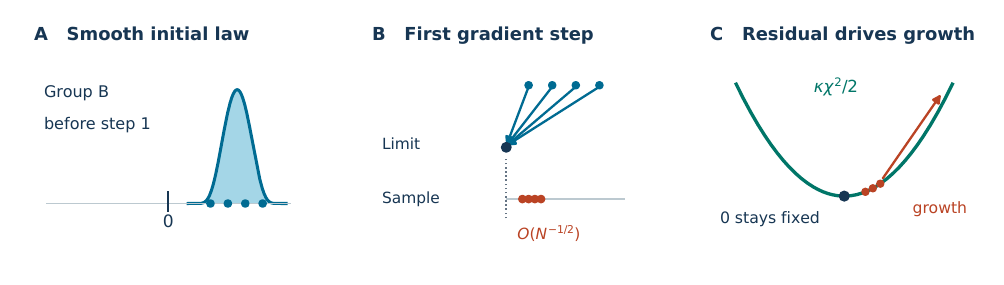}
\caption{\textbf{The singular step in Theorem~\ref{smooththm}.} A smooth interval of initial locations collapses to a point at infinite width. In the sample the same random multiplier acts on every location. One possible sign is shown. Subsequent training amplifies the displacement.}
\label{fig:construction}
\end{figure}

\subsection{The first step}\label{appfirst}
\pdfbookmark[1]{\thesubsection. The first step}{outline.\thesubsection}
Use probabilities $a=b_0=1/20$ and $l=9/10$. A draw belongs to one of three groups. All local draws below have smooth densities supported in the interiors of the specified intervals. A bump on $(u,v)$ may always be taken proportional to $\exp[-1/((x-u)(v-x))]$ there, zero elsewhere. In the two laws the groups $\sA,\sC$ are identical. The two versions of $\sB$ use different, disjoint patches of one activation.

\paragraph{Group $\sC$.}
Use output $(0,g_C)$, $g_C=1+\xi x$ with a symmetric smooth law near $x=0$ so $g_C$ initially lies in $[.999,1.001]$. The affine piece extends at least over $-.04\le g_C\le1.02$. Choose $\xi>0$ small and fixed. A smooth extension has $|g_C|\le1.06$ and first two derivatives at most $.05$ by first extending the identity as a compact smooth function of $g_C$ and then reducing $\xi$. Write $L$ for the empirical group mass.

\paragraph{Group $\sB$.}
Choose an interval scale $e>0$ small. Draw $\chi$ in $(e,2e)$. Set $H(\chi)=\int_0^\chi\psi(v)\,\mathrm{d}v$ on $|\chi|\le 5e$. The odd function $\psi$ vanishes for $|\chi|\le .06e$, equals $\chi$ on $[e,2e]$, and satisfies $|\psi'|\le 10/9$ and $|\psi|\le 3e$. For instance, on the positive half-line start with zero through $.08e$, slope $10/9$ to $.8e$, the identity through $2.2e$, and slope $-1$ to $4.4e$, then zero. Extend oddly and convolve with an even smooth probability bump of radius $.01e$. Outside $5e$, cut off the constant tails of $H$ over a fixed length. In particular $\|H\|_\infty=O(e^2)$ and the derivatives added by this cutoff are $O(e^2)$.

Let $R$ solve $R=l+b_0\E H(\chi)/R$ with the expectation conditional on group $\sB$. Thus $R\ge .9$ and $R=.9+O(e^2)$. Use $g_B=H/R$ for the second output in both laws. In law $\unstlaw$ use the first output $\kappa \chi^2/2$ on $|\chi|\le .02e$ and zero for $|\chi|\ge .05e$, with a smooth cutoff at scale $e$ and small fixed $\kappa>0$. In law $\ctrllaw$ choose two patches equiprobably with first outputs $+q_0$ and $-q_0$ constant throughout $|\chi|\le5e$, with small $q_0>0$. These constants can be tapered over a fixed outer buffer. Their empirical contribution is denoted $\delta$. In both laws the derivative of the first output vanishes on the initial interval.

\paragraph{Group $\sA$.}
The output is $(-D,0)$ with $D\ge0$ along its path. Its starting magnitude and the suprema of its first two derivatives are made sufficiently small after choosing $e,\kappa$. The construction is given below. No other output is active on these intervals.

Write $R_N$ for the empirical second output at step zero. Its expectation is $R$ and its single-draw variance is positive, since the groups have different values. In either law the first step of each $\sB$ particle is exactly
\begin{equation}\label{reset}
 \chi_i^1=(1-R_N/R)\chi_i^0.
\end{equation}
At infinite width this sends the entire interval to zero. In the sample, outside a fixed exponentially unlikely event, every $|\chi_i^1|<.01e$. At subsequent steps the second output $g_k$ comes only from $\sC$, with
\[
 g_1=N^{-1}\sum_{i\in\sC}g_C(x_i^0)-L\xi^2 R_N,\qquad
 g_k=g_1(1-L\xi^2)^{k-1}\quad(k\ge1).
\]
All $\sC$ particles move by a common translation. For $L$ close to $l$ the second output remains in the prescribed affine patch, since the initial deviations from the group average are at most $.002$. The path is uniformly Lipschitz in these empirical averages since $\sup_{k\ge1}k(1-l\xi^2/2)^{k-1}<\infty$. Its error is $O_q(N^{-1/2})$ in the $L^q$ norm of the path supremum. The second output at infinite width decays exponentially.

\paragraph{Global step condition.}
For each pair of patches the first output and its first two derivatives can be made bounded by $.02$ by choosing $\kappa,q_0$ and the $\sA$ scale small. The second component satisfies the bounds $1.06,.05,1.30$ for orders zero, one and two, respectively, since $(10/9)/.9<1.24$. Outside the intervals use zero with smooth joins. Negative weights simply interchange the components. Thus uniformly $\|\Phi\|_2<1.07$, $\|\Phi'\|_2<.06$, $\|\Phi''\|_2<1.31$ in ordinary two-dimensional Euclidean norm. Because the training inner product includes $1/2$ and $h=2$,
\[
 h\mathcal B\le .06^2+1.07\cdot1.31<2 .
\]
At infinite width the first update has derivative zero on the initial interval. Strict loss descent permits this. A requirement of invertibility of every infinite-width step would exclude it.

\subsection{The common decay mechanism}\label{clocklemma}
\pdfbookmark[1]{\thesubsection. The common decay mechanism}{outline.\thesubsection}
Let $\gamma=c/(2-c)>0$. Denote the primary limiting deficit by $d_j$ and write $S_j=\sum_{i<j}d_i$. We construct the law of $\sA$ so that for some $K>0$,
\begin{equation}\label{dclock}
 d_j\sim K S_j^{-\gamma},\qquad S_j^{\gamma+1}\sim(\gamma+1)Kj .
\end{equation}
For a nonnegative bounded history $r=(r_i)$ of primary residuals let $Z_j(r)$ be the deficit of $\sA$ at step $j$ under that history, averaging with its limiting mass. Write $Z_j^N(r)$ for its empirical version. Then $Z_j(d)=d_j$. We establish three estimates. For a bounded random $E_N$ with $\|E_N\|_{L^q}=O_q(N^{-1/2})$ for all fixed $q$,
\begin{align}
 &\sup_{j,r}|Z_j^N(r)-Z_j(r)|\le E_N,\label{empc}\\
 &|Z_{j+1}^N(r)-Z_j^N(r)|\le \omega r_j,\qquad Z_{j+1}^N(r)\le Z_j^N(r),\label{tiny}\\
 &|Z_j(r)-d_j|\le \theta\max_{i<j}|r_i-d_i|
 \quad\text{if } j\ge j_0,\quad
 \sum_{i<j}|r_i-d_i|\le\varepsilon_0 S_j,\label{contractclock}
\end{align}
for some $\theta<1$, $\varepsilon_0>0$. Here histories in the supremum are bounded by one, more than needed for the primary coordinate. We can make $\omega<1/4$. For the initial finite segment the last inequality holds with a finite constant in place of $\theta$, without the closeness condition. We give details for both ranges of $\gamma$.

\paragraph{Case $0<\gamma\le1$.}
Use a ray with coordinate $V$ related to the physical location $x$ by $V'=(\gamma K_0)^{-1/2}V^{(1+\gamma)/2}$, $D=K_0 V^{-\gamma}$ for a fixed $K_0>0$. Start with a bump on $V\in(V_0,2V_0)$ for $V_0$ large, and extend smoothly to the left. The physical ray has infinite length, and $D$ decreases exponentially or as an inverse power. This permits the stated derivative bounds and gives integrable derivatives through order three. The scalar update $x^+=x-rD'(x)$ gives
\[
 V^+=V F(r/V),\qquad
 F(s)=(1+\zeta s)^{1/\zeta},\quad
 \zeta=(1-\gamma)/2,\qquad F(s)=e^s\ \text{if }\zeta=0 .
\]
The derivative in $V$ lies in $[0,1]$ for $V_0$ large since $F-sF'$ starts at one and decreases. The derivative in $r$ is $1+O(1/V_0)$. The deficit decreases by at most $\sup|D'|^2 r$, giving \eqref{tiny}. At the limiting path, $S_j\to\infty$ since otherwise all deficits stay positive and bounded away from zero. We have $V_j=V_{\rm init}+S_j+O(\sum_{i<j}d_i^2/(V_0+S_i))=S_j+O(1+\log(1+S_j))$ uniformly over the initial bump. Hence \eqref{dclock} holds with $K=a K_0$ by taking increments of $S^{\gamma+1}$.

For any common history the final deficit is a bounded monotone function of initial $V$. Give non-$\sA$ draws the label $+\infty$ with deficit zero. Integration by parts and the empirical CDF inequality \citep{massart} prove \eqref{empc}, uniformly even for histories selected from the sample. For the last estimate, $V_j(r)\ge (1-\varepsilon_0)S_j$ and $|V_j(r)-V_j(d)|\le (1+O(1/V_0))\sum_{i<j}|r_i-d_i|$. The coefficient on the maximum difference thus has upper limit at most
\[
 (1+O(1/V_0))\frac{\gamma}{\gamma+1}(1-\varepsilon_0)^{-\gamma-1}<1
\]
after choosing $V_0$ large and $\varepsilon_0$ small.

\paragraph{Case $\gamma>1$.}
On disjoint intervals accumulating at one positive point put
\[
 \nu_n=\nu_*e^{-\sqrt n},\quad h_n=h_* n^{-2},\quad m_n=\nu_n^\gamma-\nu_{n+1}^\gamma,\qquad
 D_n(x)=\nu_n x^2/2\quad (|x|\le h_n).
\]
Extend each quadratic by a fixed smooth cutoff in $x/h_n$ supported on $(-2,2)$. Order-$j$ derivatives are $O_j(\nu_n h_n^{2-j})\to0$, proving smooth extension by zero at the accumulation point by the mean value theorem. Use $x=h_n U$ where $U$ has a fixed smooth probability density supported in $(1/2,1)$. Conditional masses are $\pi_n=m_n/(Z_*\bar c_n)$ with $\bar c_n=\nu_n h_n^2\E U^2/2$ and $Z_*=\sum_n m_n/\bar c_n<\infty$. The density derivatives are $O_j(\pi_n h_n^{-1-j})\to0$ because $\gamma>1$. This is a compactly supported $C^\infty$ density, including at the accumulation point. Small $\nu_*,h_*$ give all required bounds.

The update is $x^+=(1-\nu_n r)x$. Thus \eqref{tiny} follows, and
\[
 Z_j(r)=\frac a{Z_*}\sum_n m_n\prod_{i<j}(1-\nu_n r_i)^2 .
\]
In the empirical sum each coefficient is a mean of bounded initial deficits times a bin indicator. The sum of their expected absolute errors is $O(N^{-1/2}\sum_n\sqrt{\pi_n})=O(N^{-1/2})$. Changing one draw changes this sum of absolute errors by $O(1/N)$. Bounded differences give \eqref{empc} including its moment assertion. The products along the infinite-width trajectory lie between $e^{-4\nu_n S_j}$ and $e^{-2\nu_n S_j}$. Since the ratios $\nu_{n+1}/\nu_n$ are bounded below, comparing the sum with the integral against $\gamma v^{\gamma-1}\mathrm{d}v$ gives $d_j\asymp(1+S_j)^{-\gamma}$. Taking increments now gives $S_j\asymp j^{1/(\gamma+1)}$, so $\sum_i d_i^2<\infty$.

For $b=0,1$, the precise comparison as $S\to\infty$ is
\[
 \frac a{Z_*}\sum_n m_n(2\nu_n)^b e^{-2\nu_n S}
 \sim \frac{a\gamma\Gamma(\gamma+b)}{2^\gamma Z_*} S^{-\gamma-b}.
\]
Indeed $m_n$ integrates $\gamma v^{\gamma-1}$ over $[\nu_{n+1},\nu_n]$. After setting $u=Sv$, the upper endpoint times $S$ tends to $u$ for every fixed $u>0$ since $\nu_{n+1}/\nu_n\to1$. Bounded adjacent ratios supply the majorant $C(1+u)u^{\gamma-1}e^{-2u}$. In the reference product the log correction to $-2\nu_n S_j$ is $O(\nu_n^2\sum_i d_i^2)$ and does not change the equivalent. This proves \eqref{dclock} with $K=a\Gamma(\gamma+1)/(2^\gamma Z_*)$. Interpolating the two histories in the product gives
\[
 |Z_j(r)-d_j|\le\frac a{Z_*}\sum_n\frac{2\nu_n m_n}{1-\nu_n}
 e^{-2\nu_n(1-\varepsilon_0)S_j}\sum_{i<j}|r_i-d_i|.
\]
The coefficient times $j$ tends to $\gamma(1-\varepsilon_0)^{-\gamma-1}/(\gamma+1)$ by the same integral comparison. This proves \eqref{contractclock}. All fixed initial times have uniform Lipschitz bounds by direct differentiation.

Together the patches have bounded variation through the second derivative and bounded third derivative. The scalar inputs have unit second moment, labels vanish, and the initial laws are compactly supported. Thus the Euclidean regularity conditions R1--R3 of \citet{gb} hold. The auxiliary feature used in the first step is required only for this discrete construction.
\subsection{From the limiting trajectory to the empirical path}
\pdfbookmark[1]{\thesubsection. From the limiting trajectory to the empirical path}{outline.\thesubsection}
Throughout, the first empirical residual is $r_j=-f_{N,1}(j)$. On the limiting path the group $\sB$ contributes zero to the first output at every step in both laws. Thus $f_\infty(j)=(-d_j,g_j^\infty)$ with identical predictions including step zero. By \eqref{dclock} and exponential decay of $g_j^\infty$, the loss is asymptotic to a positive multiple of $j^{-2\gamma/(\gamma+1)}$.

We work on a fixed neighborhood of the limiting group proportions and initial averages, including $Z_0^N$ and $R_N$. Its complement has exponentially small probability. Shrink the neighborhood when needed, keeping it independent of $N$. For $\ctrllaw$ the shift $\delta$ is centered with single-draw variance $b_0 q_0^2$. The primary residual starts positive and
\[
 r_j=Z_j^N(r)-\delta,\qquad 0\le (1-\omega)r_j\le r_{j+1}\le r_j
\]
by \eqref{tiny}. For $\unstlaw$, $r_0=Z_0^N$, and after the first step
\begin{align}
 Y_1&=\frac{\kappa}{2N}\sum_{i\in\sB}(\chi_i^0)^2(1-R_N/R)^2,\qquad
 Y_j=\frac{\kappa}{2N}\sum_{i\in\sB}(\chi_i^j)^2,\nonumber\\
 r_j&=Z_j^N(r)-Y_j,\qquad
 \chi_i^{j+1}=\chi_i^j(1+\kappa r_j),\qquad
 Y_{j+1}=Y_j(1+\kappa r_j)^2.\label{amp}
\end{align}
The expression for $Y_1$ uses the same scalar factor for all particles. On this event $r_1>0$ by continuity, using \eqref{tiny} at step zero and shrinking the fixed neighborhood to make $Y_1$ small. While $r_j\ge0$, $Y_j\le Z_0^N$, and $Y_{j+1}-Y_j\le (2\kappa+\kappa^2) Z_0^N r_j$. Thus $r_{j+1}\in[0,r_j]$ by \eqref{tiny} and smallness of $Z_0^N$. To verify containment, the largest squared displacement is at most four times the average over $\sB$ because the initial coordinates lie in $(e,2e)$ and all multipliers coincide. Hence $\max_{i\in\sB}|\chi_i^{j+1}|^2\le 8 Z_0^N/(\kappa B)$ with $B$ the empirical group mass. Taking the maximum initial deficit small enough that this is below $(.02e)^2$ closes the induction. For $\ctrllaw$ the $\sB$ positions after the first step stay fixed.

Here is the path estimate common to the proofs. If $r_j=Z_j^N(r)-Q_j$ and $|Q_j|\le Q$ up to an index $J$, then
\begin{equation}\label{pathstab}
 \max_{j\le J}|r_j-d_j|\le C(E_N+Q)
 \quad\text{provided }C(E_N+Q)\le\varepsilon_0 d_J .
\end{equation}
First propagate the finite number of Lipschitz steps to $j_0$. Choose $C$ larger than the resulting constant and $1/(1-\theta)$. In the induction step the closeness condition follows from $S_j\ge j d_j$, and \eqref{empc}, \eqref{contractclock} prove the claim. For $\ctrllaw$ take $Q=|\delta|$ until this condition first fails. Thereafter both residuals are $O(E_N+|\delta|)$ by monotonicity and the bounded ratio of successive $d_j$. This proves the uniform moment bound. For the bias lower bound $r_j\to(-\delta)_+$ on the good event. A strictly positive limiting residual forces all active deficits to vanish by the ray or quadratic updates, and a negative shift forces a positive limit. Hence the terminal absolute first-coordinate bias is $q_0\sqrt{b_0/(2\pi N)}+o(N^{-1/2})$ up to exponentially small exceptions by the CLT and uniform integrability. Equivalently one may take a sufficiently late deterministic time for each $N$ and bound the bad event uniformly.

\subsection{Locating the peak for the smooth law}\label{appwindow}
\pdfbookmark[1]{\thesubsection. Locating the peak for the smooth law}{outline.\thesubsection}
Let $S_*=(\log N)/(2\kappa)$, $d_*=K S_*^{-\gamma}$ and $j(x)=\min\{j:S_j\ge x S_*\}$ for fixed $x>0$. Then
\begin{equation}\label{jtime}
 j(x)\sim (xS_*)^{\gamma+1}/((\gamma+1)K),\qquad d_{j(x)}\sim x^{-\gamma}d_*.
\end{equation}
Write $T_j=\sum_{i<j}r_i$. We show that $T_j$ tracks $S_j$ before the crossing and cannot exceed $(1+o(1))S_*$ to leading order afterwards. Fix $0<\epsilon<1/4$. On an event of complement $O(N^{-\rho_\epsilon})$ for some $\rho_\epsilon>0$, impose the preceding good event and
\[
 E_N\le N^{-1/3},\qquad
 N^{-1/2-\epsilon/8}\le |1-R_N/R|\le N^{-1/2+\epsilon/8}.
\]
The upper bound is concentration, and the lower follows by the Berry--Esseen inequality applied to the bounded, positive-variance initial second output. The auxiliary prediction error is also uniformly $O(N^{-1/3})$ after restricting its finitely many empirical averages accordingly. Thus $c_1N^{-1-\epsilon/4}\le Y_1\le C_1N^{-1+\epsilon/4}$.

For all $j\le j(1-\epsilon)$, $Y_j\le N^{-\epsilon/2}$ for $j\ge1$ and $|r_j-d_j|\le C(N^{-1/3}+N^{-\epsilon/2})$. Indeed up to a first candidate violation the latter follows from \eqref{pathstab} since $d_j\gtrsim d_*$. Summing these preceding errors costs $o(1)$ by \eqref{jtime}, and \eqref{amp} bounds $Y_j$ at the candidate step by $C_1 N^{-1+\epsilon/4}\exp(2\kappa(S_j+o(1)))\le C_2 N^{-3\epsilon/4}$. This closes the induction. In particular $T_{j(1-\epsilon)}=(1-\epsilon)S_*+o(S_*)$.

For any fixed $0<\delta'<1/4$, take the first-stage argument with $\epsilon$ much smaller than $\delta'$. For all sufficiently late indices $\log(1+\kappa r_i)\ge(1-\delta')\kappa r_i$ uniformly on this event. Indeed choose a large fixed index with small $d_i$, use the pre-crossing estimate there and then monotonicity. Since $Y_j$ is bounded, the product in \eqref{amp} gives
\[
 \sup_j T_j\le O_{\delta'}(1)+\frac{1+\epsilon/4}{1-\delta'}S_* .
\]
Consequently for every fixed $x>1$ and every tolerance $\zeta>0$ one can choose $\delta',\epsilon$ small enough that $r_{j(x)}\le \zeta d_*$ for all large $N$ on an event of polynomially small failure probability. In fact
\[
 r_{j(x)}\le\frac{T_{j(x)}-T_{j(1-\epsilon)}}{j(x)-j(1-\epsilon)} ,
\]
and the ratio of this bound to $d_*$ has upper limit at most
$(\gamma+1)[(1+\epsilon/4)/(1-\delta')-(1-\epsilon)]/[x^{\gamma+1}-(1-\epsilon)^{\gamma+1}]$.

Before $j(1-\epsilon)$ the path error is $o(d_*)$. Afterwards both primary residuals are nonnegative, decreasing, and at most $((1-\epsilon)^{-\gamma}+o(1))d_*$. Bounded predictions make every polynomially small failure probability negligible in any fixed moment at this scale. Letting $\epsilon\downarrow0$ proves the upper equivalent for the path error. At $j(x)$ the expected signed first-coordinate difference divided by $d_*$ tends to $x^{-\gamma}$, by the preceding bound with arbitrary $\zeta$ and \eqref{jtime}. Let $x\downarrow1$ to prove the bias lower equivalent. The training norm contributes $1/\sqrt2$. Jensen's inequality places the uniform bias below the moment of the path supremum, proving both equivalents in Theorem~\ref{smooththm}.

\paragraph{Illustrative scale of the proof constraints.}
In the containment condition in Appendix~\ref{appreset} take the limiting values $B=b_0=.05$, $e=.01$ and $\kappa=.002$. Applying just this condition requires
\[
 d_0\le \kappa b_0(.02e)^2/8=5\cdot10^{-13}.
\]
Even the ceiling $d_0/\sqrt2$ can exceed a benchmark $N^{-1/2}$ only beyond $N=8\cdot10^{24}$. Also $S_j\le jd_0$, hence $j(1)\ge\log N/(2\kappa d_0)$, at least $2.86\cdot10^{16}$ at that benchmark. This calculation uses a unit fluctuation coefficient and the sufficient containment constraint. It gives neither an observed crossover nor a sufficient choice of all design parameters. Smaller allowed deficits delay the transition further.

\paragraph{Crossing times for the two laws.}
To prove Corollary~\ref{discretetime}, put $t_*=T_\infty(P_N)$. By \eqref{jtime} and regular variation,
$T_\infty(zP_N)/t_*\to z^{-2/c}$. The preceding estimates imply that at step $\lfloor xt_*\rfloor$ the sampled RMS residual divided by $P_N$ converges in probability to $x^{-c/2}$ for $0<x<1$ and to zero for $x>1$. Monotonicity brackets the first crossing, including at $z=1$. For the control the tracking bound $E_{N,2}=o(P_N)$ gives the limiting crossing itself. Appendix~\ref{losscross} proves the claim for expected loss.

\subsection{The endpoint cannot have a class-wide power}\label{endpointproof}
\pdfbookmark[1]{\thesubsection. The endpoint cannot have a class-wide power}{outline.\thesubsection}
Keep the same reset and replace $\sA$ by a single small quadratic $D(x)=\nu x^2/2$ with a smooth starting bump away from zero, $\nu>0$ small. The limiting recursion is $d^+=d(1-\nu d)^2$, so $d_j\sim1/(2\nu j)$ by taking reciprocal increments. The loss is of order $j^{-2}$. In $\unstlaw$ the empirical deficit $z$ and $Y$ satisfy $z^+=z(1-\nu r)^2$ and \eqref{amp}. For $j\ge1$, $r=z-Y\ge0$ and
\[
 r^+\le(1-\nu z)r,\qquad \sum_{j\ge1} r_j^2\le r_1/\nu.
\]
On the good event $z_1$ is bounded below, and Taylor's formula for the logarithms gives
$z_j\asymp\exp(-2\nu T_j)$ and $Y_j\asymp Y_1\exp(2\kappa T_j)$ uniformly. For a small $\epsilon>0$ impose $Y_1\ge c_1N^{-1-\epsilon}$ with failure probability $O(N^{-\epsilon/2}+N^{-1/2})$. Since $Y_j\le z_j$, this implies $z_j\ge c_2 N^{-(1+\epsilon)\nu/(\nu+\kappa)}$ throughout. Given any candidate universal power $\alpha>0$, choose $0<\epsilon<1/2$, then $0<\beta<\min(\alpha,\epsilon/2)$ and $\nu$ small enough that $(1+\epsilon)\nu/(\nu+\kappa)<\beta$. At $j=\lfloor N^\beta\rfloor$ the expected empirical residual is $o(N^{-\beta})$ by the contraction and the exception probability, whereas $d_j\asymp N^{-\beta}$. Thus an $O(N^{-\alpha})$ uniform rate cannot hold for every model at the endpoint even allowing model-dependent prefactors. This does not rule out a common exponent for a class with fixed numerical bounds on the loss prefactor, features and step.

%% file: tanh.tex
\section{A logarithmic lower bound for standard tanh}\label{apptanh}
\pdfbookmark[0]{\thesection. A logarithmic lower bound for standard tanh}{outline.\thesection}
We prove Theorem~\ref{natural}. Three facts are needed. Two opposite locations have the same slope, a third particle group tends toward saturation, and randomizing the proportions excites an expanding mode. The last point requires a projection argument because the initial weights are sampled only at three fixed locations.

\subsection{Coordinates at saturation}
\pdfbookmark[1]{\thesubsection. Coordinates at saturation}{outline.\thesubsection}
As in Section~\ref{standard}, $x_i$ denotes a transformed location. The scalar $v$ below is a displacement from an invariant graph. Use $\ell=\sqrt{2/5}$, inputs $\ell,2\ell$ with equal weights, and time rescaled by $\ell^2/2$. Set
\[
 F(x)=(x,g(x)),\qquad g(x)=\frac{2x}{1+x^2},\qquad
 \alpha(x)=(1-x^2)^2,\quad x=\tanh(\ell w).
\]
Then $(\tanh(\ell w),\tanh(2\ell w))=F(x)$. Use masses $a=1/4,b=1/4,l=1/2$ at three locations indexed by $A,B,C$, and $\zeta=1/2$. Let $p=(p_1,p_2)$ perturb the masses to $(a+p_1,b+p_2,l-p_1-p_2)=(a_p,b_p,l_p)$. Here $p$ is a vector local to this appendix. Fix the target $y=a F(1)+(b-l)F(\zeta)$. The exact flow is
\begin{equation}\label{tanflow}
 r=y-a_p F(x_A)-b_p F(x_B)-l_p F(x_C),\quad
 \dot x_i=\alpha(x_i)(r_1+g'(x_i)r_2),\quad \dot p=0.
\end{equation}
This analytic field extends through $x_A=1$. Actual initial locations have $x_A<1$ and finite weights. Our base equilibrium in the extended field is $(1,\zeta,-\zeta,0)$.

Write $s=g'(\zeta)>0$, $\alpha_0=\alpha(\zeta)$ and let $I'(x)=1/\alpha(x)$ with $I$ odd on $(-1,1)$. Use coordinates
\[
 D=1-x_A,\quad \omega=I(x_B)-I(x_C)-2I(\zeta),\qquad
 e=\frac{r_1+s r_2}{1+s^2},\qquad n=\frac{s r_1-r_2}{1+s^2}.
\]
The independent variables are $(D,\omega,e,p)$ since the rows in $(x_B,x_C)$ for $\omega$ and $e$ are $(1,-1)/\alpha_0$ and $(-b,-l)$ at the origin. We have $r=e(1,s)+n(s,-1)$. Direct differentiation yields
\[
 \dot D=-(2D-D^2)^2(r_1+g'(1-D)r_2),\qquad
 \dot \omega=(g'(x_B)-g'(x_C))r_2 .
\]
Both have zero differential at the origin. Since $\dot r=-\sum_i m_i\alpha(x_i)F'(x_i)F'(x_i)^\top r$, with $m_i$ the three masses, the linear equation for $e$ is $\dot e=-(b+l)\alpha_0(1+s^2)e$. There is one strictly stable direction and the other coordinates are central.

\subsection{Two invariant graphs and the signs}
\pdfbookmark[1]{\thesubsection. Two invariant graphs and the signs}{outline.\thesubsection}
Apply the local center manifold theorem \citep{carr} twice, including the mass parameters as constant coordinates. Only finite differentiability is used. First take a $C^6$ graph $e=E(D,\omega,p)$ through zero, tangent to $e=0$. For $h=e-E$ (written $h_f$ in Section~\ref{standard}), invariance and the mean value theorem give $\dot h=-c(D,\omega,p,h)h$ with $c\ge c_*>0$ in a small box. Define $M(D,\omega,p)=n(D,\omega,E,p)$. Then
\[
 M_D(0)=c_0=\frac{as}{1+s^2}>0,\qquad M_{\omega}(0)=0.
\]
Indeed $g'(1)=0$ and both finite locations have slope $s$. On $e=0$ the equation $n=0$ defines a smooth graph in $D$ by the same positive derivative. Every point on it is an equilibrium, so the exact equation for $h$ forces it to belong to the first graph. By uniqueness in the implicit function theorem this is the zero set of $M$. Thus $E=\chi M$ for a $C^5$ factor $\chi$ with $\chi(0)=0$, by division in the coordinate $M$.

On the graph the field factors exactly as
\begin{align}
 \dot D&=-D^2 A M,\qquad \dot \omega=B M,\label{factored}\\
 A&=(2-D)^2\{s+\chi+g'(1-D)(s\chi-1)\},\qquad
 B=(g'(x_C)-g'(x_B))(1-s\chi).\nonumber
\end{align}
In particular $A(0)=4s$. At fixed $D,p$ the derivative of $(x_B,x_C)$ in $\omega$ at zero equals $\alpha_0(l,-b)/(b+l)$. Hence
\[
 B_{\omega}(0)=-g''(\zeta)\alpha_0\frac{l-b}{b+l}=:\lambda_0>0,\qquad
 \tfrac12 M_{\omega\omega}(0)=\frac{g''(\zeta)\alpha_0^2 bl(l-b)}{2(1+s^2)(b+l)^2}=:-c_2<0 .
\]
The second variations of $x_B,x_C$ disappear after projection orthogonal to $(1,s)$. Both signs use $g''(\zeta)<0$ and $b<l$.

Apply the center manifold theorem to the regular field $(D',\omega',p')=(-D^2 A,B,0)$ obtained by removing the common factor $M$. Its linearization has one positive eigenvalue $\lambda_0$, and the central subspace projects isomorphically onto $(D,p)$. Equivalently apply the theorem in reverse time. Take a $C^4$ invariant graph $\omega=W(D,p)$. Set $v=\omega-W(D,p)$, and write $M,A$ in the new coordinates. The graph remains invariant in the original field on $h=0$. In a fixed neighborhood,
\begin{align}
 M(D,v,p)&=c_0D-c_2 v^2+O(D^2+|Dv|+|v|^3+|p|),\label{normal}\\
 \dot D&=-D^2(A M+O(h)),\qquad
 \dot v=\lambda(D,v,p) M v+J(D,v,p,h)h,\qquad \dot h=-c h,\label{tanred}\\
 A(0)&=4s,\qquad \lambda(0)=\lambda_0,\qquad
 |J|\le C(|D|+|v|+|p|+|h|).\nonumber
\end{align}
For \eqref{tanred}, divide $B+W_D D^2 A$ by $v$ using its vanishing on the second graph. The derivative in $h$ of the difference-coordinate field vanishes at zero since $\dot \omega$ is the product of two vanishing factors and $\dot D$ has a factor $D^2$. This proves the bound on $J$.

\subsection{One scalar condition selects the initial weights}\label{surface}
\pdfbookmark[1]{\thesubsection. One scalar condition selects the initial weights}{outline.\thesubsection}
The intersection $h=v=0$ gives one suitable curve of initial conditions. We now allow a nonzero initial fast coordinate $h$. Its only lasting effect is a scalar change in the growing amplitude. We compute that amplitude before taking the sampling limit.

In \eqref{tanred} write $X=(D,v,p,h)$, $q(X)=\lambda M$, and $Q(t)=\int_0^t q(X(s))\,\mathrm ds$. Extend the equations by a smooth cutoff which is one on a small box and zero outside a box of twice the size. Multiply all nonlinear terms by this cutoff, keeping $\dot h=-c(0)h$ as the linear part. In particular use the cut-off $q,J$ and $c=c(0)+\mathrm{cutoff}\cdot(c-c(0))$. The nonlinear part has derivative bounded by $\epsilon$ as small as desired, because it vanishes to second order at zero. Arrange $|q|\le\epsilon$, $c\ge c_*>4\epsilon$. Define
\begin{equation}\label{amplitude}
 \mathfrak a(X_0)=v(0)+h(0)\int_0^\infty
 \exp\left[-\int_0^t(q+c)(X(s))\,\mathrm ds\right]J(X(t))\,\mathrm dt .
\end{equation}
Here and below $\mathfrak a$ uses this extension. It is $C^1$. The linear semigroup has norm at most one, so the derivative of the flow is bounded by $e^{\epsilon t}$ by Gronwall. Differentiating the integral costs at most $C(1+t)e^{\epsilon t}$ against $e^{-(c_*-\epsilon)t}$. In particular $\mathrm d\mathfrak a(0)=\mathrm dv$ since $J(0)=0$. Variation of constants, with the integral split at $t$, gives
\begin{equation}\label{ampfactor}
 |v(t)-e^{Q(t)}\mathfrak a(X_0)|\le C |h(0)|e^{-c_*t}.
\end{equation}
The bound follows directly by integrating $e^{-\int_t^s(q+c)}$ from $t$ to infinity and multiplying by $|h(t)|$. Up to the first exit the extended and original flows agree.

At limiting group proportions $p=0$, let $\mathfrak a$ act on the original location coordinates by composition. Its derivative in $x_C$ at the base point with $D,x_B$ fixed is $-1/\alpha_0$, because $v=\omega-W(D,p)$ and $\mathrm d\mathfrak a(0)=\mathrm dv$. Thus $\mathfrak a=0$ is a $C^1$ graph over $(D,x_B)$ locally. The derivative in $x_B$ at fixed $D,x_C$ is $1/\alpha_0$ as well. Restrict to
\[
 0<D_0\ll1,\qquad |h(0)|<\epsilon_0 D_0 ,
\]
with $\epsilon_0$ sufficiently small. This is a nonempty relatively open piece of the graph, since it contains the original curve $h=v=0$ for positive small $D_0$. The coordinate change back to finite physical weights is a diffeomorphism there. Shrinking the piece around any one of these curve points gives a graph $w_C^0=\Gamma(w_A^0,w_B^0)$ over a nonempty open rectangle. Its derivative in the defining equation remains nonzero. This is local freedom in two locations at fixed masses and labels.

On that graph \eqref{ampfactor} gives exponential decay of $v,h$. To see that the limiting orbit stays in the box, temporarily impose $|h|\le 2\epsilon_0D$ and $|v|\le\delta\sqrt D$ with $\delta$ small. Equations \eqref{normal}--\eqref{tanred} give $M\asymp D$ and positive constant bounds on $(D^{-2})'$. Hence $D\ge D_0(1+CtD_0^2)^{-1/2}$. Exponential decay of $h,v$ improves both restrictions for small $D_0,\epsilon_0$, closing the argument. It follows that
\[
 \dot D=-(4s c_0+o(1))D^3,\qquad D(t)\sim(8s c_0t)^{-1/2},\qquad
 r(t)\sim c_0 D(t)(s,-1).
\]
The prediction has loss $L(t)\sim (1+s^2)c_0/(32s t)$ in local time. The two normalized inputs have mean square one and tanh has integrable derivatives of orders one through three. This example satisfies R1--R3 of \citet{gb}. The labels are also realized by finite weights. On the first graph at $p=0$, solve $M=0$ for $D=(c_2/c_0)v^2+O(|v|^3)>0$ at small nonzero $v$. Then $e=n=0$.

\subsection{Sampling excites the transverse direction}
\pdfbookmark[1]{\thesubsection. Sampling excites the transverse direction}{outline.\thesubsection}
Keep the locations fixed and vary the masses by $p$. At the base equilibrium,
\begin{equation}\label{transverse}
 W_{p_2}(0,0)=-\frac{4(\zeta+s g(\zeta))}{\alpha_0(b-l)(1+s^2)}\ne0 .
\end{equation}
Indeed $B=0$ on the second graph at $D=0$. This forces $x_B=-x_C$ locally since $g'$ is even and $g''(\zeta)\ne0$. Varying $p_2$ adds $2F(\zeta)$ to the derivative of the prediction from the mass change alone. The differential of $e=E$ vanishes at zero. Thus $(b-l)\partial_{p_2}x_B=-2(\zeta+s g(\zeta))/(1+s^2)$, proving \eqref{transverse} by differentiation of $\omega$.

With the locations held fixed, $D,\omega$ do not depend on $p$. By $\mathrm d\mathfrak a(0)=\mathrm dv$ the mass derivative of the composed amplitude at the base equilibrium is $-W_p(0,0)$. Its second entry remains nonzero throughout a sufficiently small graph piece. The covariance of the two sampled proportions is nonsingular. The multinomial central limit theorem and the delta method give, for every fixed triple on the piece,
\begin{equation}\label{sampleamp}
 \sqrt N\,\mathfrak a(X_0^N)\ \Longrightarrow\ \mathcal N(0,\varsigma^2),\qquad \varsigma^2>0 .
\end{equation}
This computation includes the initial fast component of the motion.

Fix small $\delta>0$. Define $t_e$ as the first time $|v|=\delta\sqrt D$ and stop at $t_s=\min(t_e,T)$ with $T=K_1\log^2 N$. On $|p|\le N^{-1/3}$ we have up to $t_s$, for large $N$,
\begin{equation}\label{prest}
 M\asymp D,\qquad D\asymp(D_0^{-2}+t)^{-1/2},\qquad |h(t)|\le 2\epsilon_0D_0 e^{-c_*t}.
\end{equation}
As on the reference orbit impose also $C'|p|\le D$ with $C'$ large. The same derivative bounds on $D^{-2}$ improve this restriction through $T$ and keep $h$ sufficiently small compared to $D$. All paths remain in the unmodified box until stopped.

\subsection{Exit location and time}
\pdfbookmark[1]{\thesubsection. Exit location and time}{outline.\thesubsection}
Equations \eqref{sampleamp} and \eqref{ampfactor} give $Q(t_s)\le(\tfrac12+o_{\Prob}(1))\log N$ by boundedness of $v$ and absence of an atom at zero in the limit law. Without exit, \eqref{prest} gives $Q(T)\ge c_3\sqrt T-C_3$ for fixed positive $c_3$. Choose $K_1$ large. With probability tending to one $t_s=t_e$ and $d:=D(t_e)\gtrsim1/\log N$. Continuous dependence gives $t_e\to\infty$ in probability. The remainder in \eqref{ampfactor} is then $o_{\Prob}(\sqrt d)$ by \eqref{prest}. Since $|v(t_e)|=\delta\sqrt d$, we have $Q(t_e)\sim(\log N)/2$ in probability. Moreover
\[
 Q(t_e)=\int_0^{t_e}\frac{\lambda}{A}\,\mathrm{d}(1/D)+O(1)
 \sim \frac{\lambda_0}{4s d}.
\]
Here $D$ decreases, $d\to0$ in probability, and $\lambda/A$ is uniformly close to $\lambda_0/(4s)$ on the late part by \eqref{prest}. It follows that $d\sim d_N:=\lambda_0/(2s\log N)$ in probability.

For the sharper time estimate, solve the $v$ equation backwards from exit. Since $Q'\ge c_4 d$ up to exit,
\begin{equation}\label{backward}
 |v(t)|\le\delta\sqrt d\,\exp[-c_4d(t_e-t)]+C|h(0)|e^{-c_*t}.
\end{equation}
In particular $\int_0^{t_e}v^2/D\,\mathrm{d}t=O(1/d)$, while $t_e\asymp d^{-2}$ by \eqref{prest}. In $(D^{-2})'=2(A M+O(h))/D$ the time average of $v^2/D$ thus vanishes. The other errors in \eqref{normal} divided by $D$ have vanishing average by \eqref{prest}, $|v|\le\delta\sqrt D$ and $|p|/d=o(1)$. We conclude
\begin{equation}\label{tanpeak}
 t_e/t_N^\circ\ \longrightarrow\ 1\quad\text{in probability},\qquad
 t_N^\circ=(8s c_0d_N^2)^{-1}.
\end{equation}
All times here use the rescaling in \eqref{tanflow}.

\subsection{After exit the empirical residual contracts}
\pdfbookmark[1]{\thesubsection. After exit the empirical residual contracts}{outline.\thesubsection}
Work on the preceding events with $d\asymp d_N$. Since $t_e\asymp\log^2 N$, we have $|h(t_e)|\le N^{-1/3}$. Write $\pi_N=|p|+N^{-1/3}$. Temporarily restrict to $d/2<D<2d$, $(\delta/2)\sqrt d<|v|<K_2\sqrt d$ for a large fixed $K_2$. Differentiating $M$ along \eqref{tanred} gives
\[
 \dot M=-\mathcal A M+O(|h|),\qquad
 \mathcal A=D^2 A M_D-\lambda v M_v\ge c_\delta d .
\]
Indeed $M_D$ stays positive and $M_v=-2c_2v+O(D+v^2+\pi_N)$ by Taylor expansion of the smooth graph. Since $0<M(t_e)\lesssim d$, integration gives for $\tau\ge0$
\[
 |M(t_e+\tau)|\le C(d+\pi_N)e^{-c_\delta d \tau},\qquad
 M(t_e+\tau)\ge-C\pi_Ne^{-c_\delta d \tau}.
\]
We used $c_\delta d<c_*/2$, decreasing $c_\delta$ if needed. Hence $\int_{t_e}^t|M|\le C_\delta$ and $\int_{t_e}^t M_-\le C_\delta\pi_N/d$, with $M_-=\max(-M,0)$. This implies $|D-d|\le C_\delta d^2$. Factoring the integrating factor out of the equation for $v$ gives
\[
 |v(t)|\ge e^{-C_\delta \pi_N/d}\big(\delta\sqrt d-C_\delta \pi_N\big).
\]
Finally \eqref{normal} and $M\ge-C\pi_N$ imply $v^2\le C_5d$ independently of $K_2$, by absorbing the cubic and mixed terms into $c_2v^2/2+O(D^2)$. Choose $K_2>2\sqrt{C_5}$ and take $N$ large. The bounds strictly improve all three temporary restrictions, proving them for all later times.

\subsection{From the random exit to a deterministic bias}
\pdfbookmark[1]{\thesubsection. From the random exit to a deterministic bias}{outline.\thesubsection}
Fix $0<\epsilon<1/2$ and put $t_\pm=(1\pm\epsilon)t_N^\circ$. Write $r_N$ and $r_\infty$ for the two residual vectors. We will use the following stronger form of pre-exit tracking. For each fixed $\epsilon>0$ there is $\eta_\epsilon>0$ such that with probability tending to one,
\begin{equation}\label{atanearly}
 \sup_{t\le t_-}\bigl(\|r_N(t)-r_\infty(t)\|
   +\max_i |x_{i,N}(t)-x_{i,\infty}(t)|\bigr)\le N^{-\eta_\epsilon}.
\end{equation}
Here $x_{i,N}$ are the three empirical locations in the transformed coordinates. On $[0,t_b]$, $t_b=\varepsilon_b\log N$, use Lipschitz stability of the three-group field with $|p|\le N^{-1/3}$. For sufficiently small $\varepsilon_b>0$ all coordinate differences are $O(N^{-1/4})$. On $[t_b,t_-]$ equation \eqref{backward} bounds $|v|+|h|$ by a negative power of $N$ on both paths, since with high probability $d\,(t_e-t_-)\gtrsim_\epsilon\log N$.

For $U=D^{-2}$ the equation is $U'=G(D)+O((|v|+|p|+|h|)/D)$, where $G(D)=2A(D,0,0)M(D,0,0)/D$ extends smoothly to zero. The derivative of $G$ as a function of $U$ is $O(D^3)$, bounded along the intervening segment by $C(D_0^{-2}+t)^{-3/2}$ by \eqref{prest}. At $t_b$ the $U$ difference is at most a power of $\log N$ times $N^{-1/4}$. Gronwall therefore bounds the difference on $[t_b,t_-]$ by a negative power of $N$. Smooth reconstruction proves \eqref{atanearly}. The same assertion holds in physical weights since $\operatorname{arctanh}'(1-D)=O(1/D)$ costs only a logarithm.

At later times both residuals have norm at most $\sqrt{(1+s^2)/2}\,c_0 d_N(1-\epsilon)^{-1/2}+o_{\Prob}(d_N)$ by loss monotonicity. A triangle bound would lose a factor two. Instead, both vectors are within $o_{\Prob}(d_N)$ of the \emph{same positive ray} $\R_+(s,-1)$, uniformly for $t\ge t_-$. Indeed $D=O(d_N)$, $|v|=O(\sqrt{d_N})$ by the estimates before and after exit, $M_-=O(\pi_N)$ and
\[
 r_N=M\{(s,-1)+\chi(1,s)\}+O(h),\qquad \chi=o_{\Prob}(1).
\]
The distance between two points on the ray is at most the larger norm. At $t_+$ the post-exit bound gives $\|r_N(t_+)\|=o_{\Prob}(d_N)$ because $d(t_+-t_e)\to\infty$ in probability. The limiting residual divided by $d_N$ tends to $c_0(s,-1)/\sqrt{1+\epsilon}$. Theorem~\ref{upper} at moment $2q$ makes the scaled path discrepancies uniformly integrable to power $q$. Taking expectations at $t_+$ for the lower bound and moments of the supremum for the upper bound, then letting $\epsilon\downarrow0$, proves
\[
 B_N\sim E_{N,q}\sim c_0\sqrt{(1+s^2)/2}\ d_N .
\]
Moreover any sequence of deterministic times attaining the supremum of the bias up to $o(d_N)$ has ratio to $t_N^\circ$ tending to one. Before $t_-$ the scaled error vanishes. After $t_+$, monotonicity bounds the two norms by their values at $t_+$, giving a strict factor $(1+\epsilon)^{-1/2}$ in the limiting upper bound for each fixed $\epsilon>0$.

The coefficient computation and time conversion are checked separately in \texttt{tanh\_check.py}. The graph construction is an existence proof for fixed initial atoms.

\subsection{Arbitrary positive input pairs and an open set of labels}\label{otherinputs}
\pdfbookmark[1]{\thesubsection. Arbitrary positive input pairs and an open set of labels}{outline.\thesubsection}
We extend the argument to inputs $\ell,m\ell$ for arbitrary $\ell>0$ and real $m>1$. Take $0<\zeta<1$, $a+b+l=1$, $a,b>0$ and $l>b$. The target and constants now read
\begin{align*}
 g(x)&=\tanh(m\operatorname{arctanh} x),\qquad F(x)=(x,g(x)),\qquad
 y=a(1,1)+(b-l)F(\zeta),\\
 s&=g'(\zeta),\qquad c_0=\frac{as}{1+s^2},\qquad
 \lambda_0=-g''(\zeta)(1-\zeta^2)^2\frac{l-b}{b+l}.
\end{align*}
Theorem~\ref{natural} holds with these constants, including \eqref{tananswer} and \eqref{tanpeak}. For each fixed $\zeta$ the admissible $(a,b-l)$ form an open triangle and $g(\zeta)>\zeta$. The two columns $(1,1)$ and $F(\zeta)$ are linearly independent, so these labels contain an open set in $\R^2$. The choice of initialization depends on the inputs and labels.

Indeed $g'(x)=m(1-g(x)^2)/(1-x^2)$, $g'(1)=0$ by continuous extension, and $g''(x)/g'(x)=2(x-mg(x))/(1-x^2)<0$ for $0<x<1$. Thus all strict signs and the projection \eqref{transverse} persist. For integer $m\ge2$, $g$ is rational and analytic near the three locations, so the preceding proof applies directly. For general $m$, the derivative at saturation may lack smoothness. We give the additional argument in detail.

\paragraph{A smooth extension in one extra variable.}
For $D>0$ put $q=D/(2-D)$ and $\xi=q^{m-1}$. Introduce $\xi$ as an independent coordinate. In the $A$ output and field use respectively
\[
 g(1-D)=\frac{1-q\xi}{1+q\xi},\qquad
 g'(1-D)=\frac{4m\xi}{(2-D)^2(1+q\xi)^2},\qquad
 \dot\xi=\frac{2(m-1)\xi}{D(2-D)}\dot D .
\]
The apparent singularity cancels since $\dot D$ has a factor $D^2$. The extended field is analytic near zero, and $\xi=q^{m-1}$ is invariant for $D>0$. This is the only part on which we evaluate actual networks. At the origin the extension adds one zero eigenvalue and leaves the stable equation unchanged. For example the $A$ output has no linear dependence on $\xi$ there. The full identity for $\dot r$ need only hold on the physical surface.

The first graph now has variables $(D,\xi,\omega,p)$. The implicit division by $M$ remains valid since $n=e=0$ still gives equilibria and $M_D(0)=c_0>0$. In the second graph construction the divided field adds the coordinate $\xi'=-2(m-1)\xi D A/(2-D)$, with zero differential. Write the second graph as $\omega=W(D,\xi,p)$. At $D=\omega=p=e=0$ every small $\xi$ gives an equilibrium of the full field. Hence $E(0,\xi,0,0)=0$. Since $B_{\omega}$ stays positive, the unique nearby zero of $B$ in $\omega$ at $D=p=0$ is $\omega=0$, forcing $W(0,\xi,0)=0$. Also $M_v(0,\xi,0,0)=0$ in the shifted coordinate $v=\omega-W$, since at the two finite locations the projection onto $(s,-1)$ annihilates both first variations. The divided field transverse to this graph still factors by $v$, now including the term $-W_\xi\xi'$ in the division. Its derivative at the origin is still $\lambda_0$.

\paragraph{Estimates on the physical surface.}
Taylor expansion at fixed $\xi$ gives
\begin{align*}
 M&=c_0D-c_2v^2+
 O\big(D^2+|Dv|+|v|^3+|\xi|(|D|+v^2)+|p|\big),\\
 M_v&=-2c_2v+O\big(|D|+v^2+|\xi v|+|p|\big),\qquad
 M_\xi=O(|D|+v^2+|p|).
\end{align*}
The last estimate uses $M=M_v=0$ along the equilibrium line. Formula \eqref{tanred} holds with smooth coefficients depending also on $\xi$, and $C|\xi|$ added to the bound on $J$. Take the initial graph point with $\xi_0=(D_0/(2-D_0))^{m-1}$. The cutoff construction \eqref{amplitude} now includes $\xi$ as a central coordinate. Its differential at zero remains $\mathrm dv$, so both nonzero derivatives persist by continuity. For $D_0>0$ restriction to the physical surface gives the same graph over the two free weights. Before exit $\xi=O(D^{m-1})$ is small and tends to zero on late intervals. The comparisons \eqref{prest}, \eqref{backward}, and the average in \eqref{tanpeak} follow with the same constants in their leading terms. After exit the additional term in $\mathcal A$ is $2(m-1)\xi D A M_\xi/(2-D)=o(d)$, preserving the lower bound. In the early trajectory comparison, the function $G$ in the equation for $U$ is smooth in $(D,\xi)$ before restriction to the physical surface. The derivative along that surface in $U$ is $O(D^3+D^{m+1})$, integrable in time for every $m>1$. The same Gronwall estimate and positive-ray comparison therefore prove the equivalent. Finally on $p=0$ the expansion of $M$ has opposite signs at $D=c_2v^2/(2c_0)$ and $D=2c_2v^2/c_0$ for small nonzero $v$. Continuity on the physical surface yields a finite interpolating configuration. This completes the extension.

%% file: window.tex
\section{Stability under a change of initial law}\label{appfinite}
\pdfbookmark[0]{\thesection. Stability under a change of initial law}{outline.\thesection}
Compare each sample to its own infinite-width limit with common initial law $\mu$, indicated by a superscript. Let $W_\infty(\mu,\rho)$ be the infimum of the essential supremum of $|X-Y|$ over couplings. Fix the three-atom law $\rho_0$ of Theorem~\ref{natural} and an even $C^\infty$ probability density $\psi$ supported on $[-1,1]$. Put $\psi_\sigma(w)=\psi(w/\sigma)/\sigma$.

\begin{appcor}[Smooth densities in flow]\label{cor:smooth}
For any $\eta>0$, uniformly over $W_\infty(\mu,\rho_0)\le N^{-\varrho/2-\eta}$, we have
\[
                 B_N^\mu\sim E_{N,q}^\mu\sim P_N .
\]
For a fixed $z>0$, the time ratio in Corollary~\ref{stopping} holds uniformly in probability under the tighter bound $N^{-\varrho/(2\min(1,z))-\eta}$.

For each $0<c<2$ one can also choose a fixed bounded $C^\infty$ activation with bounded derivatives, inputs $\pm1$ with zero labels and constants $C_*,R_*$ for which the class $\mathcal D$ of smooth probability densities supported on $[-R_*,R_*]$ with $L(t)\le C_*(1+t)^{-c}$ satisfies
\[
 \sup_{\mu\in\mathcal D} B_N^\mu\asymp
 \sup_{\mu\in\mathcal D} E_{N,q}^\mu\asymp(\log N)^{-\gamma}.
\]
\end{appcor}

For any relative accuracy and $\eta>0$, one smooth law $\mu_\sigma=\rho_0*\psi_\sigma$ retains both peak equivalents within that accuracy throughout
\[
          N_0\le N\le \sigma^{-2/(\varrho+2\eta)} .
\]
Here $N_0$ is independent of $\sigma$. Taking $\sigma$ small enough covers any prescribed upper width. The class has no common derivative bound. The proof tracks coupled particles up to the transition and then uses loss monotonicity.

We prove Corollary~\ref{cor:smooth}. There are two estimates. The first follows the largest local particle expansion and applies to arbitrary perturbations in $W_\infty$. A second estimate in Appendix~\ref{spreadtrans} separates translation of a group from motion inside it.

Parameters are scalar throughout. $\Phi$ takes values in the training space with its norm $\norm\cdot$. Let $G,F_2,F_3$ bound $\norm{\Phi'},\norm{\Phi''},\norm{\Phi'''}$ and let $\bar R$ bound $\norm{\Phi}+\norm{y}$. These are finite for $\tanh$ and for the activations of Theorem~\ref{atomic}. The flow of $N$ particles is $\dot w_j=\ip{r}{\Phi'(w_j)}$ with $r=y-N^{-1}\sum_k\Phi(w_k)$. For the infinite-width limit replace averages over particles by expectations over a label space, and maxima by essential suprema.

\subsection{Tracking under a change of the initial law}
\pdfbookmark[1]{\thesubsection. Tracking under a change of the initial law}{outline.\thesubsection}

For a solution $V$ with residual $r_V$ put
\begin{equation}\label{S:rate}
\dot\Lambda_V(t)=\max\Bigl\{0,\ \max_j\ip{r_V(t)}{\Phi''(V_j(t))}\Bigr\},\qquad \Lambda_V(0)=0 .
\end{equation}
Always $\Lambda_V(T)\le F_2\int_0^T\norm{r_V}$.

\begin{lemma}\label{lem:track}
There is $C_1$ depending only on $G,F_2,F_3,\bar R$ such that the following holds for every $N$, and for infinite-width limits. Let $V,W$ solve the flow with $\max_j\abs{W_j(0)-V_j(0)}\le\sigma$. If
\begin{equation}\label{S:small}
C_1(1+T)^2\,\sigma\,e^{\Lambda_V(T)}<1,
\end{equation}
then $\max_j\abs{W_j(t)-V_j(t)}\le C_1(1+T)\,\sigma\,e^{\Lambda_V(T)}$ for all $t\le T$.
\end{lemma}

\begin{proof}
Put $\delta=W-V$, $\bar\delta=\max_j\abs{\delta_j}$, $\mathcal E^2=N^{-1}\sum_j\delta_j^2$ and $\Delta=N^{-1}\sum_j\{\Phi(W_j)-\Phi(V_j)\}$, so that $r_W-r_V=-\Delta$ and
\begin{equation}\label{S:delta}
\dot\delta_j=\ip{r_V}{\Phi'(W_j)-\Phi'(V_j)}-\ip{\Delta}{\Phi'(W_j)} .
\end{equation}
The first term is $\ip{r_V}{\Phi''(V_j)}\delta_j$ up to an error at most $\tfrac12F_3\bar R\,\delta_j^2$. For the energy, multiply \eqref{S:delta} by $\delta_j$ and average. Taylor's formula at $W_j$ gives $N^{-1}\sum_j\Phi'(W_j)\delta_j=\Delta+e$ with $\norm e\le\tfrac12F_2\mathcal E^2$. The contribution of the second term is thus
\[
-\norm\Delta^2-\ip{\Delta}{e}\le\tfrac14\norm e^2\le\tfrac1{16}F_2^2\mathcal E^4 .
\]
Since $\mathcal E\le\bar\delta$, as long as $\bar\delta\le1$ we get, with $C_0=\tfrac12F_3\bar R+\tfrac1{16}F_2^2$,
\[
\dot{\mathcal E}\le(\dot\Lambda_V+C_0\bar\delta)\,\mathcal E,\qquad
D^+\abs{\delta_j}\le(\dot\Lambda_V+C_0\bar\delta)\abs{\delta_j}+G^2\mathcal E .
\]
The second bound uses $\norm\Delta\le G\mathcal E$. Let $t_1\le T$ be the first time, if any, at which $\bar\delta=1/(1+T)$. Up to $t_1$ we have $C_0\int_0^t\bar\delta\le C_0$, hence $\mathcal E(t)\le e^{C_0}\sigma e^{\Lambda_V(t)}$ and
\[
\abs{\delta_j(t)}\le e^{C_0}e^{\Lambda_V(t)}\Bigl[\sigma+G^2\int_0^te^{-\Lambda_V(s)}\mathcal E(s)\,ds\Bigr]
\le C_1(1+T)\,\sigma\,e^{\Lambda_V(T)},\qquad C_1=e^{C_0}(1+G^2e^{C_0}).
\]
By \eqref{S:small} this is below $1/(1+T)$, so $t_1$ does not exist and the bound holds up to $T$. Also $\bar\delta(0)\le\sigma<1/(1+T)$ by \eqref{S:small}. For the infinite-width limit the same computation applies, with differentiation under the expectation justified by the bounded derivatives.
\end{proof}

\paragraph{Coupling.} If $W_\infty(\mu,\rho)\le\sigma$, draw independent pairs from an optimal coupling. The two empirical networks then start within $\sigma$ in every particle, for every sample, and so do the two infinite-width limits. If \eqref{S:small} holds for the $\rho$ network, or for its infinite-width limit, the corresponding predictions satisfy
\begin{equation}\label{S:gap}
\sup_{t\le T}\norm{f^\mu(t)-f^{\rho}(t)}\le GC_1(1+T)\,\sigma\,e^{\Lambda_V(T)} .
\end{equation}
The event on which this is applied depends only on the $\rho$ sample. All estimates are therefore uniform over $\mu$.

\paragraph{A prescribed finite list of widths.}
For any finite list and any finite time horizon, \eqref{S:gap} gives uniform convergence of the bias paths on that horizon as $\sigma\to0$, because the rates there are bounded independently of the samples. In particular one may use a common horizon containing an $\epsilon$-maximizer of each reference bias. Thus $\liminf_{\sigma\to0} B_N^{\mu_\sigma}\ge B_N^{\rho_0}$ simultaneously for that list. For clarity, write $R_N^\infty=\lim_{t\to\infty}\|y-f_N^{\rho_0}(t)\|$. Monotonicity after a fixed time $T$ bounds the perturbed late bias by the expected sample residual norm at $T$ plus the limiting residual norm there. First passing to the limit in the coupling at $T$ and then sending $T\to\infty$ gives
\[
 \limsup_{\sigma\to0} B_N^{\mu_\sigma}
 \le\max\{B_N^{\rho_0},\,\E R_N^\infty\}.
\]
This gives two-sided continuity whenever the sample interpolates almost surely. Vanishing infinite-width training loss alone need not imply that property at every small width. The large-width argument below instead gives uniform relative estimates throughout an explicit interval, without assuming interpolation of every sample.

\subsection{Sharpness under a common loss envelope}\label{envelope}
\pdfbookmark[1]{\thesubsection. Sharpness under a common loss envelope}{outline.\thesubsection}

\paragraph{The laws.} Fix one even smooth probability bump $\psi$ supported in $[-1,1]$ and let $\psi_\sigma(w)=\sigma^{-1}\psi(w/\sigma)$. For $0<c\le1$ let $\rho$ be the atomic law $\mathsf U$ of Section~\ref{main}{} and $\mu_\sigma=\rho*\psi_\sigma$. For $1<c<2$ let $\rho$ be the law $\mathsf U$ of Appendix~\ref{flowsharp}, whose active group already has a smooth density, and let $\mu_\sigma$ replace only the atoms of groups $\mathsf B,\mathsf C$ by their convolutions with $\psi_\sigma$. For $0<\sigma\le\sigma_1$ the law $\mu_\sigma$ has a $C^\infty$ density with support in a fixed interval, and $W_\infty(\mu_\sigma,\rho)\le\sigma$. For $c\le1$ the patch of group $\mathsf A$ is continued slightly to the left of its starting point by the same equation $D'=-D^{p/2}$.

\paragraph{A loss envelope uniform in $\sigma$.} Use the local half-time of Section~\ref{main}{} and write $r,s$ for the two limiting residuals under $\mu_\sigma$. Since $\psi$ is even, the laws of $\mathsf B$ and $\mathsf C$ are symmetric in their local coordinates. Hence $s\equiv0$, group $\mathsf C$ does not move, and a $\mathsf B$ particle starting at $\sigma\xi$ is at $\sigma\xi e^{\tau}$ with $\tau(t)=\int_0^tr$. The active group moves by $\dot x=-rD'(x)$, so its mean deficit is a function $\varphi_\sigma(\tau)$ of the clock alone. Here $\tau$ is the primary residual integral in local time. With $\nu_\psi=\int x^2\psi$,
\begin{equation}\label{S:clock}
\dot\tau=r=\varphi_\sigma(\tau)-\tfrac12b_0\nu_\psi\sigma^2e^{2\tau}.
\end{equation}
There is a constant $C$ with $\varphi_\sigma(\tau)\le C(1+\tau)^{-\gamma}$ for all $\sigma\le\sigma_1$ and $\tau\ge0$. Indeed for $c\le1$ the deficit $D$ of one particle obeys $dD/d\tau=-D'(x)^2=-D^{p}$ with $p-1=1/\gamma$, so
\[
D=\bigl(D_{\rm init}^{-1/\gamma}+\tau/\gamma\bigr)^{-\gamma},
\]
and $D_{\rm init}$ is bounded on the initial support. For $1<c<2$ the function $\varphi_\sigma=\varphi_0$ does not depend on $\sigma$, and the bound is the integral comparison leading to \eqref{dclock}.

The right side of \eqref{S:clock} is strictly decreasing in $\tau$ and positive at $\tau=0$ for small $\sigma_1$. Thus $r>0$ and $r$ is nonincreasing in time. Comparison with $\dot{\bar\tau}=C(1+\bar\tau)^{-\gamma}$ gives $\tau(t)\le C'(1+t)^{1/(\gamma+1)}$. Monotonicity then yields
\[
t\,r(t)\le\tau(t)\quad\Longrightarrow\quad r(t)\le C''(1+t)^{-\gamma/(\gamma+1)}=C''(1+t)^{-c/2},
\]
with $C''$ independent of $\sigma$. Finally $r>0$ in \eqref{S:clock} bounds $\sigma e^\tau$, so $\mathsf B$ stays in a fixed interval. The quadratic patch is chosen to contain it. This proves $\mu_\sigma\in\mathcal D$ for all $0<\sigma\le\sigma_1$ and suitable $C_*,R_*$.

\paragraph{Upper bound.} The support restriction fixes the activation and initial interval, without a bound on derivatives of the density. The constant in Theorem~\ref{upper}{} depends on the initial law only through the loss envelope. It is uniform over $\mathcal D$.

\paragraph{Lower bound.} By Section~\ref{main}{} and Appendix~\ref{flowsharp}{} there are $K_1,c_1>0$ such that $\norm{\Delta^\rho_N(T_N)}\ge c_1(\log N)^{-\gamma}$ at $T_N=K_1(\log N)^{\gamma+1}$ for large $N$. We claim that for some $\Gamma$, with probability at least $1-O(N^{-2})$,
\begin{equation}\label{S:theta}
\int_0^{T_N}\norm{r_N^\rho}\,dt\le\Gamma\log N,\qquad \int_0^{T_N}\norm{r_\infty^\rho}\,dt\le\Gamma\log N .
\end{equation}
The second bound follows from $\norm{r^\rho_\infty}\le C(1+t)^{-c/2}$ and $(\gamma+1)(1-c/2)=1$. For the first, Appendix~\ref{proofupper}{} gives $\norm{f_N^\rho-f_\infty^\rho}\le CN^{-1/6}$ up to $\theta(\log N)^{\gamma+1}$ on such an event, with a small fixed $\theta>0$. After that time the empirical residual is at most $C(\log N)^{-\gamma}$ by monotonicity, and the remaining interval has length at most $K_1(\log N)^{\gamma+1}$.

Return to the original flow time in \eqref{S:theta}, absorbing the factor two into $K_1,\Gamma$. Take $\kappa_{\rm sm}=F_2\Gamma+3$ and $\sigma=N^{-\kappa_{\rm sm}}$. Then \eqref{S:small} holds for large $N$, and \eqref{S:gap} bounds both prediction gaps up to $T_N$ by $C(1+T_N)N^{-3}\le N^{-2}$. Off the event use bounded predictions. Hence $\norm{\Delta_N^{\mu_\sigma}(T_N)-\Delta_N^\rho(T_N)}=O(N^{-2})$, and $\sup_{\mathcal D}B_N\ge\tfrac12 c_1(\log N)^{-\gamma}$ for large $N$.

\subsection{Uniform comparison near the tanh surface}\label{apptrack}
\pdfbookmark[1]{\thesubsection. Uniform comparison near the tanh surface}{outline.\thesubsection}
We use local time and the notation of Appendix~\ref{apptanh}. The integrated expansion does not depend on the time unit, provided one also rescales the infinitesimal rate. For clarity, in this and the next appendix let $X=\ell w$ and put $x=\tanh X$, $f(X)=F(\tanh X)$. The ODE in local time is $\dot X=r^\top f'(X)$ using the ordinary Euclidean product. The predictions and their errors still use the training norm. Rescaling initial distances by $\ell$ changes only constants.

\paragraph{Individual and collective growth.}
For the reference atoms the individual expansion rate is
\begin{equation}\label{S:lambda}
 r^\top f''(X)=(1-x^2)^2g''(x)r_2-2x(1-x^2)(r_1+g'(x)r_2).
\end{equation}
Write $\epsilon=D+|v|+|p|+|h|$, adding $|\xi|$ in Appendix~\ref{otherinputs}. By \eqref{normal}--\eqref{tanred}, the two nonsaturating locations are $\pm\zeta+O(\epsilon)$ and $r=M\{(s,-1)+O(\epsilon)\}+O(|h|)$. Put
\begin{equation}\label{localratio}
 \lambda_*=-\alpha(\zeta)g''(\zeta)>0,\qquad
 \frac{\lambda_*}{\lambda_0}=\frac{l+b}{l-b}=:\varrho.
\end{equation}
The respective rates of $\sB,\sC$ are $\lambda_* M$ and $-\lambda_*M$, up to $O(\epsilon |M|+|h|)$. For $\sA$ the rate is $O(D\|r\|)$ since $f''(X)=O(D)$ there, also for noninteger input ratios. Thus the displacement of two particles inside $\sB$ grows faster than the group imbalance of Appendix~\ref{apptanh}.

Let $\rho_0$ be any fixed triple on the graph of Theorem~\ref{natural}. Put $d_N=\lambda_0/(2s\log N)$ and $t_N^\circ=(8s c_0d_N^2)^{-1}$. The infinite-width limit has $M\sim c_0D$, $D\sim(8s c_0 t)^{-1/2}$ and exponentially decaying $h,v$. For each fixed $x>0$, integrating the positive maximum of the three rates yields
\begin{equation}\label{S:poprate}
 \Lambda_\infty(x t_N^\circ)\sim\lambda_*\sqrt{c_0x t_N^\circ/(2s)}
   =\frac{\varrho}{2}\sqrt{x}\log N .
\end{equation}
For an empirical sample from $\rho_0$,
\begin{equation}\label{S:samplerate}
 \Lambda_N(\infty)\le\big(\varrho/2+o_{\Prob}(1)\big)\log N .
\end{equation}
Indeed work on the high probability events from Appendix~\ref{apptanh}. Up to exit, $\int_0^{t_e} M=O_{\Prob}(\log N)$ since $M>0$, $\lambda$ is bounded below and $Q(t_e)\sim\tfrac12\log N$. On any sufficiently late portion of this interval $\epsilon$ is uniformly small by \eqref{prest} and $|v|\le\delta\sqrt D$. The initial bounded portion contributes $O(1)$. Thus $\int_0^{t_e}(\epsilon M+|h|)=o_{\Prob}(\log N)$, and $\lambda_*\int_0^{t_e} M=\varrho Q(t_e)+o_{\Prob}(\log N)$. After exit the remaining integral of $|M|+|h|$ is $O(1)$ by the contraction proved there. This proves \eqref{S:samplerate}.

\paragraph{Transfer through the sampling transition.}
Fix $\eta>0$. Choose $x>1$ with $\varrho\sqrt{x}/2<\varrho/2+\eta/4$, and set $T=x t_N^\circ$. For $W_\infty(\mu,\rho_0)\le N^{-\varrho/2-\eta}$, the preceding estimates and Lemma~\ref{lem:track} give
\begin{equation}\label{S:tanhgap}
 \sup_{t\le T}\|f_N^\mu(t)-f_N^{\rho_0}(t)\|+
 \sup_{t\le T}\|f_\infty^\mu(t)-f_\infty^{\rho_0}(t)\|
 \le N^{-\eta/4}=o(P_N)
\end{equation}
on events of probability tending to one. The same bound holds for the maximum coupled location difference, up to a fixed constant. The infinite-width estimate is deterministic and the empirical event depends only on the atomic draw. All statements about probabilities below are uniform in the admissible law, meaning the supremum of the failure probabilities tends to zero.

Let $e_N^\mu=\sup_t\|f_N^\mu-f_\infty^\mu\|$. The infinite-width loss envelope $\|r_\infty^\mu(t)\|\le C(1+t)^{-1/2}$ holds up to $T$ by \eqref{S:tanhgap}. The proof of Theorem~\ref{upper} needs this only through a sufficiently small fixed multiple of $\log^2 N$, followed by monotonicity of both losses. Consequently $\|e_N^\mu\|_{L^{2q}}\le C_q P_N$ uniformly. After $T$ both residual norms decrease, so on the stated events
\[
 e_N^\mu\le\max\{e_N^{\rho_0},\|r_\infty^{\rho_0}(T)\|+\|r_N^{\rho_0}(T)\|\}+2N^{-\eta/4}.
\]
By Appendix~\ref{apptanh} the two residuals divided by $P_N$ tend to $x^{-1/2}$ and zero respectively in probability. The first two moments of $e_N^{\rho_0}/P_N$ tend to one by \eqref{tananswer}. This proves the upper bound with constant one by uniform integrability. At $x't_N^\circ$ with $1<x'<x$, the empirical residual divided by $P_N$ tends to zero in mean by the same argument, while the limiting norm divided by $P_N$ tends to $(x')^{-1/2}$. Let $x'\downarrow1$ for the lower bound on $B_N^\mu/P_N$. This proves the two equivalents.

For any tolerance multiplier $z>0$, impose $W_\infty(\mu,\rho_0)\le N^{-\varrho/(2\min(1,z))-\eta}$. Take $x>\max(1,z^{-2})$ just large enough that $\varrho\sqrt x/2<\varrho/(2\min(1,z))+\eta/4$. Then \eqref{S:tanhgap} holds through $xt_N^\circ$. Bracketing each first crossing on this interval gives $T_N^\mu(zP_N)/T_\infty^\mu(zP_N)\to\min(1,z^2)$ in probability. In this statement the two hitting times use the \emph{same} perturbed initial law. This proves Corollary~\ref{cor:smooth}.

\paragraph{A distinction for bounded widths.}
The relative equivalents start at a sufficiently large $N_0$. For a fixed finite list of widths, every prescribed finite observation interval has uniform absolute approximation by the same coupling lemma. For any $N_{\max}$ and $\epsilon>0$, choose one finite time per width witnessing its atomic bias within $\epsilon/2$. Applying the lemma to the largest witness time gives $B_N^\mu\ge B_N^{\rho_0}-\epsilon$ simultaneously for all $1\le N\le N_{\max}$ if the common perturbation is small enough. A two-sided claim about the bias supremum over infinite time at a fixed small width would also require control of noninterpolating empirical samples. Our interval $N_0\le N\le N_{\max}$ is an asymptotic accuracy statement with $N_0$ independent of $N_{\max}$.

%% file: phase.tex
\section{When smoothing accelerates the infinite-width network}\label{spreadtrans}
\pdfbookmark[0]{\thesection. When smoothing accelerates the infinite-width network}{outline.\thesection}
This appendix establishes the power regimes in Theorem~\ref{phase}. Appendix~\ref{fine} resolves the critical scale. The previous tracking bound is one-sided in the size of a perturbation. To obtain the converse, we use two properties of the smoothed law. A positive fraction of the particles in $\sB$ are separated initially on the scale $\sigma$, and particles in $\sC$ contract. The proof also works when the bump is replaced by any fixed law of positive variance supported on $[-1,1]$, including a quadrature rule. All specific claims about densities use a smooth compactly supported bump.

\subsection{The time at which the smoothed limit leaves the atomic prediction}\label{popspread}
\pdfbookmark[1]{\thesubsection. The time at which the smoothed limit leaves the atomic prediction}{outline.\thesubsection}
Write $R=\log(1/\sigma)$ and $\bar t_\sigma=(2R/(\varrho\log N))^2t_N^\circ$. The definition of $t_N^\circ$ makes $\bar t_\sigma$ independent of $N$ and proportional to $R^2$. Use the time and weight units of Appendix~\ref{apptrack}. In particular $X=\ell w$, $x=\tanh X$. For the smoothed limit keep the projections
\[
 r=e(1,s)+n(s,-1),\qquad
 \dot r=-G r,\qquad G=\E[f'(X) f'(X)^\top].
\]
Expectations in $G$ are over initial labels. Let $H_i$ be the diameter of group $i$ in the $x$ coordinate. For $\sB,\sC$ this is comparable to the diameter in $X$ as long as the locations stay near $\pm\zeta$.

Fix $0<\delta<1/2$, put $t_0=(1-\delta)\bar t_\sigma$ and let $R\to\infty$ at fixed $\delta$. Equations \eqref{S:poprate} and \eqref{S:small} show that the smoothed limit tracks its three reference atoms in maximum displacement to $O(\exp(-c_\delta R))$ through $t_0$. Indeed its initial discrepancy is at most $\ell\sigma$ in $X$ and its reference integrated expansion is $(\sqrt{1-\delta}+o(1))R$. The estimates of Appendix~\ref{apptanh} imply
\begin{equation}\label{preclock}
 \int_0^{t_0} n(t)\,\mathrm dt
  =(\sqrt{1-\delta}+o(1))R/\lambda_*,
 \quad n(t_0)\asymp R^{-1},\quad |e(t_0)|=o(R^{-1}).
\end{equation}
At $t_0$ all $\sA$ deficits $1-x_A$ are $O(1/R)$, $H_C$ is exponentially small, and $x_B-\zeta,x_C+\zeta=O(1/R)$. In the noninteger case use $W(0,\xi,0)=0$ and the smoothness of $W$ in the extended variables, so the displacement on the limiting graph is still $O(D)$.

\paragraph{A cone for the residual.}
Work first up to a possible exit of the support from a fixed small neighborhood of $(1,\zeta,-\zeta)$ in the three groups. There $G$ is uniformly close to $(b+l)\alpha(\zeta)(1,s)(1,s)^\top$. In the orthogonal basis $(1,s),(s,-1)$, write its entries $G_{ij}$. For any sufficiently small fixed $\varepsilon>0$ the cone $n>0$, $|e|\le\varepsilon n$ is invariant in this neighborhood if the neighborhood is small enough. Indeed the derivative of $y=e/n$ is
\[
 \dot y=-(G_{11}-G_{22})y-G_{12}(1-y^2),
\]
which points inward at both endpoints. The equation for $n$ preserves its sign under this bound. At $t_0$ the cone condition holds by \eqref{preclock}. Within the cone the $\sA$ locations increase because $g'(1)=0$ and $s>0$. The derivative in $x$ of the velocity $\alpha(x)(r_1+g'(x)r_2)$ is at least $c n$ near $\zeta$ and at most $-c n$ near $-\zeta$, for a fixed $c>0$. This follows by evaluating the two derivatives at $e=0$ and $x=\pm\zeta$, where they are $\pm\lambda_* n$. Thus $H_C$ decreases and
\begin{equation}\label{diamgrow}
 (\log H_B)'\ge c n .
\end{equation}
These statements also hold from a large fixed time $t_L$ through $t_0$, by pre-transition tracking and the vanishing ratio $|e|/n$ on the atomic path as $t\to\infty$.

\paragraph{Controlling the full support by a second moment.}
One-dimensional uniqueness preserves the order of labels. For any two distinct labels in $\sB$, the logarithmic derivative of their separation in $x$ is the divided difference of the velocity. It differs from the logarithmic growth of the full diameter by at most $C\|r\| H_B$, by a second derivative bound near $\zeta$. The integral of this error from $t_L$ is bounded independently of $R$ by \eqref{diamgrow} and the cone. On $[0,t_L]$ all distortion factors are bounded by fixed constants. Two subsets of the original bump of strictly positive conditional masses have a separation comparable to its diameter. Their images therefore have separation at least a fixed multiple of $H_B$ throughout. Consequently
\begin{equation}\label{varcontrols}
 H_B^2\le C\operatorname{Var}_B(x_B).
\end{equation}
Also, integrating the logarithmic derivative of the extreme separation up to $t_0$, with errors $o(R)$ as in \eqref{S:poprate}, gives
\begin{equation}\label{diam0}
 \log H_B(t_0)=-(1-\sqrt{1-\delta}+o(1))R .
\end{equation}
Here $H_B(0)\asymp\sigma$. To see the error bound, on the interval after a large fixed time the divided difference normalized by $n$ is uniformly close to $\lambda_*$ by pre-transition tracking. Its error can be made arbitrarily small before sending $R$ to infinity.

Let $d_B=x_B-\zeta$, $d_C=x_C+\zeta$ denote offsets. Write $m_i,V_i$ for their conditional means and uncentered second moments. After $t_0$, the full residual is $O(1/R)$ by monotonicity. Its first coordinate gives $b m_B+l m_C=O(1/R)$ because all $\sA$ deficits decrease. Hence, for any small fixed $\epsilon>0$,
\[
 l V_C\le (b/l+\epsilon)b V_B + C_\epsilon R^{-2},
\]
using $H_C(t)\le H_C(t_0)$ and Cauchy--Schwarz. Taylor expansion of the projection onto $(s,-1)$ at $\pm\zeta$ gives
\[
 n\le C/R -\frac{|g''(\zeta)|}{2(1+s^2)}(bV_B-lV_C)
       +C\epsilon'(V_B+V_C),
\]
where $\epsilon'$ is the neighborhood radius. The linear terms vanish and the $\sA$ contribution is $O(1/R)$. Choose $\epsilon$ and then $\epsilon'$ small using $b<l$. Since $n>0$, $V_B+V_C=O(1/R)$. Now \eqref{varcontrols} and the shrinking $\sC$ diameter keep every offset $O(R^{-1/2})$. This strictly improves the temporary restriction and proves all these bounds for every later time.

\paragraph{The remaining residual integral.}
Integrating \eqref{diamgrow} from $t_0$ and using \eqref{diam0} gives
\begin{equation}\label{tailbudget}
 \int_{t_0}^\infty\|r\|\,\mathrm dt
 \le C\big(1-\sqrt{1-\delta}+o(1)\big)R .
\end{equation}
Here $C$ is independent of $0<\delta<1/2$. For any fixed $x>1$ use monotonicity to divide this bound by $(x-1+\delta)\bar t_\sigma$, then let $\delta\downarrow0$. For $x<1$ use the earlier tracking. Thus
\begin{equation}\label{popfront}
 \|r_\infty^{\mu_\sigma}(x\bar t_\sigma)\|=
 \begin{cases}
 (1+o(1))\|r_\infty^{\rho_0}(x\bar t_\sigma)\|,&0<x<1,\\
 o(1/R),&x>1 .
 \end{cases}
\end{equation}
In particular $\|r_\infty^{\mu_\sigma}(t)\|\le C(1+t)^{-1/2}$ uniformly over all sufficiently small $\sigma$ and all $t$. Up to $t_0$ take $\delta=1/4$ and use tracking. Between $t_0$ and $2t_0$ use monotonicity. Beyond $2t_0$ use \eqref{tailbudget} and $\|r(t)\|\le C R/t$. This proves the common envelope even for the tanh family. It also shows why that envelope can be loose for a single fixed density.

\subsection{A uniform expansion in the sampling law}\label{subcritical}
\pdfbookmark[1]{\thesubsection. A uniform expansion in the sampling law}{outline.\thesubsection}
We prove a stronger estimate than a power bound along a sequence. For each fixed $\eta>0$, set $r_*=\sigma^{1/\varrho+\eta}$. For all sufficiently small $\sigma$,
\begin{equation}\label{weakbound}
 E_{N,q}^{\mu_\sigma}\le C_{q,\eta} N^{-1/2}r_*^{-1},
 \qquad B_N^{\mu_\sigma}\le C_\eta N^{-1}r_*^{-2}.
\end{equation}
Constants may depend on the fixed triple and the bump. The gain of a group displacement is $\exp(\lambda_0 R/\lambda_*+o(R))$. An estimate using only the fastest individual growth in the previous appendix would lose the factor $1/\varrho$ in the radius.

\paragraph{Perturbing the label distribution.}
Use the three disjoint label intervals $i\times[-1,1]$ with $i=A,B,C$, and label coordinate $v$. The probability measure $\mu$ on these intervals has masses $a,b,l$ and conditional density $\psi$. Its initial weight map is $X_0(i,v)=\ell(w_i^0+\sigma v)$. The induced physical weight law is $\mu_\sigma$. In the rest of this subsection angle brackets denote integration against $\mu$. For a signed or complex measure $\nu$ define
\[
 \|\nu\|_{\rm K}=\max_i\sup_{-1\le v\le1}|\nu(\{i\}\times[-1,v])| .
\]
Integration by parts on each interval gives $|\nu[u]|\le C\|\nu\|_{\rm K}(\|u\|_\infty+\|\partial_v u\|_\infty)$ for a piecewise $C^1$ test function. The endpoints can carry atoms. Let $X$ be the infinite-width flow with measure $\mu$ and residual $r$. Evolve $Y$ with the same initial map and measure $\mu+\nu$. Write
\[
 r_Y=y-\langle f(Y)\rangle-\nu[f(Y)],\qquad
 \dot Y=r_Y^\top f'(Y),\qquad f(X)=(\tanh X,\tanh(mX)).
\]
The transpose here is bilinear. Energy estimates use Hermitian norms. For any fixed direction of $\nu$ the solution depends holomorphically on its complex scalar multiplier while it stays bounded in $C^1$ on each finite interval, inside a smaller strip than $|\operatorname{Im}Y|<\pi/(2m)$. Indeed $f$ and its derivatives are bounded on a closed smaller strip. Picard iteration in the three $C^1$ spaces is locally contractive and holomorphic there, using the integration bound above. Continuation gives this assertion at every finite time. We will prove that $r_Y$ stays uniformly bounded for \emph{all} times and all $\|\nu\|_{\rm K}\le r_*$. No positivity or bound on the total variation of the perturbed measure is used.

Let $d=Y-X$, $\bar d=\|d\|_\infty$ over all labels, $J=f'(Y)$, $K=\int_0^1 f'(X+\theta d)\,\mathrm d\theta$, and $\mathcal F_\nu=\nu[f(Y)]$. Then
\begin{equation}\label{blockeq}
 \dot d=q_1d-J^\top(\langle Kd\rangle+\mathcal F_\nu),\qquad
 q_1=\int_0^1 r^\top f''(X+\theta d)\,\mathrm d\theta .
\end{equation}
Let $\Pi$ be averaging conditionally on each group. Write $A=\|\Pi d\|_{L^2(\mu)}$, $U=\|(I-\Pi)d\|_\infty$. Then $\bar d\le C A+U$. All label bounds can use the full initial intervals, including zero-density portions. In the proof for the real infinite-width flow above we may use the images of both endpoints to define $H_i$. The two positive-mass subsets still start at separation comparable to $H_B(0)$, so the same proof applies.

\paragraph{Before the infinite-width transition.}
Take $\delta>0$ small, to be fixed below, and $t_0=(1-\delta)\bar t_\sigma$. Up to a sufficiently large fixed $t_L$, $\bar d=O(r_*)$ and $\|\partial_v X\|_\infty+\|\partial_v Y\|_\infty=O(\sigma)$. This follows by Gronwall from \eqref{blockeq} and $\partial_t\partial_v Y=(r_Y^\top f''(Y))\partial_vY$, starting with $\partial_v Y=\ell\sigma$. One can first stop at $\bar d$ equal to a small strip width and $\|\partial_v Y\|_\infty=1$, so the perturbed residual stays bounded. All coefficient oscillations in a group are $O(\sigma)$ on this fixed interval. Centering \eqref{blockeq} thus gives $U(t_L)=O(\sigma r_*)$.

Up to $t_0$, stop temporarily at $\bar d=R^{-2}$ or $\|\partial_vY\|_\infty=1$. On $[t_L,t_0]$ we have $n\gtrsim 1/R$ and $\|r_Y-r\|\le C(\bar d+r_*)=o(n)$. For any small $\epsilon'>0$, choosing $t_L$ large enough, the two label derivatives and the group diameters in both systems are bounded by
\[
 H(t)=C_L\sigma\exp\left((\lambda_*+\epsilon')\int_{t_L}^t n\right).
\]
Indeed the real part of $r_Y^\top f''(Y)$ is at most $(\lambda_*+\epsilon'/2)n$ by \eqref{S:lambda}, pre-transition tracking and the temporary bounds. The same holds for $X$ and $\operatorname{Re}q_1$. For fixed $\delta$ take $\epsilon'$ sufficiently small that $\sup H\le \exp(-c_\delta R)$ by \eqref{preclock}. Thus $\|\mathcal F_\nu\|\le C r_*$ and $H^2=o(n)$.

The group means and centered deviations satisfy
\begin{align}
 D^+ A&\le(\lambda_0+\epsilon')n A+C H U+C r_* ,\label{meanineq}\\
 D^+(U/H)&\le C(A+r_*).\label{widthineq}
\end{align}
For \eqref{meanineq}, use orthonormal coordinates $\sqrt{m_i}d_i$ for a group-constant displacement with values $d_i$, where $(m_A,m_B,m_C)=(a,b,l)$. The projected operator is $\operatorname{diag}(\overline{q_1})-\bar J^\top\bar K$, where the diagonal entries are conditional averages and the columns of $\bar J,\bar K$ are conditional averages times $\sqrt{m_i}$. Both matrices are within $C\bar d=o(n)$ of the corresponding real matrix $J_X$ for $f'(X)$. Hence their product may be replaced by $J_X^\top J_X$ at cost $o(n)$ in operator norm.

The real diagonal divided by $n$ is arbitrarily close to $(0,\lambda_*,-\lambda_*)$ for large $t_L$. The limiting columns of $J_X$ are $0,\sqrt b\,v_0,\sqrt l\,v_0$ with $v_0=(1-\zeta^2)(1,s)^\top$. On the orthogonal complement of $(0,\sqrt b,\sqrt l)$ the largest Rayleigh quotient of the limiting diagonal is $\lambda_*(l-b)/(l+b)=\lambda_0$. To justify the estimate at finite time, retain the leading unit eigenvector of $J_X^\top J_X$. Its eigenvalue is bounded below by a fixed positive number and its direction is uniformly close to the displayed vector for large $t_L$ and small $\sigma$. Drop the other nonnegative eigenvalues. The cross term of the diagonal between this vector and its complement costs $O(n^2)$ on the complement after absorption by the leading eigenvalue. This proves the bound $(\lambda_0+\epsilon')n$ for the Hermitian part. The remaining terms follow since the within-group oscillations of $q_1,J,K$ are at most $CnH,CH,CH$, respectively. In particular $\|\langle K(I-\Pi)d\rangle\|\le CHU$.

For \eqref{widthineq}, subtract each group mean in \eqref{blockeq}. The diagonal on a centered displacement contributes at most $(\max\operatorname{Re}q_1)U+CnH(A+U)$ to the upper derivative of $U$. The term involving $J$ costs at most $CH(A+H U+r_*)$. Consequently
\[
 D^+ U\le[(\lambda_*+\epsilon'/2)n+C n H+C H^2] U+C H(A+r_*).
\]
Division by $H$ proves \eqref{widthineq}.

Put $P(t)=\exp((\lambda_0+\epsilon')\int_{t_L}^t n)$. Since $P$ is increasing, integration gives, with $S=\sup A/P$ and $V=\sup U/(HP)$ on the stopped interval,
\[
 S\le C(1+t_0)r_*+Ct_0\sup H^2\,V,\qquad
 V\le C(1+t_0)(r_*+S).
\]
The product of the two time factors with $\sup H^2$ tends to zero. Thus $S+V\le C(1+t_0)^2r_*$. Since $\log P(t_0)=((\lambda_0+\epsilon')\sqrt{1-\delta}/\lambda_*+o(1))R$, we may choose $\epsilon'$ so small that
\begin{equation}\label{earlycomplex}
 \sup_{t\le t_0}\bar d(t)\le \sigma^{3\eta/4}.
\end{equation}
This and the derivative estimate improve both temporary restrictions.

\paragraph{From a small spread to a positive Gram matrix.}
There is a second use for the diameter estimate. For all $t\ge t_0$,
\begin{equation}\label{gramfloor}
 G(t)\succeq c H_B(t_0)^2 I .
\end{equation}
Indeed group $\sB$ contributes the second moment matrix of $(1-x^2)(1,g'(x))^\top$ times $b$. Its determinant is at least a constant times $\operatorname{Var}_B(g'(x))$ by the two-copy determinant identity, since $1-x^2$ stays bounded below in this group. The trace is bounded above, $|g''|$ stays bounded below and $H_B$ is increasing. Apply \eqref{varcontrols} to get \eqref{gramfloor}.

For fixed $\eta>0$, choose $\delta$ so small that for all sufficiently small $\sigma$ we have
\begin{equation}\label{tailselect}
 G(t)\succeq 4g_* I\quad(t\ge t_0),\qquad
 g_*=\sigma^{\eta/32},\qquad
 \exp\left(C_1\int_{t_0}^\infty\|r\|\right)\le \sigma^{-\eta/64}.
\end{equation}
This follows from \eqref{diam0} and \eqref{tailbudget}. The constant $C_1$ can be taken arbitrarily large depending only on bounds for $f$ and its first three derivatives in a fixed strip. Make this choice before $t_L,\epsilon'$ above. Put $T=\sigma^{-\eta/16}$. For $t_0\le t\le T$, impose temporarily
\[
 \bar d(t)\le\sigma^{\eta/2},\qquad \|\partial_vY(t)\|_\infty\le \sigma^{-\eta/16}.
\]
Then $\|\mathcal F_\nu\|\le C r_*\sigma^{-\eta/16}=:\mathcal F_*$ and
$\|r_Y-r\|\le C\bar d+\mathcal F_*$. For $\mathcal E=\|d\|_{L^2(\mu)}$, \eqref{blockeq} gives
\begin{align*}
 D^+\mathcal E&\le C(\|r\|+\bar d)\mathcal E+C\mathcal F_*,\\
 D^+\bar d&\le C\|r\|\bar d+C(\mathcal E+\mathcal F_*).
\end{align*}
For the first inequality replace $J,K$ by $f'(X)$ at cost $O(\bar d)$ in operator norm. The remaining coupling term is negative semidefinite even on complex displacements. For the second take the supremum directly. The integrated coefficients in both Gronwall bounds, and in the label derivative equation, give multipliers at most $\sigma^{-\eta/32}$ by \eqref{tailselect} and $T(\sigma^{\eta/2}+\mathcal F_*)=o(1)$. Starting from \eqref{earlycomplex} we obtain
\[
 \sup\mathcal E\le C\sigma^{23\eta/32},\qquad
 \sup\bar d\le C\sigma^{20\eta/32},\qquad
 \sup\|\partial_vY\|_\infty\le\sigma^{-\eta/32},
\]
over the stopped interval. These improve the restrictions. Since $\dot r=-Gr$, $\|r(T)\|\le C\exp(-4g_*(T-t_0))$. In particular $\|r_Y(T)\|\le C\sigma^{\eta/2}$.

\paragraph{Continuation for all time.}
Let $G_Y=(\mu+\nu)[f'(Y)f'(Y)^\top]$. Differentiation yields $\dot r_Y=-G_Y r_Y$. Temporarily impose for $t\ge T$ that $\bar d\le g_*^2$ and $\|\partial_vY\|_\infty\le\sigma^{-\eta/16}$. By integration by parts,
\[
 \|G_Y-G\|_{\rm op}\le C(g_*^2+r_*\sigma^{-\eta/16})=o(g_*).
\]
Thus the Hermitian part is at least $2g_* I$ and $\|r_Y(t)\|\le\|r_Y(T)\|\exp(-2g_*(t-T))$. Integrating both characteristic velocities gives
\[
 \bar d(t)\le\bar d(T)+C\sigma^{\eta/2}/g_*=o(g_*^2).
\]
The label derivative grows by a factor at most $\exp(C\sigma^{\eta/2}/g_*)=1+o(1)$. This closes the continuation, proving the uniform holomorphic bound claimed above. Real parts of the reference weights can grow as $\sigma$ decreases. The strip estimates are independent of those real parts.

\paragraph{Returning to random initialization.}
Write $\widehat\mu$ for the empirical label measure, $\nu_N=\widehat\mu-\mu$ and $D_*=\|\nu_N\|_{\rm K}$. Ordering the three intervals consecutively bounds $D_*$ by twice the usual empirical distribution function error. Hence $\|D_*\|_{L^q}\le C_q N^{-1/2}$ by \citet{massart}. Denote the prediction at time $t$ under a label measure $\vartheta$ by $\mathcal P_t(\vartheta)$. For $D_*>0$, use the uniform bound just proved on the complex disk $|\theta|<r_*/D_*$ for $\mathcal P_t(\mu+\theta\nu_N)$. Cauchy's inequalities give, uniformly over $t$,
\begin{align*}
 \|\mathcal P_t(\widehat\mu)-\mathcal P_t(\mu)\|
  &\le C D_*/r_* ,\\
 \|\mathcal P_t(\widehat\mu)-\mathcal P_t(\mu)-\mathrm D\mathcal P_t(\mu)[\nu_N]\|
  &\le C (D_*/r_*)^2.
\end{align*}
For $D_*\le r_*/2$ sum the Taylor series. Otherwise use boundedness for the two real probability laws and the derivative bound $C D_*/r_*$. Both estimates are trivial for $D_*=0$. The first variation has expectation zero. Indeed its finite-time linear equation has deterministic coefficients and forcing linear in $\nu_N[f(X)]$, which is centered. Taking the path moment in the first bound and the mean at each time in the second proves \eqref{weakbound}. In particular the first-order cancellation holds over all training times for each fixed sufficiently small spread. The constants can diverge as $\sigma\downarrow0$.

\subsection{Training times and the width exponent}\label{brackets}
\pdfbookmark[1]{\thesubsection. Training times and the width exponent}{outline.\thesubsection}
Let $h_\beta=2\beta/\varrho$. Equation \eqref{popfront} and the asymptotic atomic residual $P_N/\sqrt{x}$ at $xt_N^\circ$ imply by bracketing that
\[
 T_\infty^{\mu_\sigma}(zP_N)/t_N^\circ\ \to\ \min(z^{-2},h_\beta^2).
\]
If $h_\beta<1$, choose $\eta>0$ so that $\beta(1/\varrho+\eta)<1/2$. Then \eqref{weakbound} transfers the same limit to the sample in probability, since the uniform error is $o_{\Prob}(P_N)$. For $h_\beta>1$, \eqref{S:tanhgap} holds up to a fixed multiple just above one of $t_N^\circ$. Thus the empirical crossing is at $\min(z^{-2},1)t_N^\circ$ to leading order, and Corollary~\ref{cor:smooth} gives the peak equivalent. All bracketing arguments use the residual profile at fixed times a positive distance from its jump. Even for a tolerance at a jump one may bracket with times on opposite sides.

At $h_\beta=1$, fix $t_0=(1-\delta)\bar t_\sigma$. The atomic sample tracks the atomic limit to a negative power of $N$ through this time by \eqref{atanearly} with probability tending to one. In particular the maximum integrated expansion along the atomic sample up to $t_0$ is at most $(\sqrt{1-\delta}+o_{\Prob}(1))R$. Indeed bounded third derivatives and \eqref{atanearly} in physical weights make the integrated rate difference $o(1)$. Lemma~\ref{lem:track} then puts the smoothed empirical sample within a negative power of $N$ of the same trajectory up to $t_0$. With probability tending to one the mass deviations are at most $N^{-1/3}$ and both initially separated subsets of $\sB$ carry a fixed positive fraction of their conditional mass. The cone and diameter proof of \eqref{tailbudget} now applies to that sample. Explicitly the first-coordinate identity acquires an $O(N^{-1/3})$ error, the normal projection the same error, and $b,l$ are replaced by fractions converging to them. All are absorbed by the $C/R$ errors and the strict inequality $b<l$. The initial diameter is between fixed multiples of $\sigma$. Hence the sample residual is $o_{\Prob}(1/R)$ at $x\bar t_\sigma$ for $x>1$, while tracking gives the earlier side for $x<1$. This proves the asserted time law also at equality. The normalized peak at equality depends on the finer scale in Appendix~\ref{fine}.

\paragraph{A precise half-bias width.}
For the smooth family and large $R$, let
\[
 N_{1/2}(\sigma)=\min\{N\ge\lceil R\rceil:
       B_N^{\mu_\sigma}\le B_N^{\rho_0}/2\}.
\]
The diverging lower cutoff excludes small widths with an accidentally small reference bias. For each $0<\epsilon<2/\varrho$ the lower side of Corollary~\ref{cor:smooth} holds uniformly on $\lceil R\rceil\le N\le\sigma^{-2/\varrho+\epsilon}$, choosing $\eta$ small. At $N=\lceil\sigma^{-2/\varrho-\epsilon}\rceil$ \eqref{weakbound} applies with $\eta$ sufficiently small, so the defining set is nonempty. This proves
\begin{equation}\label{halfwidth}
 \lim_{\sigma\downarrow0}\frac{\log N_{1/2}(\sigma)}{\log(1/\sigma)}=\frac{2}{\varrho}.
\end{equation}
No monotonicity in width is needed. The same proof works for any fixed fraction in $(0,1)$. This conclusion concerns the exact local tanh construction and exact bias suprema.

\subsection{Changing a single atom instead of spreading it}\label{atomshift}
\pdfbookmark[1]{\thesubsection. Changing a single atom instead of spreading it}{outline.\thesubsection}
Shift the third physical weight by a deterministic $\Delta_N$ with $|\Delta_N|=N^{-\nu+o(1)}$, $\nu>0$, keeping masses, the other weights and labels fixed. Write $\rho'_N$ for this initial law. Then
\begin{equation}\label{shiftlaw}
 \frac{T_N^{\rho'_N}(zP_N)}{T_\infty^{\rho'_N}(zP_N)}
 \ \xrightarrow{\Prob}\
 \frac{\min(z^{-2},1,4\nu^2)}{\min(z^{-2},4\nu^2)}.
\end{equation}
In particular for $z=1/2$ the factor of four holds whenever $\nu\ge1$. This differs from the exponent required to permit a spread within the group that expands fastest.

To prove this, transversality of \eqref{amplitude} in $w_C^0$ gives limiting amplitude $N^{-\nu+o(1)}$ in absolute value. Sampling adds a term of order $N^{-1/2}$ with a nondegenerate normal limit after rescaling, by the same derivative as in \eqref{sampleamp}. Thus the sampled amplitude has absolute value $N^{-\min(\nu,1/2)+o_{\Prob}(1)}$. At $\nu=1/2$ apply the central limit theorem to the centered difference. Convergence to a continuous law implies uniform convergence of the distribution functions, so the probability of any shrinking interval tends to zero even under a moving deterministic shift.

For either trajectory with amplitude $N^{-\theta+o_{\Prob}(1)}$, $\theta>0$, the proof of \eqref{tanpeak} gives $Q(t_e)\sim\theta\log N$, $D(t_e)\sim d_N/(2\theta)$ and $t_e\sim4\theta^2t_N^\circ$. Indeed \eqref{prest} is unchanged, the upper bound on $Q$ uses the new exponent, and the fixed coefficient of the stopping horizon can be increased accordingly. Equation \eqref{backward} and the early comparison still apply, using a smaller initial time $\varepsilon_b\log N$ to accommodate the new perturbation. The estimates after exit have $|p|=0$ or $O_{\Prob}(N^{-1/2})$ and $h(t_e)$ exponentially small. Hence at $xt_N^\circ$ the residual divided by $P_N$ tends to $x^{-1/2}$ for $x<4\theta^2$ and to zero for $x>4\theta^2$. Bracketing yields \eqref{shiftlaw}. No infinite-width claim for a fixed nonvanishing displacement is needed.

%% file: transition.tex
\section{From the initial fluctuation to the training-time law}\label{fine}
\pdfbookmark[0]{\thesection. From the initial fluctuation to the training-time law}{outline.\thesection}
We prove Theorem~\ref{delay} and the critical-scale assertion in Theorem~\ref{phase}. The two conclusions come from the same local comparison. All times in this appendix are local. The subscript $0$ refers to the tuned, unsmoothed limit, including its initial transient. We start with $m=2$ and specify the changes for general $m$ below.

\subsection{Completing the passage from paths to losses}\label{losscross}
\pdfbookmark[1]{\thesubsection. Completing the passage from paths to losses}{outline.\thesubsection}
For the discrete counterpart of Corollary~\ref{stopping}, Corollary~\ref{discretetime}, the estimates of Appendix~\ref{appwindow} are stated in terms of $j(\theta)$, where $j(\theta)/j(1)\to\theta^{\gamma+1}$ by \eqref{jtime}. Thus $t_*\sim j(1)$ in that example and $t_*\sim t_N^\circ$ in tanh by \eqref{tanpeak}. Round down in discrete time. At any fixed $x>0$, $x\ne1$, the normalized residual convergences in Section~\ref{stopsection} and Appendix~\ref{appwindow} hold also in $L^2$, by Theorem~\ref{upper} with $q=4$ and the infinite-width loss envelope. This proves the lower bound for the expected loss gap at $(1+\epsilon)t_*$ on sending $\epsilon\downarrow0$.

For the upper bound, use Appendix~\ref{proofupper} up to a small fixed multiple of $t_*$ to make the expected supremum loss error polynomially small in $N$. From that time to $(1-\epsilon)t_*$ the limiting residual is $O(P_N)$ and the normalized path discrepancy tends to zero in probability uniformly by Appendix~\ref{appwindow} or \eqref{atanearly}. Its fourth moment is bounded by Theorem~\ref{upper}. The expected loss gap is therefore $o(P_N^2)$ on this interval. Later the two nonnegative expected losses are each at most $((1-\epsilon)^{-c}+o(1))P_N^2/2$ by monotonicity. Taking their difference costs no factor of two. This proves the expected loss assertions of Corollaries~\ref{stopping} and~\ref{discretetime}.

\subsection{The two deterministic amplification factors}
\pdfbookmark[1]{\thesubsection. The two deterministic amplification factors}{outline.\thesubsection}
Use Appendix~\ref{apptanh}'s notation, write $d=d_N$ and $H=H_N=1/(\lambda_0 c_0 d)$, and put
\[
 k=-\frac{bg''(\zeta)}{2(1+s^2)},\qquad
 \nu=\ell(1-x_{B,0}(0)^2)\sqrt{\mathrm{Var}(Z)},\quad Z\sim\psi .
\]
Here $Z\sim\psi$ means density $\psi$, and $x_{B,0}(0)$ is the initial transformed location of group $\sB$. With fixed initial locations let $L_*=\partial_p\mathfrak a(X_0(p))|_{p=0}$ in \eqref{amplitude}. Then $\varsigma^2=L_*\Sigma L_*^\top>0$ by \eqref{transverse}--\eqref{sampleamp}. The standardized empirical amplitude $\sqrt N\mathfrak a(X_0^N)/\varsigma$ differs from $G_N$ by $o_{\Prob}(1)$. Let $Q_0$ denote the integral of $\lambda M$ on the reference orbit. Define $K_0(0)=0$ by integrating the derivative of the velocity with the residual held fixed,
\[
 K_0'(t)=
 \left.\partial_x[\alpha(x)(r_{0,1}(t)+g'(x)r_{0,2}(t))]\right|_{x=x_{B,0}(t)} .
\]
The two factors, for the empirical center displacement and for the within-group spread respectively, are
\begin{equation}\label{centers}
 A_N(t)=\sqrt{\frac{c_2}{c_0 d}}\,\frac{\varsigma}{\sqrt N}e^{Q_0(t)},\qquad
 S_N(t)=\sqrt{\frac{k}{c_0 d}}\,\nu\sigma e^{K_0(t)},\qquad
 A_N(b_N)=1,\quad S_N(b_N)\big|_{\sigma=\sigma_c(N)}=1 .
\end{equation}
The equations for the center and the scale use late crossings, where both clocks increase. In particular
\[
 Q_0(b_N)=\tfrac12\log N+\tfrac12\log(c_0d/c_2)-\log\varsigma,\qquad
 \sigma_c(N)=\nu^{-1}\sqrt{c_0d/k}\, e^{-K_0(b_N)} .
\]
Since $Q_0(t)\sim\lambda_0/(4sD_0(t))$ and $D_0(t)\sim(8sc_0t)^{-1/2}$, $b_N\sim t_N^\circ$. Relative accuracy on this scale alone need not locate the center to $o(H)$.

\subsection{The logarithmic correction}
\pdfbookmark[1]{\thesubsection. The logarithmic correction}{outline.\thesubsection}
We show that for a constant $K_\circ$ depending on the orbit,
\begin{equation}\label{relative}
 K_0(t)-\varrho Q_0(t)=-\kappa\log(1/D_0(t))+K_\circ+o(1),\quad
 \chi_\omega(0)=\frac{2\alpha_0 g''(\zeta)bl}{(b+l)^2(1+s^2)},\quad
 \kappa=\frac{2\varrho g''(\zeta)\chi_\omega(0)c_0}{4s(b+l)}>0 .
\end{equation}
In the following expansions exponentially small errors are integrable and can be omitted. On $h=v=p=0$, write $D$ for the deficit and $x=x_B$. Invariance in \eqref{factored} gives $B=-D^2AW_D$, whence $x_C=-x+O(D^2)$. In the orthogonal residual basis of Appendix~\ref{popspread}, invariance of the first graph gives
\[
 G_{11}\chi+G_{12}= E_D D^2 A-E_\omega B
\]
before setting $v=0$. The right side has no linear part. At zero, $G_{11}=(b+l)\alpha_0(1+s^2)$ and $\partial_\omega G_{12}=-2\alpha_0^2 g''(\zeta)bl/(b+l)$. This proves the formula for $\chi_\omega$.

Both nonsaturating locations have velocity $O(D^2M)$ along the two graphs. Thus $r_{0,1}+g'(x)r_{0,2}=O(D^2M)$. Differentiating the coordinate identities at fixed $D$ gives
\[
 x_{B,\omega}-x_{C,\omega}=\alpha(x)+O(D^2),\quad
 b x_{B,\omega}+l x_{C,\omega}=-E_\omega+O(D^2),\quad
 E_\omega=\chi_\omega(0)c_0D+O(D^2).
\]
For the second identity, $e_{x_B}=-b(1+sg'(x))/(1+s^2)$ and the slopes agree to $O(D^2)$. Since $E_\omega=O(D)$, the correction from the coefficient is $O(D^2)$. It follows that
\begin{align*}
 \lambda&= B_\omega+O(D^2)
 =-g''(x)(1-s\chi)\left(\frac{\alpha(x)}{\varrho}-\frac{2E_\omega}{b+l}\right)+O(D^2),\\
 K_0'&=-\alpha(x)g''(x)(1-s\chi)M+O(D^3).
\end{align*}
Subtracting $\varrho\lambda M$ leaves $-2\varrho g''(\zeta)\chi_\omega(0)c_0^2 D^2/(b+l)+O(D^3)$. Now $(\log(1/D))'=4sc_0D^2+O(D^3)$ and $D^3$ is integrable, proving \eqref{relative}. Since $D_0(b_N)\sim d$, substitution gives
\begin{equation}\label{scalefine}
 \sigma_c(N)\sim\frac{\sqrt{c_0/k}}{\nu} e^{-K_\circ}
 \left(\varsigma\sqrt{c_2/c_0}\right)^{\varrho}
 N^{-\varrho/2}d^{(1-\varrho)/2-\kappa}.
\end{equation}
Substituting $\chi_\omega(0)$ in \eqref{relative} gives $\theta=(\varrho-1)/2+\kappa$ in Theorem~\ref{phase}. In the normalized example $\kappa=387200/1442401$.

\subsection{A simultaneous limit for both amplitudes}\label{both}
\pdfbookmark[1]{\thesubsection. A simultaneous limit for both amplitudes}{outline.\thesubsection}
Take $\sigma=0$ or $\sigma=N^{-\varrho/2+o(1)}$. Let $t_c$ be the first late time with $\max(A_N,S_N)=1$. We have $t_c\sim t_N^\circ$. Along a subsequence let $(A_N(t_c),S_N(t_c))\to(a_1,a_2)$. For $x,y\ge0$ define $R_{x,y}$ on the entire real line by
\begin{equation}\label{odeprofile}
 R=1-U^2-V^2,\qquad U'=RU,\quad V'=\varrho RV,\qquad
 e^{-u}U\to x,\quad e^{-\varrho u}V\to y\quad(u\to-\infty).
\end{equation}
For existence and uniqueness put $U=xe^w$, $V=ye^{\varrho w}$. Then $w'=1-x^2e^{2w}-y^2e^{2\varrho w}$, with $w-u\to0$ at $-\infty$. Integrating $du/dw-1$ from $-\infty$ defines the inverse up to the unique zero of the right side, and covers the entire $u$-axis. This also gives continuous dependence on bounded time intervals. If both incoming coefficients vanish, $R=1$. Otherwise $R$ decreases strictly from one to zero.

For $\mathbf n=(s,-1)/\sqrt{(1+s^2)/2}$ we claim, uniformly on each compact $u$-interval,
\begin{equation}\label{matchedprofile}
 \left(\frac{r_N(t_c+Hu)}{P_N},\frac{r_\infty(t_c+Hu)}{P_N}\right)
 =\mathbf n\left(R_{a_1|G_N|,a_2}(u), R_{0,a_2}(u)\right)+o_{\Prob}(1).
\end{equation}
Both residuals here use the same spread. Multiplication by $\mathbf n$ is componentwise in the pair. The signed amplitude may be negative, which leaves its square unchanged.

\paragraph{Entry estimates.}
Let $t_a=t_N^\circ/2$. Couple each initial draw with its group atom, and use the group means of the transformed locations as the three coordinates in $D,\omega,v$. Use $p$ for the two sampled mass deviations and $p=0$ for the infinite-width limit. All counts are positive with probability tending to one. Take $e,n$ from the actual residual, $h=e-E(D,\omega,p)$, and let $S$ be the conditional standard deviation of $x$ in $\sB$. Put
\[
 U_N=\sqrt{c_2/(c_0d)}\,v,\qquad V_N=\sqrt{k/(c_0d)}\,S .
\]
Up to $t_a$, \eqref{atanearly} and Lemma~\ref{lem:track} give polynomial accuracy in all locations relative to the reference. In fact, with $\omega_*=(1-1/\sqrt2)/2$, the spread changes a coupled location from its sampled atom by at most $N^{-\varrho\omega_*+o_{\Prob}(1)}$, by \eqref{S:poprate} and pre-exit tracking. Since $\varrho>1$ this is $o_{\Prob}(\sqrt d\,A_N(t_a))$. On the atomic sample, $Q(t_a)=Q_0(t_a)+o_{\Prob}(1)$ by \eqref{atanearly}. Formula \eqref{ampfactor} therefore gives the first assertion in
\begin{equation}\label{entry}
 U_N(t_a)=A_N(t_a)(G_N+o_{\Prob}(1)),\qquad
 V_N(t_a)=S_N(t_a)(1+o_{\Prob}(1)).
\end{equation}
Set $G_N=0$ for the infinite-width limit. For the second assertion, integrating divided differences of the velocity multiplies every nonzero pairwise separation in $\sB$ by $\exp(K_0(t_a)+o_{\Prob}(1))$, uniformly. The integrated error vanishes since a polynomially small location and residual error is integrated for $O(\log^2 N)$ time. The initial conditional standard deviation is $(\nu+o_{\Prob}(1))\sigma$ by the law of large numbers. The diameter is at most a constant times $S$ with high probability. In $\sA,\sC$ the positive integrated expansion is at most $O(\log\log N)+o_{\Prob}(1)$ by \eqref{S:lambda}, so their diameters are $\sigma N^{o_{\Prob}(1)}$. Also $|h(t_a)|\le N^{-\varrho\omega_*+o_{\Prob}(1)}$ up to an exponentially small atomic fast term.

\paragraph{Controlling errors before the transition.}
Write $A=A_N$, $B=S_N$, $F=A+B$ only in this paragraph, and $r_D=D^{-1}-D_0^{-1}$. Truncate $|G_N|+\sqrt N|p|$ at a fixed large $K$ and send $K$ to infinity last. Let $\epsilon_N$ absorb the two smaller diameters, $|p|$ and $|h(t_a)|$. It may absorb fixed powers of $1/d$ while $\epsilon_N/F(t_a)=O(N^{-\epsilon})$ for some $\epsilon>0$, on events whose probabilities tend to one. Initially $r_D(t_a)$ is polynomially small by pre-exit tracking. We do not require a comparison of this last bound to $F(t_a)$.

On $[t_a,t_c-LH]$, with $L$ large and fixed, bootstrap $|U_N|+V_N\le K_1F$, $|r_D|\le1$ and $\operatorname{diam}_{\sB}\le K_2 S$. Here $D_0\asymp d$, and the logarithmic derivatives of the nonzero factors $A,B$ are between positive multiples of $d$. The residual is $O(d)$ by monotonicity. In the small coordinate box, Taylor's theorem gives
\begin{align}
 n&=M(D,v,p)-kS^2+O\big((d+|v|+S+|h|)(S^2+|h|)+\epsilon_N\big),\label{jone}\\
 D^+|h|&\le-c|h|+C(d+|v|+S)S^2+\epsilon_N,\label{jtwo}\\
 |\dot v-\lambda(D,v,p)nv|&\le C\{(d+|v|+|h|)(|h|+S^2)+dS^2\}+\epsilon_N,\label{jthree}\\
 |\dot r_D|&\le C\{d^2|r_D|+d|v|+v^2+S^2+|h|\}+\epsilon_N.\label{jfour}
\end{align}
Here $D^+$ is the upper right derivative. To see \eqref{jone}, replace each group by an atom at its mean. The fast projection changes by $O(S^2+\epsilon_N)$. In the normal projection the quadratic coefficient of the second feature in $\sB$ gives $-kS^2$ in the actual residual. Inverting the fast coordinate changes the normal projection by its derivative $O(d+|v|+|h|+S^2)$ times the displacement. The group velocities differ from the velocities at the means evaluated with the actual residual by $O(dS^2+\epsilon_N)$. In $\dot r=-Gr$ the Gram matrix differs from its first-graph value by $O(|h|+S^2+\epsilon_N)$. The coefficient of $n-M$ in the fast equation is $O(d+|v|+|h|+S^2+\epsilon_N)$ and that on $h$ is strictly negative. The derivatives of $E$ in the moving coordinates are $O(d+|v|+|p|)$. Absorption proves \eqref{jtwo}.

For \eqref{jthree}, use
\[
 r=n\{(s,-1)+\chi(1,s)\}+(h+\chi(M-n))(1,s).
\]
The coefficient of the last scalar in the equation for $v$ is $O(d+|v|+|h|+S^2+\epsilon_N)$. Changing the slopes from their graph values costs $O(d(|h|+S^2)+\epsilon_N)$, while the remaining graph coefficient is exactly $\lambda v$. For \eqref{jfour}, differentiate $D^{-1}$, use the product $AM$ in \eqref{factored} (here $A$ is the graph coefficient) and $|D-D_0|\le Cd^2|r_D|$.

These estimates also keep the two small diameters negligible. Indeed \eqref{jtwo} gives $|e|=O(d^{3/2})+\epsilon_N$ and \eqref{jone} gives $n\asymp d$ for large $L$. The velocity derivative is then negative in $\sC$ and $O(d^2)$ in $\sA$ as long as its diameter is at most $d^2$. Since the interval has length $O(d^{-2})$, a constant enlargement of the entering bound closes this last restriction. In $\sB$ the log growth of any nonzero separation differs from $K_0'$ by at most
\[
 C\{d^2|r_D|+d(|v|+S)+v^2+S^2+|h|\}+\epsilon_N.
\]
This follows by subtracting the velocity derivatives using \eqref{jone}. Averaging squared separations gives the same bound for $\dot S/S-K_0'$. The ratio of the diameter to $S$ has logarithmic derivative bounded in magnitude by $Cd\operatorname{diam}_{\sB}$, by the mean value theorem applied inside the group.

For $j>0$, $\int_{t_a}^t F^j\le C_jF(t)^j/d$. Stable convolution in \eqref{jtwo} yields $|h|\le C_{K_1,K_2}d^{3/2}F^2+\epsilon_N$. Gronwall in \eqref{jfour} gives
\[
 |r_D(t)|\le O(N^{-\epsilon'})+C_{K_1,K_2}(\sqrt d\, F(t)+F(t)^2)
\]
for some $\epsilon'>0$. The distortion integral is $O_{K_1,K_2}(\sqrt d F(t))$. Integrating the separation error above, or the bound for $|\lambda n-Q_0'|$ obtained from \eqref{jone}, yields the same right side with adjusted constants. Thus variation of constants gives
\begin{equation}\label{jmatch}
 \frac{|U_N(t)-A(t)G_N|+|V_N(t)-B(t)|}{F(t)}
 \le o_{\Prob}(1)+C_{K_1,K_2}\big(\sqrt d\,F(t)+F(t)^2\big).
\end{equation}
In detail, after rescaling \eqref{jthree} its additive error is at most $Cd^{3/2}F^2+\epsilon_N$. For $s_0\le t$, $A(t)/A(s_0)\le F(t)/F(s_0)$ since $K_0'>Q_0'$ at late times. Its propagated integral divided by $F(t)$ is therefore $O(\sqrt d F(t))+o(1)$. The separation estimate gives the same right side as \eqref{jmatch} for $|V_N/B-1|$ when $B>0$. Choose $K_1,K_2$ with slack at entry and then $L$ large, since $F(t_c-LH)$ is then small. This improves all three temporary bounds. A zero initial diameter stays zero by uniqueness.

\paragraph{Passage through the transition.}
On compact $u$ intervals $A_N(t_c+Hu)\to a_1e^u$ and $S_N(t_c+Hu)\to a_2e^{\varrho u}$ by integrating their logarithmic derivatives. Starting at $-L$, $D/d\to1$ since $\dot D=O(d^3)$ while the amplitudes stay bounded. On each fixed interval, $h=O(d^{3/2})+o(d^2)$ and both smaller diameters remain negligible. The integrated distortion in $\sB$ is $O_L(\sqrt d)$. Equations \eqref{jone}--\eqref{jthree} imply
\[
 \frac n{c_0d}=1-U_N^2-V_N^2+o(1),\qquad
 \frac{\dd U_N}{\dd u}=\frac n{c_0d}U_N+o(1),\qquad
 \frac{\dd V_N}{\dd u}=\varrho\frac n{c_0d}V_N+o(1).
\]
The last equality uses the divided difference $\lambda_* n+O(d^{3/2})$. The limiting sum of squares cannot cross one from below. Continuous dependence extends the bounds to every fixed right endpoint. For matching as $u\to-\infty$, \eqref{jmatch} identifies the incoming coefficient of $U_N$ even if $a_1=0$, since $\varrho>1$. The relative estimate for $V_N$ identifies its coefficient when $a_2>0$ and bounds it by zero in the limit when $a_2=0$. More explicitly, take any sequence on the truncated events along which the entry errors vanish and $G_N$ converges. Extract solutions on successive compact intervals. Letting $L$ increase, the incoming conditions and uniqueness in \eqref{odeprofile} determine every limit. This proves approximation in probability by the profiles evaluated at $G_N$. Tightness and removal of the truncation give \eqref{matchedprofile}.

\subsection{Crossings and the supremum over time}
\pdfbookmark[1]{\thesubsection. Crossings and the supremum over time}{outline.\thesubsection}
For the atoms $t_c=b_N$, $(a_1,a_2)=(1,0)$ and $R_{|G_N|,0}(u)=(1+G_N^2e^{2u})^{-1}$. On $\delta\le|G_N|\le K$ the first crossings of any fixed finite collection of levels $0<z<1$ lie in a common compact interval for the profile, with slopes bounded away from zero there at each crossing. Monotonicity and \eqref{matchedprofile} give \eqref{common} by bracketing. Now take $K\uparrow\infty$, $\delta\downarrow0$ using the CLT. In particular the probability of an infinite crossing at any of the stated levels tends to zero.

Here we write $r$ for the relative spread $\xi$ of Theorem~\ref{phase}. For a finite positive limit $r=\lim\sigma/\sigma_c(N)$ we may translate the window by a bounded amount in $u$ to center it at $b_N$. The incoming coefficients in \eqref{matchedprofile} become $(|G_N|,r)$ for the sample and $(0,r)$ for the infinite-width limit. Hence the profile of Theorem~\ref{phase} is
\begin{equation}\label{profilefine}
 \mathcal F(r)=\sup_{u\in\R}\left|R_{0,r}(u)-\E R_{|G|,r}(u)\right|.
\end{equation}
For clarity, the expectation precedes the supremum. Theorem~\ref{upper} and the common envelope of Appendix~\ref{popspread} bound the second moment of the normalized path discrepancy uniformly. This gives convergence of the expectations uniformly on compact intervals, by truncation and compact-interval convergence. Up to $t_a$ the normalized discrepancy vanishes in probability uniformly. From $t_a$ to $t_c-LH$, \eqref{jone} and the bound on $r_D$ give a normalized error $O_K(\sqrt d F+F^2)+o(1)$ against the atomic orbit. Let $L$ and then $K$ increase. After $t_c+LH$ both limiting residuals tend to zero as $L$ grows. Monotonicity and uniform integrability of the discrepancy control the whole tail. The same reasoning gives limit zero at $r=\infty$, since then $(a_1,a_2)=(0,1)$. At $r=0$, evaluating at large fixed $u$ gives the lower bound one in the iterated limit. After that time the sampled norm is small and the normalized limiting norm at most $1+o(1)$ by monotonicity, giving the upper bound one.

These tail estimates also apply directly to \eqref{odeprofile}, proving continuity of $\mathcal F$ on the compactified half-line. For infinity translate $u$ by $-(\log r)/\varrho$, which replaces $(|G|,r)$ by $(|G|r^{-1/\varrho},1)$. For finite $r>0$ the supremum is strictly less than one by continuity and the two tails. It is positive since the difference at $-\infty$ is asymptotic to $e^{2u}$ by \eqref{odeprofile}, dominated after rescaling by $G^2+2r^2$ for $u\le0$.

For the first width $N_{1/2}(\sigma)$ defined in Appendix~\ref{brackets}, the critical profile yields the sharper relation
\[
 N_{1/2}(\sigma)\asymp \sigma^{-2/\varrho}(\log(1/\sigma))^{2\theta/\varrho},
 \qquad \theta=(\varrho-1)/2+\kappa .
\]
Indeed, \eqref{halfwidth} first localizes the log exponent of $N_{1/2}$. A subsequence on which its ratio to $\sigma^{-2/\varrho}(\log(1/\sigma))^{2\theta/\varrho}$ tends to zero gives $\sigma/\sigma_c\to0$ by \eqref{scalefine}, contradicting the defining inequality. A ratio tending to infinity gives $\sigma/\sigma_c\to\infty$ even at the preceding integer width, contradicting minimality. This proves the two-sided bound without assuming that the profile is monotone.

\subsection{Noninteger input ratios in flow}\label{realflow}
\pdfbookmark[1]{\thesubsection. Noninteger input ratios in flow}{outline.\thesubsection}
For every fixed $m>1$ use the independent coordinate $\xi$ of Appendix~\ref{otherinputs} and $\delta=\min(1,m-1)$. Constants need not be uniform as $m\downarrow1$. At $D=\omega=p=0$ the extension with $e=0$ has an equilibrium for each small $\xi$. The first group has zero linear velocity in $D,\xi$, hence $E,E_\omega,\chi$ vanish on this line. Also $W(0,\xi,0)=0$ and $W_\xi(D,\xi,0)=O(D)$. Thus on the two graphs
\[
 B=-D^2AW_D-2(m-1)\xi DAW_\xi/(2-D)=O(D^2),\qquad
 \lambda=B_\omega+O(D^2).
\]
The two finite locations still satisfy $x_C=-x_B+O(D^2)$ and have velocity $O(D^2M)$. Invariance adds $E_\xi\dot\xi/M$ with zero linear part. The value of $\chi_\omega(0)$ can be computed with $D=\xi=0$ fixed, where the Gram identity holds. Now $E_\omega=\chi_\omega(0)c_0D+O(D^{1+\delta})$ and $M=c_0D+O(D^{1+\delta})$. The remainder after cancellation in the derivative of $K_0-\varrho Q_0+\kappa\log(1/D_0)$ is $O(D^{2+\delta})$ up to exponential errors, hence integrable. The individual growth integrals must be kept unexpanded.

Along the physical surface $|\partial_D\xi|\le C\xi/D$, while $M_\xi=O(D)$ at $v=p=0$. Hence the derivatives of $AM,\lambda M$ along this surface are bounded. At fixed $\xi$, $M_v=O(D+|v|+|p|)$. The coefficient multiplying $h$ in the transverse equation is $O(D+|v|+|p|+|h|)$ uniformly for small $\xi$, since the $\omega$ velocity has zero fast derivative on the equilibrium line and the added term contains $W_\xi D\xi$. The off-diagonal Gram entry also vanishes on the line. Thus \eqref{jone}--\eqref{jfour} hold with the lifted coefficients. Taylor derivatives in the first group cost at most fixed powers of $1/d$, absorbed in $\epsilon_N$. The velocity derivative there is still $O(d^2)$ since $\alpha(x)g''(x)=O(d^m)$. The additional $O(\xi D)/d$ in the scaled equation tends to zero. This proves all the flow conclusions for arbitrary fixed $m>1$.

%% file: steps.tex
\section{The common delay for a fixed gradient step}\label{steps}
\pdfbookmark[0]{\thesection. The common delay for a fixed gradient step}{outline.\thesection}
\begin{appthm}[Common delay in gradient descent]\label{discdelay}
For every sufficiently small fixed GD step, Theorem~\ref{delay}, the equivalents in \eqref{tananswer} and the tanh time ratio of Corollary~\ref{stopping} hold on a local graph with step-dependent tuning, derivative $L_*$ and centering $b_N$. The local step is $h_{\rm GD}\ell^2/2$.
\end{appthm}
 Initially take $m=2$ and local step $\Delta=h_{\rm GD}\ell^2/2$. Choose it small enough for descent and for the stable multiplier below to lie in $(0,1)$. The exact update in $X=\ell w$ is
\[
 X^+=X+\Delta(1-x^2)(r_1+g'(x)r_2),\qquad
 x^+=\tanh\big(\operatorname{arctanh}x+\Delta(1-x^2)(r_1+g'(x)r_2)\big).
\]
The addition formula extends the latter map analytically through $x=1$. Constants may depend on the fixed step. The result concerns the atomic law.

\subsection{The two invariant graphs of the map}
\pdfbookmark[1]{\thesubsection. The two invariant graphs of the map}{outline.\thesubsection}
In the coordinates $D,\omega,e,p$ of Appendix~\ref{apptanh} the derivative at the base point is the identity except for the multiplier $1-\Delta(b+l)\alpha_0(1+s^2)$ in $e$. There is a local $C^9$ graph $e=E(D,\omega,p)$ tangent to zero. The deviation $h=e-E$ satisfies $h^+=\gamma(X)h$ with $0<\gamma\le\gamma_*<1$, using $X$ in coefficients for the full state. To construct the graph, cut off nonlinear remainders at radius $\epsilon$ to keep their derivatives $O(\epsilon)$ at first order. Iterate the forward graph transform from zero. On small-slope graphs the center projection is invertible by contraction since it differs from the identity by a Lipschitz perturbation of size $O(\epsilon)$. The new slope is bounded by $(\gamma(0)+O(\epsilon))$ times the old slope plus $O(\epsilon)$. Differentiating the image identity at orders $2\le j\le10$ gives at most $(\gamma(0)+O(\epsilon))(1+O(\epsilon))^j$ on the highest derivative, with other terms bounded in terms of lower orders. For a fixed sufficiently small cutoff the derivatives are uniformly bounded by induction. Compactness and sup norm contraction with factor $\gamma(0)+O(\epsilon)$ give a $C^9$ limit. Subtraction gives the factorization of $h^+$.

All nearby fixed points with $r=0$ lie on the graph. Division as in Appendix~\ref{apptanh} gives $E=\chi M$ with $M=n|_{h=0}$. The graph map has the form
\[
 D^+=D-\Delta D^2 AM,\qquad \omega^+=\omega+\Delta BM .
\]
The values of $M_D,c_2,A(0),B_\omega(0),B_p(0)$ at the base are unchanged. The remainder in each $I$ increment beyond first order is $O(\Delta^2M^2(s-g'(x)+(1+sg'(x))\chi)^2)$ for the finite locations, so its quotient by $\Delta M$ has zero first derivative at the base. The higher terms in $D$ carry $D^2M^2$, and the projected second derivative of $M$ uses only the tangent of $E$.

\paragraph{The limiting curve.}
Dividing an increment by $M$ does not preserve invariant curves of a step map. We instead construct a $C^3$ curve $\omega=W(D)$ at $p=0$, $0\le D\le d_0$, for the original map. Write $f,g_1$ for its $D,\omega$ components. Choose a degree-at-most-four polynomial $P$ through zero such that
\[
 g_1(D,P(D))-P(f(D,P(D)))=O(D^6).
\]
Indeed division by $\Delta M$ gives $B+D^2 A\int_0^1P'(D-\theta\Delta D^2AM)\,\mathrm d\theta=0$ through order four. Each new coefficient of $P$ enters with multiplier $\lambda_0\ne0$. In $z=\omega-P(D)$ put $F=f(D,P+z)$ and $J=g_1(D,P+z)-P(F)$. On $|z|\le L_0 D^5$,
\[
 F=D-4sc_0\Delta D^3+O(D^4),\quad F_z=O(D^3),\quad
 J(D,0)=O(D^6),\quad J_z=1+\Delta c_0\lambda_0D+O(D^2).
\]
Given a graph $Z$, define its pullback $Y$ by $J(D,Y)=Z(F(D,Y))$. Starting from zero we preserve $|Z^{(i)}(D)|\le L_iD^{5-i}$ for $0\le i\le4$. The endpoint signs at $\pm L_0D^5$ follow for $L_0$ larger than the defect coefficient divided by $\Delta c_0\lambda_0$. The equation is strictly increasing in $Y$ after subtraction. For $1\le i\le4$ implicit differentiation gives
\[
 (J_z-Z'(F)F_z)|Y^{(i)}|\le (1+O(D^2))L_iD^{5-i}+C_iD^{6-i}.
\]
Use $F_D=1+O(D^2)$ for $i=1$ and the same bound on the total derivative along $Y$ for $i>1$. The remainder follows from the defect and the smooth factorization $J(D,z)-J(D,0)-z=O(Dz+z^2)$. Each $C_i$ depends only on the lower-order bounds. Choose $L_i$ successively and then reduce $d_0$ so the linear gain on the left dominates.

The difference of two pullbacks is bounded by the difference of the original graphs at a common forward argument times a factor at most one. After $j$ pullbacks that argument is at most $C(1+j)^{-1/2}$ by the estimate for $F$. The remaining difference is at most $2L_0$ times its fifth power. This proves uniform Cauchy convergence. Compactness in $C^3$ gives $W=P+\lim Z$, which we extend $C^3$ across zero for local coordinates.

\subsection{Tuning with the mass response included}
\pdfbookmark[1]{\thesubsection. Tuning with the mass response included}{outline.\thesubsection}
Put $L=-B_p(0)/\lambda_0$ and $v=\omega-W(D)-Lp$. The exact physical recursion is
\begin{align}
 v^+&=(1+\Delta\lambda M)v+\Delta M R(D,p)p+\Delta J_1h,\label{steprec}\\
 D^+&=D-\Delta D^2(AM+O(h)),\qquad h^+=\gamma h .\nonumber
\end{align}
Here $\lambda=\lambda_0+O(D+|v|+|p|)$, $R=O(D+|p|)$ and $J_1=O(D+|v|+|p|+|h|)$. To see this, subtract the integral difference quotient for $W$ as for $P$. On the first graph the coefficient vanishes for $v=p=0$, and its mass derivative at $D=0$ vanishes by the choice of $L$. Split in $v$ and then in $p$ to obtain $C^1$ coefficients. Across $D=0$ we only need the extended coordinate map and the coefficient of $v$ given by this same divided difference. The last term comes by subtracting the map at $h=0$.

Let $Q_j=\sum_{i<j}\log(1+\Delta\lambda_i M_i)$. Cut off the map near its linear part preserving the fast factor, and cut off the nonlinear growth and forcing coefficients. Define
\[
 \mathfrak a_\Delta(X_0)=v_0+\sum_{i\ge0}e^{-Q_{i+1}}\Delta J_{1,i}h_i .
\]
This is $C^1$ with differential $\dd v$ at zero. Indeed the extended derivative norm is at most $1+\epsilon$, the log increments have magnitude at most $\epsilon$, and $|h_j|\le\gamma_*^j|h_0|$. Differentiating costs at most $C(1+j)(1+\epsilon)^j$ in the multiplicative estimate, since the stable multipliers are bounded below. Take $\epsilon$ small for summability. Up to leaving the box,
\begin{equation}\label{stepamp}
 v_j=e^{Q_j}\left(\mathfrak a_\Delta+
 \sum_{i<j}e^{-Q_{i+1}}\Delta M_iR(D_i,p)p\right)+O(\gamma_*^j|h_0|).
\end{equation}
For $p=0$, $\mathfrak a_\Delta=0$ selects a graph over the first two weights because its $x_C$ derivative tends to $-1/\alpha_0$. It contains the curve $h=v=0$. Restrict to small positive $D_0$ and $|h_0|<\epsilon_0D_0$ as in Appendix~\ref{surface}. Then $v,h$ decay geometrically and $D_j\sim(8sc_0 j\Delta)^{-1/2}$ because
\[
 D_{j+1}^{-2}-D_j^{-2}=2\Delta(AM+O(h))/D_j+O(\Delta^2(M^2+h^2)).
\]
The upper and lower comparisons close as in \eqref{prest}, since geometric decay dominates $(D_0^{-2}+Cj)^{-1/2}$. This gives the loss equivalent.

Along this reference orbit define the row used in Theorem~\ref{delay} by
\[
 L_*=\partial_p\mathfrak a_\Delta+
        \sum_{i\ge0} e^{-Q_{0,i+1}}\Delta M_{0,i}R(D_{0,i},0),
\]
where physical starting positions are fixed and subscript $0$ denotes the reference orbit. The sum is $O(D_0)$ because $\lambda\ge\lambda_0/2$ and $e^{-Q_i}-e^{-Q_{i+1}}=e^{-Q_{i+1}}\Delta\lambda_iM_i$. The derivative tends to $-L$ and $L_2\ne0$ by \eqref{transverse}. Shrink the open graph piece to keep $L_*\ne0$. The series is needed because invariance was imposed at limiting group proportions only.

\subsection{The shorter time scale}
\pdfbookmark[1]{\thesubsection. The shorter time scale}{outline.\thesubsection}
Linearly interpolate the reference $Q_{0,j}$ in local time to define $b_N,A_N$ in \eqref{centers} with $\varsigma^2=L_*\Sigma L_*^\top$. Its slope is asymptotic to $\lambda_0c_0D$, hence $b_N\sim t_N^\circ$ with the same $H$. Restrict to $\sqrt N|p|\le K$. Until $t_a=t_N^\circ/2$ rounded down, the sampled and reference orbits agree up to a negative power of $N$. To verify this, up to $j_b\Delta=\epsilon_b\log N+O(\Delta)$ use Lipschitz dependence to get $O(N^{-1/4})$ errors with $\epsilon_b$ small. Later both fast variables are polynomially small. While $|Q_j-Q_{0,j}|$ and $|r_D|=|D_j^{-1}-D_{0,j}^{-1}|$ are at most one, \eqref{stepamp} and telescoping for the preceding positive $M_i$ give
\[
 |v_j|\le C_K N^{-1/2}e^{Q_{0,j}}+O(\gamma_*^j)
 \le N^{-(1-1/\sqrt2)/2+o(1)}+O(\gamma_*^j).
\]
This preserves $M_j\asymp D_j>0$. Subtract the reciprocal increments $\Delta(AM+O(h))/(1-\Delta D(AM+O(h)))$ to obtain
\[
 |r_D^+|\le(1+C\Delta D_{0,j}^2)|r_D|+
 C\Delta\{D_{0,j}|v_j|+v_j^2+|p|+\gamma_*^j\}.
\]
The product costs a power of $\log N$ since $\sum\Delta D_{0,j}^2=O(\log\log N)$ up to $t_a$. The log multiplier differences are bounded by the same additive terms plus $C\Delta D_{0,j}^2|r_D|$. This improves both restrictions to polynomially small errors. Convergence on fixed prefixes and the telescoping tail show that the partial row in \eqref{stepamp} at $t_a$ tends to the reference row. This proves \eqref{entry} with $V_N=0$ and $G_N=\sqrt N L_*p/\varsigma$.

On $[t_a,b_N-L'H]$, for $L'$ large and fixed, bootstrap $|U_N|\le K_1A_N$ and $|r_D|\le1$. Here $D_{0,j}\asymp d$ and $\sum_{i\le j,\,i\Delta\ge t_a}\Delta A_N(i\Delta)^m\le C_m A_N(j\Delta)^m/d$ for any fixed $m>0$. The reciprocal and log multiplier estimates give $|r_D|+|Q_j-Q_{0,j}|\le O(N^{-c})+C_{K_1}(\sqrt d A_N+A_N^2)$ for some $c>0$. The row sum after $t_a$ is uniformly $o(1)$ by telescoping. Formula \eqref{stepamp} proves \eqref{jmatch} with $S_N=0$, closing the bootstrap. On each compact interval of $u=(j\Delta-b_N)/H$, $D/d\to1$ and the scaled increment of $U_N$ divided by $\Delta/H$ equals $(1-U_N^2)U_N+o(1)$ while $U_N$ stays bounded. The mesh tends to zero. Summation and discrete Gronwall on bounded intervals followed by matching at $-L'$ as in Appendix~\ref{both} give \eqref{matchedprofile} with $(a_1,a_2)=(1,0)$. Rounding the crossing costs at most one step.

Before any fixed fraction of $t_N^\circ$ below one the normalized discrepancy vanishes uniformly in probability. On the window both residuals lie asymptotically on the same ray, with normalized distance at most one. At large fixed positive $u$ the empirical residual is small in the iterated limit and the limiting norm is asymptotic to $P_N$. Monotonicity controls the tail and Theorem~\ref{upper} with moment $2q$ supplies uniform integrability. Taking that deterministic time for the bias lower bound gives \eqref{tananswer}. The crossing argument gives \eqref{common} and the first-order ratio, including $z\ge1$.

\subsection{Real input ratios}
\pdfbookmark[1]{\thesubsection. Real input ratios}{outline.\thesubsection}
For noninteger $m>1$ lift $\xi=(D/(2-D))^{m-1}$ as in Appendix~\ref{otherinputs}. Use the two smooth formulas there for $g,g'$ at the first location and adjoin $\xi^+=\xi\exp(-2(m-1)(X_A^+-X_A))$. Take a $C^{20}$ first graph by the same transform with 21 derivative bounds. The added linear direction is central. The vanishing facts of Appendix~\ref{realflow} persist since at $D=\omega=p=0$ the first group's motion has zero linear part. On this graph the step at $p=0$ has
\[
 D^+=D-\Delta D^2AM,\qquad \xi^+=\xi-\Delta \xi DA_1M,\qquad
 \omega^+=\omega+\Delta BM,
\]
where $A,A_1>0$ locally and $A_1(0)=4(m-1)s$. The correction to $B$ from the $I$ increments again has zero first derivative at the base.

Take $0\le D\le d_0$, $|\xi|\le\xi_0$ and $P(D,\xi)=\sum_{i=1}^4P_i(\xi)D^i$. After division by $\Delta M$ the defect is
\[
 B+D^2A\int_0^1P_D(\ell_\theta)\,\mathrm d\theta+
 \xi DA_1\int_0^1P_\xi(\ell_\theta)\,\mathrm d\theta
\]
for the segment between the two base points evaluated at $\omega=P$. The coefficient $P_i$ first enters at order $i$ with multiplier $B_\omega(0,\xi,0,0)$ bounded away from zero. Its $\xi$ derivative enters one order later. This gives an undivided defect $D^6$ times a $C^4$ factor. For $z=\omega-P$ denote the base update by $(F_1,F_2)$ and the updated difference by $J$. On $|z|\le L_0 D^5$, $F_1=D-\Theta(D^3)$ and $F_2=\xi(1-\Theta(D^2))$ with positive bounded factors bounded away from zero. Also $J_z\ge1+cD$, $(F_1)_z=O(D^3)$ and $(F_2)_z=O(D^2)$ since $M_\omega=O(D)$ there.

Preserve $|\partial_D^i\partial_\xi^j Z|\le L_{i+j}D^{5-i}$ through order four. Measure base input increments in units $(D,1)$, output increments in $(F_1,1)$ and graph values in $D^5$. In these units the first derivative along a graph with the lower order bounds is $I+O(D^2)$, and higher derivatives of the base increments, after separating the highest graph derivative, are $O(D^2)$. This follows by factoring $F_1-D=D^3 f$, $F_2-\xi=D^2g$ after $z=D^5 Z_*$, with bounded scaled derivatives of $Z_*$ at lower orders. Likewise $J-z=D^6 j(D,\xi,Z_*)$ with bounded derivatives through order four. Implicit differentiation of $J(D,\xi,Y)=Z(F_1,F_2)$ gives diagonal coefficient $J_z-\nabla Z\cdot F_z\ge1+cD/2$. The same-order derivatives of $Z$ contribute at most $(1+O(D^2))L_{i+j}$ in the scaled units. Lower-order terms are $O(D)$ with constants depending only on preceding bounds. At first order use the base partial derivative at fixed $z$ before isolating the $Y$ term. Successive choices of $L_i$ prove invariance. The same sup norm argument using $F_1$ and compactness gives $W(D,\xi)$ of class $C^3$ with $W_\xi=O(D)$.

In \eqref{steprec} put $v=\omega-W(D,\xi)-Lp$, with $L$ evaluated at the origin. Now $R=O(D+|\xi|+|p|)$, so the limiting series is $O(D_0+D_0^{m-1})$. Transversality persists. The derivatives of $AM,\lambda M$ in physical $D$ at $v=p=0$ are bounded as in Appendix~\ref{realflow}. Hence the reciprocal and log multiplier estimates are unchanged for every fixed $m>1$.

%% file: criterion.tex
\section{A derivative test for the same delay beyond tanh}\label{criterion}
\pdfbookmark[0]{\thesection. A derivative test for the same delay beyond tanh}{outline.\thesection}
The shape of the limiting delay is independent of the particular input pair. We give a sufficient condition for scalar particles, finitely many atoms and a general number of outputs. All tests are local at the limiting locations.

\subsection{Assumptions and conclusion}
\pdfbookmark[1]{\thesubsection. Assumptions and conclusion}{outline.\thesubsection}
Use $M\ge2$ outputs, local time equal to physical time divided by $M$ and RMS norm $|\cdot|/\sqrt M$ with $|\cdot|$ Euclidean. There are $M+1$ groups of positive masses $a,b_1,\ldots,b_M$ summing to one. One location approaches a limiting feature $F_0(0)$ in a coordinate $D>0$. The remaining locations have features $F_i(x_i)$ in ordinary parameter offsets. Write $f_i=F_i(0)$ and $y=af_0+\sum_{i=1}^M b_i f_i$. With mass perturbations $\pi_i$ summing to zero and $y$ fixed, let
\[
 r=y-(a+\pi_0)F_0(D)-\sum_{i=1}^M(b_i+\pi_i)F_i(x_i),\quad
 \dot x_i=F_i'(x_i)^\top r,\qquad
 \dot D=D^p L(D)F_0'(D)^\top r .
\]
Here $p>1$, $L(0)>0$, and $D^pL(D)$ is the squared derivative of the deficit coordinate in the original parameter. The letter $L$ in this appendix denotes a mobility factor. Assume the training flow exists globally with nonincreasing residual norm. Let the finite curves be $C^9$. Require $F_0=f_0+DJ(D,\xi)$ and $L=L(D,\xi)$ with $C^9$ extensions for a finite list of powers $\xi_j=D^{\beta_j}$, $\beta_j>0$, including $D^{p-1}$. This permits smooth extensions of $F'_0$ via $J+DJ_D+\sum\beta_j\xi_jJ_{\xi_j}$. Smooth factors in the powers may be absorbed in these functions.

Let $T$ have columns $F_i'(0)$, $1\le i\le M$, and put $B=\operatorname{diag}(b_i)$. Assume $\operatorname{rank}T=M-1$. Take a unit normal $n$ to its range, $P=I-nn^\top$, and $u$ spanning $\ker(TB)$ with $u^\top Bu=1$. The sign and excitation tests are
\begin{align}
 c=-a n^\top F'_0(0)>0,\qquad k_i=n^\top F_i''(0),\qquad
 \lambda&=\sum_{i=1}^M b_i k_i u_i^2>0,\label{coretest}\\
 \mathcal J(\pi)=\sum_{i=1}^M b_i u_i k_i z_i(\pi)&\not\equiv0,\quad
 TBz=-P\sum_{i=0}^M\pi_i f_i,\qquad u^\top Bz=0.\label{mix}
\end{align}
Here $c$ is a normal projection. The last two identities determine $z$ uniquely. A displacement $vu$ cancels at first order and reduces the normal residual by $\lambda v^2/2$ at second order. The functional $\mathcal J$ tests whether the adjustment of the visible coordinates after sampling excites this displacement.

\begin{appthm}[Local derivative criterion]\label{more}
Under the preceding assumptions, at fixed masses there is a nonempty local $C^1$ graph of initializations of codimension one. For each fixed point of that graph and independent draws from its law, put
\[
 \nu=p-1,\quad A=L(0)c/a,\quad
 d=\left(\frac{2\lambda}{\nu A\log N}\right)^{1/\nu},\quad
 P_N=cd/\sqrt M,\quad H_N=(\lambda cd)^{-1},\quad t_*=d^{-p}/(pAc).
\]
Then $\|r_\infty(t)\|\sim c(pAct)^{-1/p}/\sqrt M$. For some $b_N\sim t_*$, the normalized residual $\|r_N(b_N+H_N s)\|/P_N$ converges in distribution on compact intervals to $(1+G^2e^{2s})^{-1}$, $G\sim\mathcal N(0,1)$. The joint delay law \eqref{common} holds with the corresponding projected mass fluctuation and the time ratio tends in probability to $\min(1,z^p)$ for every fixed $z>0$. Under the boundedness assumptions of Theorem~\ref{upper}, $B_N\sim E_{N,q}\sim P_N$.
\end{appthm}

\subsection{Proof}
\pdfbookmark[1]{\thesubsection. Proof}{outline.\thesubsection}
\paragraph{Eliminating visible displacements.}
Use $\omega=u^\top Bx$, $e=Pr$ in $n^\perp$ and $m=n^\top r$. Keep $B$ fixed in $\omega$. The coordinate change $x\mapsto(\omega,e)$ is regular by the rank assumption. Lift the powers by $\dot\xi_j=\beta_j\xi_j\dot D/D$ with $D^{p-1}$ an independent variable. The extended field has one nonzero linear block $\dot e=-TBT^\top e$ on $n^\perp$, strictly stable since $T$ has rank $M-1$. Indeed $TBu=0$, and motion of the first group has zero differential. Take a local $C^6$ center graph $e=E(D,\xi,\omega,\pi)$ by \citet{carr}. With $h=e-E$, subtraction gives $\dot h=-C(X)h$ with uniformly positive symmetric part in a small box. Here $X$ is the full state. Set $M_0=m|_{h=0}$. Since $(M_0)_D(0)=c>0$, the set $e=m=0$ is a graph in $D$ at $e=0$. It consists of equilibria, so contraction puts it on the center graph. Division in the $M_0$ coordinate gives $E=\chi M_0$, $\chi(0)=0$.

On this graph, removing the common factor $M_0$ gives
\[
 D'=-D^p\mathcal A,\quad \xi_j'=-\beta_j\xi_jD^{p-1}\mathcal A,\quad
 \omega'=\mathcal B=\sum_i b_i u_i F_i'(x_i)^\top(n+\chi),\qquad
 \mathcal A=-LF_0'{}^\top(n+\chi).
\]
Use $D^p=D\xi_{p-1}$, indexing this variable by its exponent. At zero, $\mathcal A=A$, $x_\omega=u$, $x_\pi[\pi]=z(\pi)$, and
\[
 (M_0)_{\omega\omega}=-\lambda,\qquad \mathcal B_\omega=\lambda,\qquad
 \mathcal B_\pi[\pi]=\mathcal J(\pi).
\]
The derivatives of $\chi$ drop out by $TBu=0$, and the second derivatives of $x$ drop out by $n^\top T=0$. The divided field has one positive eigenvalue $\lambda$ and all others zero. Its $C^4$ center graph $\omega=W(D,\xi,\pi)$ has $W_\pi=-\mathcal J/\lambda$ at zero.

At $D=\pi=\omega=0$ we have $E=0$ for each small $\xi$ by equilibrium. Choose $W(0,\xi,0)=0$ as follows. The subspace $D=\pi=\omega=0$ is invariant for the divided field even when the lifted powers drift independently. Cut off the nonlinear part in the original lifted coordinates. The reversed time-one map preserves the subspace. Subtracting the linear part of $W$ gives transverse multiplier $e^{-\lambda}$ and identity center block. The graph iteration of Appendix~\ref{steps} preserves the restriction from the zero graph because the base map on that subspace is invertible. Choosing the cutoff small at each required order gives the contraction and derivative bounds. Uniqueness of the fixed graph applied to its small time translates gives invariance for the field.

\paragraph{The mass fluctuation.}
Put $v=\omega-W$. In physical coordinates, factoring the divided transverse field by $v$ yields
\begin{align*}
 \dot D&=-D^p(\mathcal A M_0+O(|h|)),\qquad
 \dot v=\Lambda M_0v+J_h h,\qquad \Lambda(0)=\lambda,\quad J_h(0)=0,\\
 M_0&=cD-\lambda v^2/2+O\big((D+|\xi|)(D+v^2)+D|v|+|v|^3+|\pi|\big).
\end{align*}
At $D=v=\pi=0$, $M_0$ and its $v$ derivative vanish for every small independent $\xi$. Taylor expansion at fixed $\xi$ gives the display and $(M_0)_v=O(D+|v|+|\pi|)$, $(M_0)_\xi=O(D+v^2+|\pi|)$. Add $\int_0^\infty e^{-Q}J_h h\,\mathrm dt$ to $v(0)$ with $\dot Q=\Lambda M_0$, $Q(0)=0$, using the cutoff of Appendix~\ref{surface}. This defines a $C^1$ amplitude $\mathfrak a$ with differential $\dd v$. Indeed the derivative of the stable variable is bounded by $C(1+t)e^{-(c_f-\epsilon)t}$ by variation of constants, where $c_f$ is its contraction rate and the full derivative grows at most as $e^{\epsilon t}$. This also gives the exponential tail in \eqref{ampfactor}.

At the limiting point the derivative in physical direction $u$ is one and the mass derivative at fixed locations is $\mathcal J/\lambda$. Both remain nonzero nearby. The implicit function theorem selects a graph at small positive $D(0)$ with $|h(0)|<\epsilon_0D(0)$ containing the curve $h=v=0$. At limiting group proportions $h,v$ decay exponentially, and $D\sim(pAct)^{-1/p}$. To continue, while $|v|+|h|\le C\epsilon_0D$ the derivative of $D^{-p}$ is between positive constants. This polynomial lower bound for $D$ improves the restriction by exponential decay. The multinomial CLT on the mass simplex gives $\sqrt N\mathfrak a_N/\varsigma\Rightarrow G$, $\varsigma>0$, and Taylor expansion permits replacement by the normalized linear mass variation.

\paragraph{Comparison at the transition.}
Write $Q_0$ for the reference integral and define $b_N$ by the late crossing
\[
 F(b_N)=1,\qquad F(t)=\sqrt{\lambda/(2cd)}\,\varsigma N^{-1/2}e^{Q_0(t)} .
\]
Since $Q_0\sim\lambda D_0^{-\nu}/(\nu A)$, $b_N\sim t_*$ and $F(b_N+H_Ns)\to e^s$ uniformly on compact sets. Truncate $\sqrt N(|\pi|+|\mathfrak a_N|)$ at a large constant. Through $t_b=\epsilon_b\log N$ the sampled and limiting paths differ by $O(N^{-1/4})$ by Lipschitz stability. Put $R=D^{-\nu}-D_0^{-\nu}$. From $t_b$ to $t_a=t_*/2$ bootstrap $|R|+|Q-Q_0|\le1$. Then $D\asymp D_0$ and $v$ is polynomially small since $Q_0(t_a)\sim 2^{-\nu/p}\log(N)/2$. Subtraction gives
\[
 |\dot R|+|\dot Q-\dot Q_0|
 \le C\big(D_0^p|R|+D_0|v|+v^2+|\pi|+e^{-c_f t}\big).
\]
The $D$ derivatives of $\mathcal A M_0,\Lambda M_0$ on the physical surface at $v=\pi=0$ are bounded since $(M_0)_\xi,M_0=O(D)$ there. The integral of $D_0^p$ is $O(\log\log N)$ so Gronwall improves both errors to negative powers of $N$.

From $t_a$ to $b_N-L'H_N$ the same bootstrap gives $|v|\le C\sqrt d F$ up to an exponentially small term. On this interval $D_0\asymp d$, $\int_{t_a}^t F^j\le C_j F(t)^j/d$ for fixed $j>0$, and $\int_{t_a}^{b_N}D_0^p=O(1)$. Thus $|R|+|Q-Q_0|\le o(1)+C(\sqrt d F+F^2)$, closing the argument for large $L'$. The scaled coordinate $U=\sqrt{\lambda/(2cd)}\,v$ at $s=-L'$ is $e^{-L'}\sqrt N\mathfrak a_N/\varsigma+O(e^{-3L'})+o(1)$. At bounded $s$, $D/d\to1$ since $\dot D=O(d^{p+1})$. Then $r/(cd)=n(1-U^2)+o(1)$ and $dU/ds=U(1-U^2)+o(1)$. The limiting flow has derivative at most $e^{s+L'}$ in the incoming value. Continuous dependence on each fixed interval and then $L'\to\infty$ remove the incoming error. The strict crossing and tail arguments following \eqref{jmatch} give the claimed time and peak laws, using Theorem~\ref{upper} with loss exponent $2/p$ for uniform integrability.\hfill$\square$

\subsection{A smooth example with three inputs}\label{three}
\pdfbookmark[1]{\thesubsection. A smooth example with three inputs}{outline.\thesubsection}
Take equal masses and inputs $1,2,3$. Near the four parameter centers $1,5,25,125$ prescribe
\[
 F_0=(0,0,-D),\quad D=(w-1)^4,\qquad
 F_1=(1+x_1,0,x_1^2/2),\quad F_2=(0,x_2,0),\quad F_3=(x_3,x_3,0).
\]
The $x_i$ are offsets from the last three centers. The twelve scalar arguments are distinct at these centers, so one bounded smooth scalar activation suffices, using disjoint cutoff intervals. Use $w>1$ in group zero. Here $y=(1/4,0,0)$, $p=3/2$, $L=16$, $n=(0,0,1)$, $c=1/4$, $u=2(1,1,-1)/\sqrt3$ and $\lambda=1/3$. A mass transfer $\delta$ from group zero to one gives $z_1=-8\delta/3$ in \eqref{mix}. The seed derivative is nonzero. The leading time is of order $\log^3 N$ and the delay of order $\log^2 N$.

For tanh use $D=1-x_A$ and $X=\ell w$ at the other locations. Then $p=2$, $L(D)=(2-D)^2$, $n=(s,-1)/\sqrt{1+s^2}$ and $c=as/\sqrt{1+s^2}$. The finite slopes agree and their projected curvatures are $\pm\lambda_*/\sqrt{1+s^2}$. The weighted null vector gives $\lambda=\lambda_0/\sqrt{1+s^2}$. A transfer between the finite atoms has nonzero tangential projection and satisfies \eqref{mix}. These constants recover $d_N,P_N,H_N$ in Sections~\ref{standard} and~\ref{stopsection}.

%% file: robustness.tex
\section{Flow, perturbations and a tanh comparison}\label{approbust}
\pdfbookmark[0]{\thesection. Flow, perturbations and a tanh comparison}{outline.\thesection}

\subsection{A fixed spread removes the atomic instability}\label{spreadproof}
\pdfbookmark[1]{\thesubsection. A fixed spread removes the atomic instability}{outline.\thesubsection}
Keep the active exponential patch $D=D_0e^{-x}$ and the $\sC$ law in the atomic $\unstlaw$ example. Let the initial $\sB$ coordinate have a symmetric law of variance $\sigma_0^2>0$ and support in $[-C\sigma_0,C\sigma_0]$, small enough that $aD_0>b_0\sigma_0^2/2$. Use buffers large enough for the specified bounded support ratio. The infinite-width limit has zero second residual and centered $\sB$ coordinates. Write $m$ for their conditional mean and $V$ for the conditional variance. At arbitrary empirical masses and moments the updates on the patches are
\begin{align*}
 r&=z-B(m^2+V)/2,\quad s=Lv-Bm,\qquad m^+=m+\eta(rm+s),\\
 v^+&=v-\eta s,\qquad V^+=(1+\eta r)^2V,\qquad z^+=z\exp(-\eta z r/A).
\end{align*}
The variables close because every $\sB$ particle experiences the same affine map. The limiting variance starts at $\sigma_0^2$, increases, and remains bounded by $2z/b_0$. Indeed, for $r\ge0$,
\[
 0\le (1-C\eta)r\le r^+\le (1-\eta b_0\sigma_0^2)r
\]
at small step, using $z-z^+\le C\eta r$ and expanding $V^+$. The integral version is immediate. The limiting path therefore has finite length and converges to an interpolating state. The two-output Gram matrix of particle gradients at the limit is diagonal with entries $z^2/a+b_0 V$ and $b_0+l$, both strictly positive. This produces a genuinely different infinite-width training loss tail.

For clarity, the uniform bias conclusion requires a bound on nonlinear derivatives even along directions tangent to the zero-loss set. Parameterize the initial state by masses and the empirical sums of the initial $\sB$ coordinates, their squares, and the $\sC$ coordinates, all divided by $N$. On a neighborhood of the limiting values the conditional moments are analytic functions of these inputs. The above finite-dimensional step has an analytic continuation there. If $F=(r,s)$, a direct expansion of the step gives
\[
 F^+=\left[I-\eta
 \begin{pmatrix}z^2/A+B(m^2+V)&Bm\\Bm&B+L\end{pmatrix}
 \right] F + O(\eta^2\|F\|_2^2).
\]
The identity is analytic also for complex arguments. At the limit the leading matrix is strictly contractive for sufficiently small fixed $\eta$. On a small complex neighborhood it follows that $\|F^+\|_2\le(1-c_*\eta)\|F\|_2$ and the state moves by at most $C\eta\|F\|_2$. Start sufficiently late and shrink the initial complex neighborhood so the geometric tail of these motions is smaller than the remaining buffer. The finite preceding segment is continuous, so a single initial polydisc works for all times. The accumulated product of $(1+\eta r)$ and the translations stay close to the limiting values there by the same summability and finite-time continuity, keeping every real particle in its patch. In flow use $\dot F=-G F$ with $G$ the displayed Gram matrix, whose Hermitian part stays positive on the complex neighborhood. Cauchy's estimate gives a uniform second-derivative bound on a smaller polydisc. Taylor's formula, centering of the raw empirical averages, second moments $O(1/N)$, and exponentially small tails now give $\sup_t\|\Delta_N(t)\|\le C_{\sigma_0}/N$ and $L^q$ path discrepancy $O_{q,\sigma_0}(N^{-1/2})$. The constants need not stay bounded as the spread tends to zero.

\subsection{A natural activation at the same loss exponent}\label{tanhproof}
\pdfbookmark[1]{\thesubsection. A natural activation at the same loss exponent}{outline.\thesubsection}
Consider the one-input gradient flow with $u=y=1$ and $\phi(w)=\tanh w$. Let the initial law $\rho$ have support in $[-R_0,R_0]$. Introduce the clock $S$ with $\dot S=1-f$ and let $\partial_S X=1-\tanh^2X$, $X(0,w)=w$. With $H(S,w)=1-\tanh X(S,w)$ and $F_\mu(S)=\int H(S,w)\mu(\mathrm{d}w)$, the actual clock solves $\dot S_\mu=F_\mu(S_\mu)$, $S_\mu(0)=0$. We have
\[
 \partial_S H=-H^2(2-H)^2,\qquad
 H\asymp(1+S)^{-1},\qquad
 |\partial_S^j H|\le C(1+S)^{-1-j}\quad (j=1,2).
\]
All bounds are uniform on the initial compact interval since $2-H$ stays bounded away from zero. Moreover $H\sim1/(4S)$ uniformly by differentiating its reciprocal. Thus $S_\mu\sim\sqrt{t/2}$ and $L(t)\sim1/(16t)$.

Let $D_N^*=\sup_x|(\rho_N^0-\rho)((-\infty,x])|$, $\Delta=\rho_N^0-\rho$, $\mu=\rho+\lambda\Delta$, $0\le\lambda\le1$. As a function of $w$, $H$ is decreasing. Its first $S$ derivative is a polynomial of $H$ with derivative $O(H)$. Integration by parts therefore gives $|\partial_S^j F_\Delta|\le C D_N^*(1+S)^{-1-j}$ for $j=0,1$. Differentiate the clock with respect to $\lambda$. The variations $U,V$ start at zero and satisfy
\[
 \dot U=F_\mu' U+F_\Delta,\qquad
 \dot V=F_\mu' V+F_\mu'' U^2+2F_\Delta' U .
\]
Since $F_\mu'\le0$ and $\dot S_\mu\asymp(1+S_\mu)^{-1}$, integration gives $|U|\le C D_N^*(1+S_\mu)$ and $|V|\le C(D_N^*)^2(1+S_\mu)$. Differentiating $1-F_\mu(S_\mu)$ now bounds the first and second variations by $C(D_N^*)^j(1+t)^{-1/2}$ for $j=1,2$. The first variation at zero is centered, and $\|D_N^*\|_{L^q}=O_q(N^{-1/2})$ by \citet{massart}. Thus $\sup_t(1+t)^{1/2}|\Delta_N(t)|=O(N^{-1})$ and the analogous $L^q$ bound on the weighted path supremum is $O_q(N^{-1/2})$. The second input in Theorem~\ref{natural} allows particles of opposite signs to separate along a direction absent in this scalar clock.

%% file: computation.tex
\section{Numerical protocol and checks}\label{appnumerics}
\pdfbookmark[0]{\thesection. Numerical protocol and checks}{outline.\thesection}

\subsection{Matched-pair and atomic tanh sweeps}\label{experiments}
\begin{figure}[htbp]
\centering
\includegraphics[width=.99\textwidth]{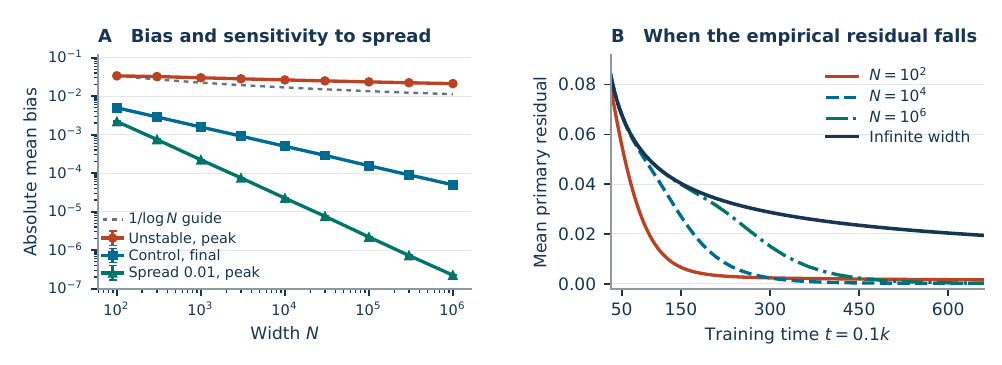}
\caption{\textbf{Identical infinite-width predictions, different biases.} A shows absolute first-coordinate bias at $c=1$ (Appendix~\ref{experiments}). For $\unstlaw$ and its spread perturbation we report the maximum over a common time grid. For $\ctrllaw$ we show the terminal bias, a lower bound on its uniform bias. The dotted line is a scale guide anchored at the first width. Error bars show twice the pointwise Monte Carlo standard error and are mostly smaller than symbols. B shows that the empirical $\unstlaw$ residual drops earlier at smaller widths. The common limiting trajectory in B belongs to the unperturbed pair.}
\label{fig:widths}
\end{figure}

\pdfbookmark[1]{\thesubsection. Matched-pair and atomic tanh sweeps}{outline.\thesubsection}
\paragraph{The matched pair.}
Panels A and B in Figure~\ref{fig:first} and both panels of Figure~\ref{fig:widths} test the atomic pair. Figure~\ref{fig:widths} adds a fixed spread. Use $D(x)=0.5e^{-x}$, $(a,b_0,l)=(1/2,1/4,1/4)$, $q_0=1/4$, $\eta=0.1$, and widths from $100$ to $10^6$. For the spread case start each $\sB$ particle independently at $+0.01$ or $-0.01$ with equal probability. Each bias is measured against its own infinite-width limit. The two signs in the conditional law make the empirical variance random.

We draw 16,384 independent configurations per width. Particles sharing a location move together, so tracking their counts and locations implements the finite network exactly on the assigned patches. The conditional mean and variance of $\sB$ also close exactly. We average signed differences before taking the absolute value and subtract a centered first-order control variate. We give the sampling protocol and a direct particle check below.

\begin{center}
\small
\begin{tabular}{@{}rrrr@{}}
\toprule
$N$ & $\ctrllaw$ terminal & $\unstlaw$ peak & Spread peak\\
\midrule
$10^2$ & $5.01\!\times\!10^{-3}$ & $0.03382$ & $2.20\!\times\!10^{-3}$\\
$10^3$ & $1.58\!\times\!10^{-3}$ & $0.03016$ & $2.22\!\times\!10^{-4}$\\
$10^4$ & $5.01\!\times\!10^{-4}$ & $0.02648$ & $2.25\!\times\!10^{-5}$\\
$10^5$ & $1.56\!\times\!10^{-4}$ & $0.02355$ & $2.20\!\times\!10^{-6}$\\
$10^6$ & $5.00\!\times\!10^{-5}$ & $0.02125$ & $2.25\!\times\!10^{-7}$\\
\bottomrule
\end{tabular}
\end{center}
Across four decades of width, the $\unstlaw$ peak falls by a factor of about $1.6$ and moves from $t=143$ to $t=469$. The spread peak stays near $t=28$, with $N$ times that peak near $0.22$. The terminal control bias follows its predicted $N^{-1/2}$ scale. The slow curve has substantial finite-width corrections relative to the $1/\log N$ guide. These finite computations illustrate the separation. The rates follow from the proofs.

\paragraph{Standard tanh.}
Theorem~\ref{natural} predicts a leading constant without a fit. In the local time units of Section~\ref{standard}, the peak should occur near $13.786\log^2 N$ and have size $0.03367/\log N$. A numerical test has a specific difficulty. Rounding the initial weights can eventually send the infinite-width limit itself away from the tuned path. We solve a finite boundary problem for the infinite-width limit, take an interior point as the common initialization and integrate the infinite-width limit and the sample forward from those same three locations. Appendix~\ref{tancomp} specifies the procedure and sensitivity checks.

\begin{figure}[htbp]
\centering
\includegraphics[width=.985\textwidth]{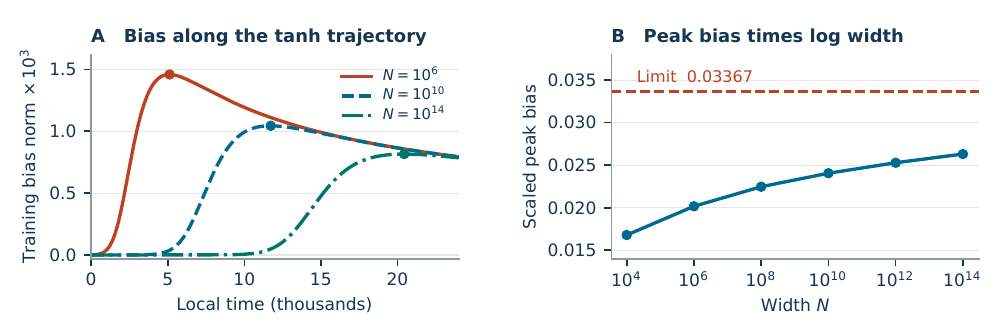}
\caption{\textbf{A finite-horizon test of standard tanh.} A shows the norm of the mean prediction error, with a dot at the largest observed value for each width. B compares the scaled peaks to the asymptotic constant in Theorem~\ref{natural}. The initial locations approximate a tuned orbit using a finite boundary condition. Bars show twice the pointwise standard error in the estimated bias direction. The remaining gap to the limit is larger than the sampling errors.}
\label{fig:tanh}
\end{figure}

For each of six widths we sample 2,048 sets of multinomial counts. Three evolving locations suffice for any width. Figure~\ref{fig:tanh} shows the peak moving later as the width grows. Between $10^4$ and $10^{14}$ the product of the grid peak and $\log N$ rises from $0.01679$ to $0.02631$, and the peak time divided by $\log^2 N$ falls from $31.12$ to $19.67$. Even the last scaled peak is about $22\%$ below the asymptotic constant. A finite-horizon computation cannot identify the exact invariant graph.

\paragraph{Observed quantity.}
Panels A and B in Figure~\ref{fig:first} and both panels of Figure~\ref{fig:widths} use the first coordinate. For Figure~\ref{fig:first}A subtract the signed prediction bias from the limiting residual at each step. We mark the grid peak of the unstable bias at step $4{,}691$ and compare all three curves there. Reflection eliminates the second mean, so division by $\sqrt2$ converts the absolute first-coordinate bias to RMS. For the two unstable cases, maximize the absolute estimated mean over the grid. The control's terminal value gives a lower bound on its peak.

\paragraph{Cancellation in Figure~\ref{fig:first}C.}
The diagram isolates the displacement in \eqref{minimodel} at $r_2=0$. The translated coordinate of $\sB$ is $y_B=x$, and the mean of $x_C$ in $\sC$ is $-\hat b x/\hat l$. This denotes a direction in the space of group means. Individual particles in $\sC$ need not start at zero. In the simulation $r_2$ evolves by \eqref{Ws}.

\paragraph{Sampling and recurrence.}
At width $N$, use a NumPy default generator seeded with $24000+N$ to draw 16,384 independent multinomial count vectors with probabilities $(1/2,1/8,1/8,1/8,1/8)$. Their fractions are $(A,B_+,B_-,L_+,L_-)$. Put $B=B_++B_-$, $L=L_++L_-$ and $\delta=q_0(L_--L_+)$. For $\unstlaw$ use the equations in Appendix~\ref{spreadproof} with
\[
 z_0=A/2,\qquad v_0=\delta/L,\qquad
 m_0=\sigma_0(B_+-B_-)/B,\qquad V_0=\sigma_0^2-m_0^2 .
\]
Use $\sigma_0=0$ or $0.01$. The same equations with limiting group proportions and zero conditional mean supply the corresponding references. For $\ctrllaw$ take the same $z_0$, use $r=z-\delta$ and replace each signed residual observation by its average at both $\pm\delta$. The $\ctrllaw$ terminal estimator averages $|\delta|/2$. For the stated seeds the required mass denominators were positive and the shifts were within the reachable range. The script checks the conditions and stops if they fail. One may take the exponential patch through $D=1$ and the other patches with fixed large buffers. On exceptional samples outside the construction, bounded continuations affect the asymptotic estimates by exponentially small terms. The numerical routine evaluates the indicated recurrences and does not model excursions into a cutoff. The leading-order assertions concern the analytically constructed networks, including the cutoffs.

We use steps $0$ and the 151 geometrically spaced grid points from $1$ through $12000$, rounded to the nearest integer and deduplicated to give 123 observations including zero. The local step is $0.1$. The two unstable maxima are interior to the grid at every width. The table in Appendix~\ref{experiments} reports five of the nine widths. Full signed means and standard errors are in \texttt{paths.csv}, and the locations of the extrema are in \texttt{summary.csv}.

\paragraph{Control variates.}
For each empirical observation of $d_k-r_k$, where $d_k$ denotes its own reference residual in this paragraph, we add
\[
  \partial_A d_k(A-a)+\partial_B d_k(B-b_0).
\]
The derivatives refer to the deterministic symmetric recurrence with initial deficit $A/2$ and conditional spread $\sigma_0$. This removes first-order mass fluctuations without changing the expectation. In particular at zero spread the $B$ derivative is zero. Holding one draw fixed while reflecting signs for $\ctrllaw$ does not double the replication count. Standard errors are the sample standard deviation of these adjusted observations divided by $\sqrt{16384}$. Errors at a selected maximum are pointwise, with no multiple-comparison or discretization correction. No extrapolated numerical exponent enters a proof.

\paragraph{Independent implementation of updates.}
The supplied \texttt{direct.py} advances arrays of the individual local coordinates with the gradient field, separately from the count recurrence. It checks 18 configurations (three widths, two seeds, three laws) at nine checkpoints through 12,000 steps. The maximum absolute discrepancy over the two residuals is below $6\cdot10^{-16}$ and that of the tracked conditional states is below $1.1\cdot10^{-14}$ in the recorded run. This checks arithmetic and scaling on these inputs. It does not certify the limit theorems.

\subsection{Standard tanh with three sampled groups}\label{tancomp}
\pdfbookmark[1]{\thesubsection. Standard tanh with three sampled groups}{outline.\thesubsection}
The computation uses Theorem~\ref{natural} in local time. The three masses at infinite width are $(1/4,1/4,1/2)$. Write $x_i=\tanh(\ell w_i)$ as in Section~\ref{standard}. To approximate an orbit with small growing component, solve the limiting field \eqref{tanflow} on $[0,T_b]$ subject to
\[
 x_A(0)=0.96,\qquad r_1(0)+s r_2(0)=0,\qquad x_B(T_b)+x_C(T_b)=0.
\]
We set $T_b=80{,}000$. The end condition fixes equality of the two finite slopes there. The near-identity of slopes is only a terminal boundary condition in this calculation. We use \texttt{scipy.integrate.solve\_bvp} with tolerance $2\cdot10^{-10}$ in the variable $\xi_b=\sqrt{25^2+8s c_0t}$, starting with 500 uniform mesh points and trial locations
\[
 (1-1/\xi_b,\; 1/2-1/((1+s^2)\xi_b),\; -1/2+1/((1+s^2)\xi_b)).
\]
Select time $512$ to let the initial fast transient decay and reset time to zero there. The resulting physical weights, for identification only, are approximately $(3.300339578,\,0.842552816,\,-0.839313314)$. The code always computes the unrounded coordinates. Changing the end time to $160{,}000$ and tightening the tolerance to $10^{-10}$ changes the initial $x$ coordinates by less than $1.2\cdot10^{-12}$ and the solution on the measurement grid by less than $9\cdot10^{-12}$ in maximum norm. These are sensitivity measurements for a finite boundary problem. No claim that a floating point triple lies on the exact infinite-time graph is required.

For $j=4,6,8,10,12,14$ set $N=10^j$. Draw $2{,}048$ multinomial count vectors with NumPy default generator seed $716+j$ and divide by $N$. Each count vector specifies the entire empirical measure. The only compression is exchangeability of particles at identical locations. Integrate the three-coordinate ODE in double precision by classical fourth-order Runge--Kutta with local step $0.5$ on $[0,24000]$, recording every $40$ time units including zero. Include an additional trajectory with exact limiting group proportions, using the same initial coordinates. The largest grid difference of its $x$ coordinates from the boundary solution was $4.77\cdot10^{-7}$. Changing the integration step from $1$ to $0.5$ changed the estimated bias norms by at most $3.65\cdot10^{-8}$ across the six widths and all grid times.

At each time form the vector mean of the prediction differences, then take its training norm. The standard error projects the individual differences onto the Euclidean unit vector in the observed mean direction and divides the sample standard deviation by $\sqrt{2\cdot2048}$. It is a pointwise linear approximation, with no adjustment for selecting the peak. The files \texttt{tanh.csv} and \texttt{tanh\_paths.csv} give the peak summaries and signed means. The separate script \texttt{tanh\_check.py} uses rational arithmetic to transform the original Jacobian, project the quadratic response and compute the derivative in \eqref{transverse}. It gives
\[
 s=24/25,\quad c_0=150/1201,\quad
 c_2=495/38432,\quad \lambda_0=66/125,\quad
 W_{p_2}(0,0)=202880/10809.
\]
The limiting coefficient in \eqref{tananswer} is $33\sqrt{2402}/48040$ and the local time coefficient in \eqref{tanpeak} is $30025/2178$. In the original units the latter is multiplied by $2/\ell^2=5$.

\subsection{Computing individual training times}\label{hitcomp}
\pdfbookmark[1]{\thesubsection. Computing individual training times}{outline.\thesubsection}
The timing comparison in Section~\ref{stopsection} uses the normalized example of Section~\ref{standard}. We reuse the boundary conditions above with $T_b=160{,}000$ and tolerance $10^{-10}$ and select its interior point at $512$. For each $j=6,8,10,12,14$ the $2{,}048$ count vectors use the same seeds as the preceding experiment. We find the first crossing for each realization separately. The sample solver records every $20$ time units with RK4 step $0.5$. The five horizons in order are $20{,}000$, $32{,}000$, $48{,}000$, $60{,}000$ and $72{,}000$. The code checks that all residual paths decrease up to roundoff and all paths cross the smallest level. Interpolate linearly between adjacent recorded norms, using $z=.45,.50,\ldots,1.20$. The infinite-width time is a bracketed root on the boundary solution after the restart. Thus the denominator uses the stable numerical representation of the selected trajectory. A forward solution from rounded weights can drift away at late times.

\begin{center}
\begin{tabular}{@{}rrrrrrr@{}}
\toprule
$N$ & $P_N/2$ & Limit time & Median time & 10th percentile & Median ratio & 90th percentile\\
\midrule
$10^6$ & .0012184 & 9574 & 2689 & .213 & .281 & .421\\
$10^8$ & .0009138 & 17853 & 4962 & .232 & .278 & .376\\
$10^{10}$ & .0007311 & 28469 & 7735 & .235 & .272 & .346\\
$10^{12}$ & .0006092 & 41424 & 10992 & .236 & .265 & .327\\
$10^{14}$ & .0005222 & 56717 & 14849 & .237 & .262 & .313\\
\bottomrule
\end{tabular}
\end{center}
The last three columns are quantiles of individual time ratios. Across all 80 width and tolerance pairs, repeating the boundary calculation at $240{,}000$ with tolerance $5\cdot10^{-11}$ changes the infinite-width times by less than $1.3\cdot10^{-10}$ in relative terms. Changing the empirical step from $0.5$ to $1$ with the same observation grid changes median ratios by less than $3.4\cdot10^{-6}$. These checks do not bound interpolation error. The files \texttt{individual\_hits.csv} and \texttt{hitting.csv} give individual times and summaries.

\paragraph{Why we report quantiles.}
For the normalized tanh instance, all draws can land in group $\sC$, with probability $2^{-N}$. They then remain identical, so the prediction lies on $(x,2x/(1+x^2))$. For $x\ge0$ its second coordinate is at least its first, putting it at RMS distance at least $(1/8-1/20)/2=3/80$ from $y$. For $x<0$ the first coordinate alone gives a larger bound. Thus $\E T_N(\epsilon)=\infty$ for $\epsilon<3/80$ even though the typical run fits early.

\paragraph{Holding the absolute tolerance fixed.}
The grid contains the same absolute tolerance $\epsilon\simeq0.001096587$ for all five widths, at $z=.45,.60,.75,.90,1.05$ respectively. Against the common infinite-width time $12{,}074.11$, the five median ratios are $.231,.392,.579,.782,.959$. This explains why the shrinking tolerance in Corollary~\ref{stopping} matters.

\paragraph{Which infinite-width time is being measured?}
A terminal boundary condition and an initial triple rounded to machine precision define different numerical problems. At $N=10^{14}$ and $z=.5$ the boundary estimate is $56{,}716.61$. Starting instead at the exact binary64 restart from the first calculation and advancing the infinite-width limit in quadruple precision, RK4 steps $.5,.25,.125$ give $48{,}801.72$, $48{,}801.76$, $48{,}801.77$. The longer boundary calculation yields a slightly different rounded start and a forward time of $47{,}063.98$ at step $.125$. The two empirical medians differ by less than $.0002$ local time units. The ratio $.262$ in the table becomes $.304$ or $.316$ against these forward solutions. At $N=10^6$ both forward times and the boundary reference agree at $9{,}574.24$. The boundary calculation approximates the ideal tuned infinite-width limit. Reproducing its late-time ratio by forward integration requires correspondingly precise initialization. Figure~\ref{fig:forecast}A uses the boundary reference. Panel C needs no infinite-width time in the denominator.

\begin{figure}[t]
\centering
\includegraphics[width=.985\textwidth]{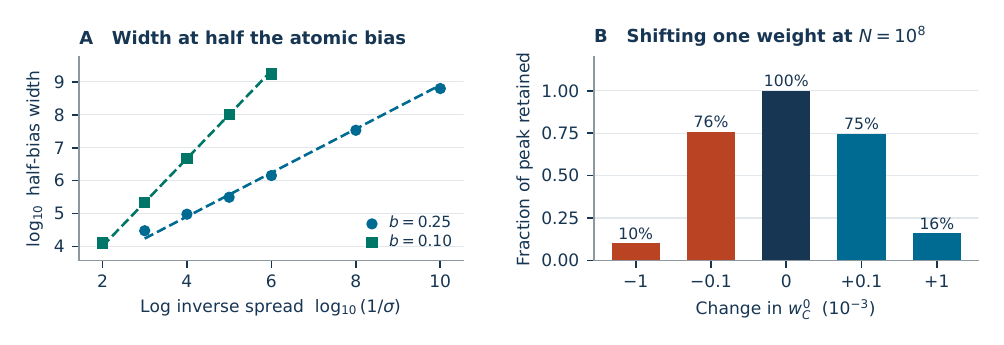}
\caption{\textbf{Spreading a group and shifting a group have different effects.} A shows numerical half-bias widths for two choices of masses. Dashed lines have slopes $2/\varrho$ and pass through each set's centroid. Points use a discrete quadrature approximation and finite-time maxima. B shows the fraction of the original peak that remains when only the third starting weight is shifted. The infinite-width reference uses the same shift as the sample. See Appendix~\ref{senscomp}.}
\label{fig:sens}
\end{figure}

\subsection{Perturbation experiments}\label{senscomp}
\pdfbookmark[1]{\thesubsection. Perturbation experiments}{outline.\thesubsection}
For the right panel of Figure~\ref{fig:sens}, change $w_C^0$ by each specified amount in the preceding initial triple. At $N=10^8$ run the same count vectors in every condition. Integrate each reference forward with its own shifted location and exact masses. Use the peak protocol of Appendix~\ref{tancomp}, including its time grid. The unshifted peak is $0.00121965$. At $-0.001$ and $+0.001$ the respective peaks are $0.00012369$ and $0.00019777$, with pointwise standard errors $0.00000833$ and $0.00000964$. See \texttt{one\_weight.csv}.

For the left panel set $l=.5$, $b=.25$ or $.10$ and $a=.5-b$, and adjust the targets according to Section~\ref{standard}. The boundary problem uses $T_b=200{,}000$, initial $x_A=.96$ and restart time $400$. Convolve each physical weight with the bump proportional to $\exp[-1/(1-r^2)]$ on $|r|<1$ at scale $\sigma$. Approximate this law by eight Gaussian quadrature nodes per group, formed from a 400-node Legendre rule. Both the infinite-width limit and the sampled counts use these 24 weighted nodes. This is a discrete test of the predicted exponent. We use $400$ independent multinomial counts per width, shared across spreads, at $N$ nearest to $10^j$ with $j=2,2.5,\ldots,11$. Compute the largest norm of the signed mean prediction error on the integer time grid after $50$, with RK4 step one and horizon
\[
 \min\{30000,\max\{3000,2.2\,C(\log N)^2\}\},\qquad
 C=22\ (b=.25),\quad C=5\ (b=.10).
\]
Divide by the corresponding zero-spread peak, interpolate the first downward half crossing linearly in $\log_{10}N$, and regress the resulting log widths on $\log_{10}(1/\sigma)$ with an intercept. For $b=.25$ the inverse spreads have base-ten logarithms $3,4,5,6,8,10$. For $b=.10$ they are $2,3,4,5,6$. The observed slopes depend on the finite ranges. This diagnostic uses a finite mesh and finite horizons, whereas \eqref{halfwidth} concerns integer widths and unrestricted times. The raw peaks are in \texttt{window\_0.25.csv} and \texttt{window\_0.1.csv}. The interpolated widths are in \texttt{window\_summary.csv}.

\subsection{Two prescribed starting locations}\label{surfacecomp}
\pdfbookmark[1]{\thesubsection. Two prescribed starting locations}{outline.\thesubsection}
For the six entries below we solve the same ODE in the scaled time variable of Appendix~\ref{tancomp}. Set $x_A(0)=\tanh(\ell w_A^0)$ and $x_B(0)=\tanh(\ell w_B^0)$ to the specified values, and impose only $x_B(T_b)+x_C(T_b)=0$ at the other endpoint. In particular there is no initial constraint on $r_1+s r_2$ and no restart. Use $1/(1-x_A(0))$ in place of $25$ in the time transformation, 600 initial mesh points, and the same form of starting guess. Recover $w_C^0=\operatorname{arctanh}(x_C(0))/\ell$. The two runs use $(T_b,\mathrm{tol})=(80000,2\cdot10^{-10})$ and $(160000,10^{-10})$. All six absolute changes are below $6\cdot10^{-14}$. The initial values of $|r_1+s r_2|$ range from $0.000710$ to $0.004775$. The file \texttt{surface.csv} gives both solutions and these residual projections. Agreement of two finite boundary problems checks numerical stability at the chosen pairs. It does not determine the size of the rectangle in Theorem~\ref{natural}.
The table gives $w_C^0$ rounded after solving.
\begin{center}
\small
\begin{tabular}{@{}rrrr@{}}
\toprule
&\multicolumn{3}{c}{Prescribed $w_B^0$}\\
\cmidrule(l){2-4}
$w_A^0$ & $0.838$ & $0.843$ & $0.848$\\
\midrule
$3.25$ & $-0.840891$ & $-0.835789$ & $-0.830619$\\
$3.35$ & $-0.846791$ & $-0.841738$ & $-0.836619$\\
\bottomrule
\end{tabular}
\end{center}

\paragraph{Numerical sensitivity.}
At $N=10^8$ shifting $w_C^0$ by $-0.001$ leaves $10.1\%$ of the peak, and $+0.001$ leaves $16.2\%$. The half-bias slopes in Figure~\ref{fig:sens} are $0.629$ and $1.293$ against $2/3$ and $4/3$. These are finite-range checks on the exponent using eight quadrature nodes per group. The proof concerns the full density.

%% file: evidence.tex
\section{Predicting crossing times and the effect of smoothing}\label{evidence}
\pdfbookmark[0]{\thesection. Predicting crossing times and the effect of smoothing}{outline.\thesection}

\subsection{A forecast from the initial counts}\label{appforecast}
\pdfbookmark[1]{\thesubsection. A forecast from the initial counts}{outline.\thesubsection}
We give a way to compute the delay without constructing either invariant graph. Work in the normalized tanh flow and fix the three initial coordinates. Differentiate \eqref{xflow} at limiting group proportions with respect to $p=(p_1,p_2)$, which changes the masses to $(a+p_1,b+p_2,l-p_1-p_2)$. Write $J_i=\partial_p x_i$ for the resulting two-entry rows. Initially $J_i(0)=0$. For the velocity field $V(x,p)$ in \eqref{xflow} this is just the linear system $\dot J=V_x J+V_p$ along the infinite-width limit. Set
\[
 \Lambda(t)=J_B(t)/\alpha(x_B(t))-J_C(t)/\alpha(x_C(t)),\qquad
 S_{\rm lin}(t)=\sqrt{\Lambda(t)\Sigma\Lambda(t)^\top}.
\]
Thus $\Lambda$ is the mass derivative of $\omega$. Use the first unit crossing $\widehat b_N$ of the deterministic function
\[
 \widehat A_N(t)=\sqrt{c_2/(c_0d_N N)}\,S_{\rm lin}(t),\qquad
 \widehat G_N=\frac{\sqrt N\,\Lambda(\widehat b_N)(\widehat p-p_*)}{S_{\rm lin}(\widehat b_N)} .
\]
These require one infinite-width solution per geometry. Only the last expression needs the counts in a particular run.

\paragraph{Accuracy on the scale of the delay.}
For the exact tuned orbit, $\Lambda(t)=e^{Q_0(t)}(L_*+o(1))$. Indeed, differentiate the variation of constants formula of Appendix~\ref{surface} at zero amplitude. The derivative of the growing term is $e^{Q_0}L_*$, and the derivative of the remaining tail is exponentially small by the cutoff derivative bound there. The same holds for the derivative of $h$. To pass from $v$ to $\omega$ one must also differentiate $W(D,p)$. With $Y=\partial_p(D^{-1})$ on the reference orbit, \eqref{tanred} gives
\[
 |\dot Y|\le C D_0^2|Y|+C(1+D_0 e^{Q_0}).
\]
Here $M_v=O(D_0)$ by its zero value at the limiting configuration and the exponential decay of the reference $v$. Since $Q_0'\asymp D_0$, comparison with a large multiple of $e^{Q_0}$ yields $Y=O(e^{Q_0})$. The total mass derivative of $W$ is $O(1+D_0^2e^{Q_0})=o(e^{Q_0})$, proving the claim.

It follows that $\widehat A_N/A_N\to1$ at late times, uniformly in $N$. On bounded intervals $\widehat A_N=O(\sqrt{\log N/N})$. For fixed $\delta>0$, $A_N$ increases at late times and $A_N(b_N\pm\delta H_N)\to e^{\pm\delta}$. Bracketing gives $\widehat b_N-b_N=o(H_N)$. Also $\widehat G_N-G_N=o_{\Prob}(1)$ by tightness of the scaled mass fluctuation. Truncating away from $G_N=0$ as in Appendix~\ref{fine} therefore gives the forecast
\[
 T_N(P_N/2)=\widehat b_N-H_N\log|\widehat G_N|+o_{\Prob}(H_N).
\]
Similarly $\widehat\sigma_c=\nu^{-1}\sqrt{c_0d_N/k}\exp(-K_0(\widehat b_N))$ satisfies $\widehat\sigma_c/\sigma_c\to1$, since $K_0'=O(1/H_N)$ throughout this window. These asymptotic comparisons refer to the exact reference orbit.

\paragraph{A separate set of initializations.}
We explored the formula at the five widths in Appendix~\ref{hitcomp}, then generated $4{,}096$ new multinomial draws at $N=10^7$ with NumPy seed $684103$. We computed and stored all forecasts before integrating the sample paths. No coefficient was estimated from the crossing times. We solved for $J$ using DOP853 with relative and absolute tolerances $2\cdot10^{-10}$ and $10^{-12}$, maximum step $10$, and the limiting trajectory from the boundary problem of Appendix~\ref{hitcomp}. We obtained
\[
 \widehat b_N=3547.834,\quad H_N=888.789,\quad
 P_N=0.002088737,\quad
 \Lambda(\widehat b_N)/S_{\rm lin}(\widehat b_N)=(-2.20869,-1.73475).
\]
All the projected fluctuations were nonzero. For the samples we used RK4 step $.5$ and interpolated between adjacent norms. Halving the step and changing the reference to the longer boundary calculation of Appendix~\ref{hitcomp} changed the first $128$ crossing times by at most $0.000335$ local units. For the errors $|\widehat T_i-T_i|/T_i$, the median and 90th percentile were $2.61\%$ and $7.48\%$. Assigning all runs the observed median gave $14.10\%$ and $33.96\%$. The corresponding values using the median estimate from the limit $\widehat b_N-H_N\log\Phi_{\rm G}^{-1}(.75)$ were $14.93\%$ and $35.47\%$, where $\Phi_{\rm G}$ is the standard normal CDF. Figure~\ref{fig:forecast}B shows all runs.

\subsection{Subtracting two times on each path}\label{pairdata}
\pdfbookmark[1]{\thesubsection. Subtracting two times on each path}{outline.\thesubsection}
Write $A_i=T_i(.50P_N)$, $B_i=T_i(.75P_N)$ and $W$ for the empirical 90th percentile minus the 10th. Compare $W_{\rm in}=W(\{A_i-B_i\}_i)$ with $W_{\rm cross}=W(\{A_i-B_j\}_{i\ne j})$. Theorem~\ref{delay} gives $(A_i-B_i)/H_N\to(\log3)/2$ in probability. For distinct runs the limit in law acquires the term $\log|G'|-\log|G|$ with independent standard normals $G,G'$. All ordered pairs remove dependence on row order. The pairs reuse draws, so their number does not give the sample size.

\begin{center}
\small
\begin{tabular}{@{}rrrrr@{}}
\toprule
 & \multicolumn{2}{c}{Median gap$/H_N$} & \multicolumn{2}{c}{Flow dispersion$/H_N$}\\
\cmidrule(lr){2-3}\cmidrule(l){4-5}
$N$ & Flow & GD & $W_{\rm in}$ & $W_{\rm cross}$\\
\midrule
$10^6$    & .706 & .700 & .809 & 3.212\\
$10^8$    & .618 & .619 & .492 & 3.308\\
$10^{10}$ & .578 & .580 & .375 & 3.397\\
$10^{12}$ & .560 & .559 & .301 & 3.399\\
$10^{14}$ & .546 & .540 & .250 & 3.305\\
\bottomrule
\end{tabular}
\end{center}
Flow uses all $2{,}048$ draws per width in Appendix~\ref{hitcomp}. For GD we took the first $512$ at each width and iterated the exact map of Appendix~\ref{steps} at local step $1/4$ in extended precision. We retained $x_A^0,x_B^0$ from the flow restart and chose $x_C^0$ by bisection within $10^{-4}$ of its flow value to impose $x_B+x_C=0$ at local time $105{,}000$. We obtained $x_C^0\simeq-0.486013919643486754$ at both $80{,}000$ and $105{,}000$. We recorded the first step meeting each threshold. This calculation tests a fixed step with its own numerical tuning.

\begin{figure}[t]
\centering
\includegraphics[width=.995\textwidth]{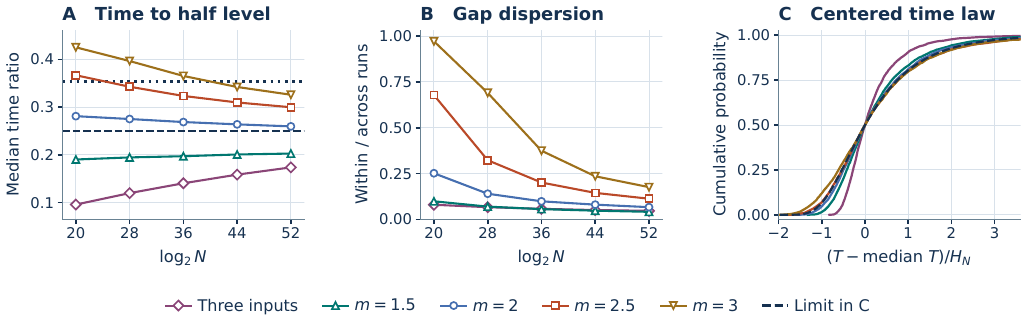}
\caption{\textbf{The common delay is visible before the leading time ratio is accurate.}
A shows the median half-level time relative to the infinite-width limit. The limits are $1/4$ for tanh (dashed) and $2^{-3/2}$ for three inputs (dotted). B shows $W_{\rm in}/W_{\rm cross}$. C compares the median-centered half-level times at $2^{52}$ with the CDF $2\Phi_{\rm G}(-\Phi_{\rm G}^{-1}(.75)e^{-u})$ from Theorem~\ref{more}. Each setting uses $4{,}096$ draws.}
\label{fig:geometry}
\end{figure}

\paragraph{Changing the geometry.}
In a second comparison, the four tanh models keep the normalized masses and $\zeta$ and change $m$, with labels and scales recomputed. For the three-input model of Appendix~\ref{three} use $w_0=1.2$ and $x_1=x_2=x_3=0$. Writing $v=D^{-1/2}$ gives $\dot v=8r_3$ and $v=(25^3+6t)^{1/3}$ at infinite width. Thus
\[
 d=(12\log N)^{-2},\quad P_N=d/(4\sqrt3),\quad t_*=288\log^3 N,\quad H_N=1728\log^2 N.
\]
All five models used $4{,}096$ draws per width at $N=2^e$, $e=20,28,36,44,52$. The $102{,}400$ runs reached all six levels $z=.90,.75,.60,.50,.40,.25$. Initial crossings count as time zero. The integrator used RK4 with steps one for tanh and two for the three-input example, interpolating squared residuals. The tanh computation followed displacements from the boundary reference with restart at $512$. Halving the step on the first $512$ draws per condition and refining the tanh reference changed times by less than $.00042 H_N$. On the first four draws per model at $2^{20}$, a direct Radau solve agreed within $.00043 H_N$. Figure~\ref{fig:geometry} shows all widths.

\begin{center}
\small
\begin{tabular}{@{}lrrrrr@{}}
\toprule
$N=2^{52}$ & Median $\frac{A_i}{T_\infty(.50P_N)}$ & Median $\frac{A_i-B_i}{H_N}$ & $W_{\rm in}/H_N$ & $W_{\rm cross}/H_N$ & Ratio\\
\midrule
$m=1.5$ & .203 & .373 & .125 & 3.041 & $4.1\%$\\
$m=2$   & .260 & .543 & .225 & 3.374 & $6.7\%$\\
$m=2.5$ & .300 & .734 & .407 & 3.611 & $11.3\%$\\
$m=3$   & .326 & .932 & .649 & 3.690 & $17.6\%$\\
Three inputs & .174 & .162 & .092 & 1.987 & $4.6\%$\\
\bottomrule
\end{tabular}
\end{center}

\subsection{A one-count forecast for three inputs}\label{threeforecast}
\pdfbookmark[1]{\thesubsection. A one-count forecast for three inputs}{outline.\thesubsection}
For three inputs even at $2^{52}$, $H_N/t_*=6/\log N\simeq .166$. To predict times before these scales separate, retain the full evolution of $v$ starting at $25$.

\paragraph{An exact identity.}
Write $\hat a,\hat b_1,\hat b_2,\hat b_3$ for the empirical masses and $\delta_i=\hat b_i-1/4$. In local time the equations of Appendix~\ref{three} are
\begin{align*}
 r_1&=-\delta_1-\hat b_1x_1-\hat b_3x_3,\qquad
 r_2=-\hat b_2x_2-\hat b_3x_3,\qquad
 r_3=\hat a/v^2-\hat b_1 x_1^2/2,\\
 \dot v&=8r_3,\qquad \dot x_1=r_1+x_1r_3,\qquad
 \dot x_2=r_2,\qquad \dot x_3=r_1+r_2 .
\end{align*}
Put $\omega=(x_1+x_2-x_3)/3$. Then $\dot\omega=x_1\dot v/24$. Eliminating $x_2-x_3$ gives
\[
 x_1=\omega-8\delta_1/3+E,\qquad
 E=\tfrac43(r_2-2r_1-2\delta_1 x_1+\delta_2 x_2-\delta_3 x_3).
\]
In particular,
\[
 \frac{d}{dt}\left[(\omega-8\delta_1/3)e^{-(v-25)/24}\right]
 =e^{-(v-25)/24}E\dot v/24 .
\]

\paragraph{A scalar approximation.}
Neglect the integrated remainder on the right. Since $\omega(0)=0$, dropping $E$ after the initial transient gives $x_1\simeq-(8\delta_1/3)e^{(v-25)/24}$. Replace the two coefficients in $r_3$ by their limiting values and approximate the norm by $r_3/\sqrt3$ up to crossing. For $\delta=\delta_1$ this gives
\[
 R_\delta(v)=\frac{1}{4v^2}-\frac18\left(\frac{8\delta}{3}\right)^2 e^{(v-25)/12},\quad
 R_\delta(v_z)=\sqrt3\,zP_N,\quad
 \widehat T_\delta(z)=\int_{25}^{v_z}\frac{dv}{8R_\delta(v)} .
\]
The root is unique for $R_\delta(25)>\sqrt3\,zP_N$. Bounding the discarded terms remains open.

\paragraph{Testing the approximation.}
On the five development widths in Figure~\ref{fig:geometry}, substituting the Gaussian median $\sqrt{3/(16N)}\,\Phi_{\rm G}^{-1}(.75)$ for $|\delta|$ gave median half-level times within $1.1\%$ and median gaps within $1.2\%$.

At $2^{32}$ we stored forecasts from one count for $4{,}096$ fresh draws (NumPy seed $817203$) before solving the full system. Median absolute relative errors were $.00873\%$ for $A_i$ and $.01131\%$ for $A_i-B_i$, versus $18.45\%$ and $19.87\%$ using sample medians. We used 120 Legendre nodes and RK4 step two. Halving the step on 512 runs changed times by less than $9\cdot10^{-12}H_N$. Radau in the original coordinates agreed within $3\cdot10^{-11}$ relative error on 16 runs (first four and twelve spaced by rank of $|\delta_1|$).

\subsection{Measuring the smoothing transition}\label{gpu}
\pdfbookmark[1]{\thesubsection. Measuring the smoothing transition}{outline.\thesubsection}
Convolve the normalized tanh law with the bump of Appendix~\ref{senscomp} at $\sigma=\tau\widehat\sigma_c$ from Appendix~\ref{appforecast}. Use eight Gaussian quadrature nodes per group. Sample group totals followed by conditional node counts, reusing the same $2{,}048$ independent draws per width across spreads. Evolve these counts and their infinite-width counterpart on the same $24$ nodes.

\paragraph{Resolution.}
At $N=2^{52}$, $\widehat\sigma_c\simeq1.01\cdot10^{-19}$. Adding the offsets directly to ordinary double-precision weights would erase them. The A100 calculation advances an auxiliary center for each group driven by the actual residual, storing its displacement from the reference and each node's displacement from its center. For $y=x+\epsilon$ evaluate $g(y)-g(x)=2\epsilon(1-xy)/[(1+x^2)(1+y^2)]$ and factor differences of $\alpha,g'$ similarly. At $2^{24}$, direct extended-precision integration for the infinite-width limit and eight runs at $\tau=.01,.1,1,10$ differed by less than $9\cdot10^{-9}$ in recorded residual coordinates.

Use RK4 step one. On the grid $0,20,\ldots,20\lceil(\widehat b_N+12H_N)/20\rceil$, first average the signed residual differences over 32 blocks of 64 runs. The peak is the maximum RMS norm of this mean divided by $P_N$. At $2^{52}$ with zero spread the endpoint discrepancy was $.651P_N$ and the peak $.798P_N$. For the first 512 draws per main width, halving the step and extending the reference horizon changed peaks by less than $3.1\cdot10^{-7}$. Twelve nodes with unchanged group totals and fresh conditional draws changed them by less than $10^{-5}$. The largest leave-one-block-out jackknife standard error was below $.006$ on the four main widths and $.007$ across all six. This measures sampling variation only.

\paragraph{Limit and finite-width comparison.}
For \eqref{profilefine} at $r=1$ we solved for $w$ from $-17$ to $15$ with $w(-17)=-17$, integrated against the half-normal density on $[0,10]$ and optimized near the grid maximum. Both $96$ and $192$ Legendre nodes gave $0.189759$ to six decimals. For comparisons across spreads we use the common profile grid (step $.02$, 128 nodes on $[0,9]$), which gives $.189752$ at one.

Near the atomic end the limiting profile overestimates the measured peaks. After examining the four main widths in Figure~\ref{fig:critical}, we retained the time-dependent limiting rates in an approximation to \eqref{odeprofile}. For $x=|G|$ define
\[
 Y_x(t)=x^2\widehat A_N(t)^2 e^{-2W_x(t)}+S_N(t)^2 e^{-2\varrho W_x(t)},\qquad
 H_N\dot W_x=Y_x,\quad W_x(0)=0 .
\]
The proposed normalized bias is $|\E Y_{|G|}-Y_0|$. It has no fitted peak coefficient and no proved finite-width error bound. Changing half-normal quadrature on $[0,9]$ from $96$ to $160$ nodes and RK4 step from ten to five changed the signed forecasts by less than $.00021$ on the observation grids. The last two rows use fresh counts at two intermediate widths after computing their forecasts. Both error columns average absolute peak errors over $\tau=10^{-6},10^{-5.5},\ldots,10^2$.

\begin{figure}[htbp]
\centering
\begin{minipage}[c]{.48\textwidth}
\includegraphics[width=\linewidth]{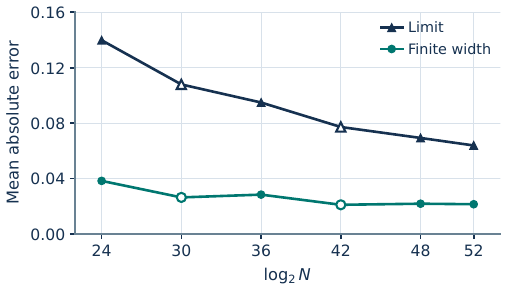}
\end{minipage}\hfill
\begin{minipage}[c]{.49\textwidth}
\caption{\textbf{Accounting for finite width improves the peak forecast.} Each point averages the absolute error in units of $P_N$ over the same 17 positive spreads. The four filled markers were used to develop the approximation. At the two open markers, predictions preceded simulation. Relative to the limiting curve, mean absolute error fell by $75.6\%$ at $2^{30}$ and $72.7\%$ at $2^{42}$. Both are interpolations in width on the same tanh model.}
\label{fig:spreaderror}
\end{minipage}
\end{figure}

\begin{center}
\small
\begin{tabular}{@{}lrrrr@{}}
\toprule
Sample & $\log_2 N$ & Grid peak at $\tau=1$ & Limit error & Finite-width error\\
\midrule
Main & 24 & .1921 & .1399 & .0383\\
     & 36 & .1854 & .0949 & .0284\\
     & 48 & .1949 & .0693 & .0218\\
     & 52 & .1889 & .0639 & .0215\\
\midrule
Additional & 30 & .1999 & .1079 & .0264\\
           & 42 & .2011 & .0772 & .0211\\
\bottomrule
\end{tabular}
\end{center}
On the two additional widths in Figure~\ref{fig:spreaderror}, the approximation was closer at all 34 positive-spread settings. These errors are dependent within a width because the draws are shared across spreads.

\paragraph{Independent check at unit spread.}
We recomputed infinite-width sensitivities and integrated centers with separate offsets on CPU. With $2{,}048$ fresh draws per width (seed $406200+\log_2N$), peaks at $2^{24}$ and $2^{52}$ were $.1900$ and $.1920$ with jackknife standard errors $.0044$ and $.0041$. Halving the step for 128 draws changed peaks by less than $2.3\cdot10^{-8}$. Reusing all $2{,}048$ original draws per width, the CPU and GPU results agreed within $1.6\cdot10^{-7}$ for peaks and $6.9\cdot10^{-7}$ over the normalized curves. We supply counts and signed block means for all 108 settings.

%% file: references.bib
@article{mei2018,
  author={Mei, Song and Montanari, Andrea and Nguyen, Phan-Minh},
  title={A mean field view of the landscape of two-layer neural networks},
  journal={Proceedings of the National Academy of Sciences},year={2018},volume={115},number={33},pages={E7665--E7671}}

@inproceedings{chen2020,
  author={Chen, Zhengdao and Rotskoff, Grant M. and Bruna, Joan and Vanden-Eijnden, Eric},
  title={A Dynamical Central Limit Theorem for Shallow Neural Networks},
  booktitle={Advances in Neural Information Processing Systems},volume={33},year={2020},note={Extended version arXiv:2008.09623}}

@article{sirignano2020,
  author={Sirignano, Justin and Spiliopoulos, Konstantinos},
  title={Mean field analysis of neural networks: A central limit theorem},
  journal={Stochastic Processes and their Applications},volume={130},number={3},pages={1820--1852},year={2020}}

@inproceedings{bp2023,
  author={Bordelon, Blake and Pehlevan, Cengiz},
  title={Dynamics of Finite Width Kernel and Prediction Fluctuations in Mean Field Neural Networks},
  booktitle={Advances in Neural Information Processing Systems},volume={36},year={2023}}

@inproceedings{vyas2023,
  author={Vyas, Nikhil and Atanasov, Alexander and Bordelon, Blake and Morwani, Depen and Sainathan, Sabarish and Pehlevan, Cengiz},
  title={Feature-Learning Networks Are Consistent Across Widths at Realistic Scales},
  booktitle={Advances in Neural Information Processing Systems},volume={36},year={2023}}

@article{gb,
  author={Glasgow, Margalit and Bruna, Joan},
  title={Uniform-in-Time Weak Propagation-of-Chaos in Shallow Neural Networks},
  journal={arXiv preprint arXiv:2605.22010v3},year={2026}}

@inproceedings{onset,
 author={Atanasov, Alexander and Bordelon, Blake and Sainathan, Sabarish and Pehlevan, Cengiz},
 title={The Onset of Variance-Limited Behavior for Networks in the Lazy and Rich Regimes},
 booktitle={International Conference on Learning Representations},year={2023}}

@inproceedings{bap,
 author={Bordelon, Blake and Atanasov, Alexander and Pehlevan, Cengiz},
 title={A Dynamical Model of Neural Scaling Laws},
 booktitle={International Conference on Machine Learning},year={2024}, volume={235},pages={4345--4382},series={Proceedings of Machine Learning Research}}

@article{massart,
 author={Massart, Pascal},
 title={The Tight Constant in the {Dvoretzky--Kiefer--Wolfowitz} Inequality},
 journal={The Annals of Probability},volume={18},number={3},pages={1269--1283},year={1990}}

@book{carr,author={Carr, Jack},title={Applications of Centre Manifold Theory},publisher={Springer},address={New York},year={1981},series={Applied Mathematical Sciences},volume={35}}

@article{gwb,
  author={Glasgow, Margalit and Wu, Denny and Bruna, Joan},
  title={Propagation of Chaos in One-hidden-layer Neural Networks beyond Logarithmic Time},
  journal={arXiv preprint arXiv:2504.13110},year={2025}}

@article{bbk,
  author={Balasubramanian, Krishnakumar and Banerjee, Sayan and Korba, Anna},
  title={Uniform-in-Time Propagation-of-Chaos for {Stein} Variational Gradient Descent},
  journal={arXiv preprint arXiv:2607.00149},year={2026}}

@article{hkn,author={Han-Kwan, Daniel and Nguyen, Toan T.},title={Instabilities in the mean field limit},journal={Journal of Statistical Physics},volume={162},number={6},pages={1639--1653},year={2016}}
